%% file: main.tex
\documentclass{article}
\usepackage{microtype}
\usepackage{graphicx}
\usepackage{booktabs}
\usepackage{array}
\usepackage{hyperref}

\usepackage[preprint]{icml2027}
\usepackage{amsmath}
\usepackage{amssymb}
\usepackage{mathtools}
\usepackage{amsthm}
\theoremstyle{plain}
\newtheorem{theorem}{Theorem}
\newtheorem{proposition}[theorem]{Proposition}
\newtheorem{corollary}[theorem]{Corollary}
\theoremstyle{remark}

\icmltitlerunning{Reversing Two Gradient Steps Can Destabilize Learning with Rebuilt Targets}

\hypersetup{pdfsubject={},pdfauthor={Xiaoqian Zhang and Xing Zhang},pdftitle={Reversing Two Gradient Steps Can Destabilize Learning with Rebuilt Targets}}
\begin{document}

\twocolumn[
  \icmltitle{Reversing Two Gradient Steps Can Destabilize\texorpdfstring{\\}{ }Learning with Rebuilt Targets}
  \begin{icmlauthorlist}
    \icmlauthor{Xiaoqian Zhang}{sjtu}
    \icmlauthor{Xing Zhang}{uis}
  \end{icmlauthorlist}
  \icmlaffiliation{sjtu}{Department of Ultrasound \& Faculty of Medical Imaging Technology, Ruijin Hospital, College of Health Science and Technology, Shanghai Jiao Tong University School of Medicine, Shanghai, China}
  \icmlaffiliation{uis}{United Imaging Surgical, Shanghai, China}
  \icmlcorrespondingauthor{Xing Zhang}{xing.zhang@ui-surgical.com}
  \icmlkeywords{fit-and-rebuild loops, target networks, generative policies, distribution matching, reinforcement learning, stability}
  \vskip 0.3in
]
\printAffiliationsAndNotice{Work done by Xiaoqian Zhang during an internship at United Imaging Surgical. Xiaoqian Zhang: \texttt{xiaoqian\_shawno@sjtu.edu.cn}. }

\begin{abstract}
On a fixed quadratic loss, two gradient steps give the same result in either order. Can their order change stability when a nonlinear learner rebuilds its target after each fit? We show that if a preliminary update shifts the starting point, two contractive steps can reach the same minimizer yet yield opposite local stability. Without this displacement, both orders have the same derivative at a smooth fit. Near that fit, the first term that can distinguish the orders is cubic in the step sizes. In a smooth temporal-difference (TD) example, target feedback amplifies this gap so that a single reversal separates convergence from unbounded growth. In off-policy neural TD with a large value offset, we repeated each order for up to 1,000 rounds. Across 100 paired runs, 94 failed with the smaller step first and none failed in reverse. In 72 separate runs, the small-first learner failed 70 times with its own targets and once with the large-first learner's targets. This form of target sharing reduced critic failures on two of three MuJoCo tasks.
\end{abstract}

\section{Introduction}
\label{sec:intro}

In temporal-difference (TD) learning, a network's prediction for a successor state helps determine the target for its predecessor~\citep{mnih2015human}. The learner can hold these targets fixed for several gradient steps. Prior work shows how the frequency of target updates affects stability~\citep{fellows2023target}. We fix that frequency and ask whether the order of two steps alone can change stability.

\begin{figure}[!b]
\centering
\includegraphics[width=\columnwidth]{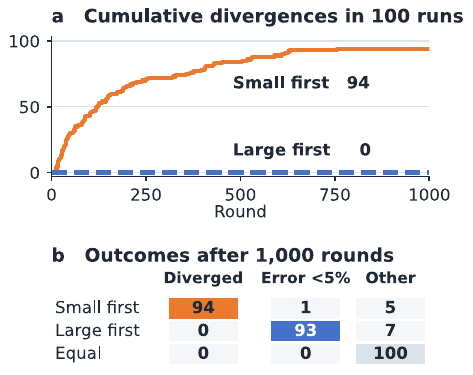}
\caption{\textbf{Reversing two steps changes the outcome of neural TD.} Each round uses the same 256 transitions for both steps. The small, large and equal first steps use $5\%$, $95\%$ and $50\%$ of the total, respectively. (a) Runs crossing the divergence threshold by each round. (b) Each row partitions 100 runs. Other denotes survivors with at least $5\%$ relative error. See Sec.~\ref{sec:neural}.}
\label{fig:matched-mechanism}
\end{figure}

For linear least squares on a fixed batch, both orders give the same fit. With the smaller step first, our ReLU network failed in at least 17 of 20 runs on each of five off-policy TD problems (Fig.~\ref{fig:matched-mechanism}). No run failed in reverse.

The first step determines where the learner evaluates the second gradient. In a nonlinear model, the two orders can therefore yield different predictions. Why would this gap grow across rounds? Even if each step draws two models closer under a common target, the next fit can pull them apart once they rebuild their own targets. Related feedback arises in consistency models~\citep{song2023consistency} and generative policies~\citep{luo2026drift}.

We show that two paths can reach the same minimizer yet differ in local stability if a preliminary update displaces the starting point. Without that displacement, both orders have the same derivative at a smooth fitted point. Away from the fit, we identify a cubic term in the step sizes. In a smooth TD example, this term sends the two runs into different basins after one reversal.

We intervene separately on the updates and the targets. In neural TD, 45 of 46 small-first failures recur when we retain only the cubic part of the gap between updates. On two of three MuJoCo tasks, the small-first critic fails significantly less often with the large-first critic's targets.

\section{Related Work}
\label{sec:related}

\paragraph{Step order.}
On a fixed quadratic, Chebyshev schedules cancel selected modes~\citep{golub1961chebyshev}. Permuting their steps preserves the noiseless endpoint but can change intermediate iterates and sensitivity to noise~\citep{agarwal2021fractal}. \citet{chen2023two} analyze two-step dynamics near minimizers of a fixed objective. Here the same two steps reach the same minimizer at a nominal input, yet their derivatives with respect to that input differ. This difference persists when both individual steps are globally contractive.

\paragraph{Model-dependent targets.}
Performative prediction studies repeated minimization and gradient updates when deploying a model changes the data distribution~\citep{perdomo2020performative}. In TD, \citet{fellows2023target} analyze the Jacobian of partially fitted policy evaluation. \citet{wu2025splitting} connect TD and fitted Q-iteration through matrix splitting, and \citet{chen2022target} establish limits of target networks without truncation. We fix the number of steps and the target update rule. A displaced starting point lets us compare the local stability of different paths to an exact fit.

\paragraph{Generative policies.}
Diffusion Policy uses iterative denoising~\citep{chi2023diffusion}. Other methods learn one-step actors~\citep{park2025fql,wang2025meanflowql,koo2026dfp}. DriftSpread derives a distributional recurrence assuming exact fitting but uses one optimizer step per stage~\citep[Sec.~4.4 and Appendix~B.2]{luo2026drift}. Its characteristic-function (CF) loss relates to maximum mean discrepancy (MMD)~\citep{gretton2012kernel,ansari2020cf,alon2024mmd,bruck2025cf}. MMD flows, drifting fields and stopped regression describe local update directions~\citep{arbel2019mmd,deng2026drifting,gretton2026drifting,park2026priming,feng2017amortized,han2026wflow,hwang2026reward}. We study the response after a finite sequence of updates and a change in the target.

\section{When Does Step Order Matter?}
\label{sec:setup}

\subsection{One round of fitting}
\label{sec:general}
Let $\theta\in\mathbb R^p$ be the model at a round boundary. A map $\mathcal D$ sets the starting point and $\tau(\theta)$ specifies the target. We hold this target fixed while taking $n$ gradient steps with sizes $\epsilon_1,\ldots,\epsilon_n$. The round map is
\[
\begin{aligned}
 \psi_0&=\mathcal D(\theta),\quad \Phi_\epsilon(\theta)=\psi_n,\\
 \psi_j&=\psi_{j-1}-\epsilon_j\nabla_\psi L(\psi_{j-1};\tau(\theta)).
\end{aligned}
\]
The next round rebuilds the target from $\Phi_\epsilon(\theta)$. Locking instead fixes it at $\tau(\theta^\star)$ across rounds. Let $E(\theta)$ denote a specified minimizer of $L(\cdot;\tau(\theta))$. A fixed point is \emph{exactly fitted} if $\Phi_\epsilon(\theta^\star)=E(\theta^\star)=\theta^\star$. This equality is imposed at one point. If it held with $\Phi_\epsilon=E$ throughout a neighborhood, their derivatives would agree there.

\subsection{Reversal at a displaced start}
\label{sec:scalar}
\begin{theorem}[Two orders with opposite stability]
\label{thm:order}
There is a scalar $C^2$ loss with curvature in $[3/10,21/10]$ for which $\mathcal D$, $E$ and both fixed-target gradient steps are contractions. At zero the schedules $(2/3,5/6)$ and $(5/6,2/3)$ both fit exactly. Their round derivatives are $-9/8$ and $-3/4$, respectively. Locking the target makes both orders locally attracting.
\end{theorem}
\begin{proof}
Set $\mathcal D(x)=1+x/2$ and $\tau(x)=qx$ with $q=-3/4$ for rebuilding and $q=0$ for locking. Define a continuous function $h$ by linear interpolation through
\[
\left(\tfrac16,\tfrac32\right),\quad
\left(\tfrac13,\tfrac3{10}\right),\quad
\left(\tfrac23,\tfrac35\right),\quad
\left(1,\tfrac{21}{10}\right)
\]
and extend it by constants on the two outer rays. Let
\[
g(s)=\int_0^s h(t)\,dt,\qquad L(z;y)=\int_0^{z-y}g(s)\,ds.
\]
Then $L_{zz}=h(z-y)$, so $E(x)=qx$ uniquely. For either step $a$, the derivative $1-ah(z-y)$ lies in $[-3/4,4/5]$. Thus each step contracts uniformly for a fixed target.

Integration gives $g(1)=1$, $g(1/3)=2/5$ and $g(1/6)=1/4$. At $x=0$ the two paths are
\[
1\xrightarrow{2/3}1/3\xrightarrow{5/6}0,\qquad
1\xrightarrow{5/6}1/6\xrightarrow{2/3}0.
\]
Write $R_a(s)=s-a g(s)$. In coordinates relative to the target, a round with steps $(a,b)$ gives
\[
\begin{aligned}
\Phi_{a,b}(x)&=qx+R_b(R_a(1+(1/2-q)x)),\\
\Phi'_{a,b}(0)&=q+(1/2-q)P_{a,b},\\
P_{a,b}&=[1-ah(1)][1-bh(1-a)].
\end{aligned}
\]
The smaller step first gives $P_{a,b}=-3/10$. In reverse order the second factor vanishes. Substituting $q=-3/4$ gives the stated derivatives, one outside and one inside the unit circle. At $q=0$ the derivatives are $-3/20$ and zero.
\end{proof}

The product of the larger step and the global curvature bound is $7/4$. The first step changes the curvature encountered by the second even though all Hessians commute. The separation also holds with an increasing target. For $|q|<1$, the two derivatives are $13q/10-3/20$ and $q$. Hence only the smaller-first order repels for
\[
 -1<q<-17/26\quad\text{or}\quad 23/26<q<1.
\]
For instance, $q=0.99$ gives $1.137$ and $0.99$.

\paragraph{When is separation impossible?}
Consider any scalar loss of the form $L(z;y)=\ell(z-y)$ with $0<m\le\ell''\le M$ and $\ell'(0)=0$. At a common exactly fitted fixed point let $d$ and $q$ be the derivatives of the start and target maps, with $|d|,|q|<1$. For any number of steps in $(0,2/M)$, the same change of coordinates gives
\[
 \Phi'=q+(d-q)P,\quad
 P=\prod_j(1-\epsilon_j\ell''(s_{j-1})),
\]
where $s_{j-1}$ is the residual before step $j$. Each factor has modulus below one. For $P\ge0$ the derivative lies between $d$ and $q$, so the fixed point attracts. Repulsion requires a negative product, hence an odd number of negative factors. In particular, if all steps are at most $1/M$, no permutation can produce repulsion in this class. The construction crosses this sign threshold while each individual step still contracts.

\subsection{What the derivative retains}
\begin{proposition}[Round-map Jacobian of a finite fit]
\label{prop:general-jacobian}
Let $\theta^\star$ be an exactly fitted fixed point. Assume that the chosen minimizer $E$ is continuous at $\theta^\star$ and its endpoint Hessian $S_\star$ is positive definite. Assume $\mathcal D$ and $\tau$ are differentiable, $L$ is $C^2$, and $\tau^\star=\tau(\theta^\star)$. Along the inner trajectory at $\theta^\star$ write $S_j=\nabla^2_{\psi\psi}L(\psi_{j-1};\tau^\star)$, $R_j=\nabla^2_{\psi\tau}L(\psi_{j-1};\tau^\star)$, and $M_j=(I-\epsilon_nS_n)\cdots(I-\epsilon_{j+1}S_{j+1})$ for $0\le j\le n$, with $M_n=I$. Then
\[
D\Phi_\epsilon(\theta^\star)=M_0\,D\mathcal D(\theta^\star)-\sum_{j=1}^n\epsilon_jM_jR_j\,D\tau(\theta^\star),
\]
whereas $DE(\theta^\star)=-S_\star^{-1}R_\star D\tau(\theta^\star)$ with $S_\star,R_\star$ evaluated at the endpoint.
\end{proposition}
\begin{proof}
Differentiation gives $d\psi_j=(I-\epsilon_jS_j)\,d\psi_{j-1}-\epsilon_jR_j\,d\tau$ with $d\psi_0=D\mathcal D\,d\theta$ and $d\tau=D\tau\,d\theta$. Unrolling yields the first formula. The implicit function theorem gives a unique local stationary branch through the endpoint. Continuity keeps $E$ on this branch, so we may differentiate $\nabla_\psi L(E(\theta);\tau(\theta))=0$.
\end{proof}

Exact fitting fixes only the value $\psi_n=E(\theta^\star)$. The Jacobian depends on the step sizes and on the curvature along the whole trajectory. Local stability therefore depends on them as well.

\begin{corollary}[Stationary start]
\label{cor:stationary}
Under the hypotheses of Proposition~\ref{prop:general-jacobian}, suppose $\mathcal D(\theta^\star)=\theta^\star$.
Then every inner iterate equals $\theta^\star$, so $S_j\equiv S$ and $R_j\equiv R$. With $p_\epsilon(S)=\prod_{j=1}^n(I-\epsilon_jS)$ and $G=DE(\theta^\star)$,
\[
D\Phi_\epsilon(\theta^\star)=p_\epsilon(S)\,D\mathcal D(\theta^\star)+\bigl(I-p_\epsilon(S)\bigr)G .
\]
If $D\mathcal D(\theta^\star)=I$ and $S,G$ share eigenvectors with eigenvalues $\lambda_i>0$ and $g_i$, the eigenvalues of the round map are $\mu_i=g_i+p_\epsilon(\lambda_i)(1-g_i)$, where $p_\epsilon(\lambda)=\prod_j(1-\epsilon_j\lambda)$.
\end{corollary}
\begin{proof}
Since $M_{j-1}=M_j(I-\epsilon_jS)$, we have $\sum_j\epsilon_jM_jS=\sum_j(M_j-M_{j-1})=I-p_\epsilon(S)$. Each $M_j$ is a polynomial in $S$ and commutes with $S^{-1}$. Hence $\sum_j\epsilon_jM_jR\,D\tau=(I-p_\epsilon(S))S^{-1}RD\tau=-(I-p_\epsilon(S))G$.
\end{proof}

Thus at a stationary start, reordering preserves the local derivative. Redistributing a fixed total can still change it. For a fixed quadratic with gradient $H\psi-b$, order invariance extends to every starting point. Indeed,
\[
\psi_2=\psi_0-[(u+v)I-uvH](H\psi_0-b).
\]
This identity applies to linear TD with a shared batch and target. A nonlinear trajectory away from stationarity need not have this symmetry, as Theorem~\ref{thm:order} shows.

\paragraph{Changing the split.}\label{sec:td}
The product in Corollary~\ref{cor:stationary} distinguishes changing the two sizes from exchanging them. We checked 10,000 linear TD problems from each of two generators under both on- and off-policy weighting. At $c\lambda_{\max}(H)=2$, where $c$ is the total step size and $H$ the regression Hessian, every tested step contracts the frozen fit. Yet an unequal split destabilized a fixed point that attracted under equal steps in $6.4$--$6.6\%$ of dense Dirichlet problems and $39$--$41\%$ of Garnet problems~\citep{archibald1995garnet} (Appendix~\ref{app:td}).

\section{Different Paths to an Exact Policy Fit}
\label{sec:analysis}
\label{sec:setup-ds}
A policy update provides a natural displaced start for the next fit. DriftSpread moves an actor using a critic (Drift), then fits a distribution obtained by adding noise to that actor (Spread). We test whether matching this distribution, the number of steps and their total suffices to fix local stability. Here we vary the step sizes themselves. We return to pure reversal in Sec.~\ref{sec:basin}.

\input{t277_matched_heat.tex}
\begin{figure}[t]
\centering
\includegraphics[width=\columnwidth]{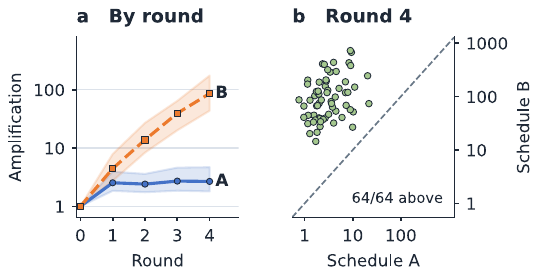}
\caption{\textbf{Four-round perturbation amplification with finite samples.}
In the seven-dimensional Gaussian model, both schedules rebuild the heat target and share fresh samples each round. Amplification $d$ is the perturbed-to-reference covariance distance divided by its initial value, for a $+10^{-6}$ low-axis factor perturbation.
(a) Medians and middle 50\% of 64 runs.
(b) All 64 paired fourth-round results lie above equality, so B amplifies the perturbation more than A. These are finite-horizon measurements along moving reference trajectories.}
\label{fig:finite-sampling}
\end{figure}

\paragraph{Sampling the loss.}
With 32 fresh latents and 64 frequencies per round, schedule B amplified a perturbation more than A in all 64 paired runs by round four. Median gains were $85.99$ and $2.67$, respectively (Fig.~\ref{fig:finite-sampling}). A locked target gave a comparable gap. The evidence for a specific effect of rebuilding comes from the population calculation in Fig.~\ref{fig:nominal-stability} (Appendices~\ref{app:t309-gaussian} and~\ref{app:four-round}). Appendix~\ref{app:selection} derives the objective for repeated small updates.

\section{How Step Order Enters Neural TD}
\label{sec:experiments}
\subsection{Reversal from the current model}
\label{sec:basin}
In TD the fit starts at the current model. At a selected stationary point of a tanh network, changing the split moved the spectral radius from $0.998$ to $1.150$, but reversal preserved the Jacobian to numerical precision (Appendix~\ref{app:local-td}). How, then, can reversal matter during training? The answer lies in the trajectories away from the fit.

\begin{theorem}[Different basins with identical local stability]
\label{thm:basin}
Consider states $s=\pm1$ with probability $7/9$ of staying, reward $2+0.45s$, discount $0.99$ and value $V_x(s)=200+sx^2$. Starting each round at $x$, take two gradient steps on the half squared error to the frozen Bellman target. Both orders of $0.24$ and $4.56$ have derivative $0.23968$ at each fitted point $x=\pm1$. From $x_0=\sqrt{241/1176}$, the smaller step first gives $|x_k|\to\infty$ and the reverse gives $x_k\to-1$. The total step size times the initial loss curvature is $0.5$.
\end{theorem}

\begin{proof}[Proof sketch]
The constant is already fitted. The target coefficient is $t=0.45+0.55x^2$. For steps $a/2,b/2$ the two iterates are
\[
 z=x[1+a(t-x^2)],\quad F_{a,b}=z[1+b(t-z^2)].
\]
Writing $h=t-x^2$, subtraction gives
\[
 F_{a,b}-F_{b,a}=ab(b-a)x^3h^2[3+(a+b)h].
\]
The difference vanishes quadratically at a fit. From $x_0$, large first enters a contracting error region in one round. Small first reaches $|x|>13$ in two rounds, after which $|x|$ grows at least fourfold per round. Appendix~\ref{app:basin} proves the bounds and gives an untied two-weight example.
\end{proof}

\begin{proposition}[Cubic order difference]
\label{prop:cubic}
Fix the batch and targets for a network with three affine layers, ReLU hidden units and squared loss. Let $G_0$ be the gradient obtained by holding the initial activation masks fixed, $w=G_0(\theta)$ and $u<v$ the two step sizes. Write $F_S,F_L$ for the actual endpoints with the small or large step first. Then
\[
\begin{aligned}
 F_S-F_L&=C+R+J,\\
 C&=\tfrac12uv(v-u)D^2G_0(\theta)[w,w].
\end{aligned}
\]
Here $R$ contains terms of degrees four through six in the step sizes, and $J$ accounts for mask changes at the second gradient evaluation.
\end{proposition}
\begin{proof}
With fixed masks the output is at most cubic in the parameters, so $G_0$ has degree at most five. Expand $G_0(\theta-uw)$ and $G_0(\theta-vw)$ exactly. Constant and linear gradient terms cancel in the endpoint difference. The quadratic gradient term gives $C$ (Appendix~\ref{app:cubic}).
\end{proof}
In Theorem~\ref{thm:basin}, $C$ is exactly $3ab(b-a)x^3h^2$. It arises within a fit even without rebuilding. 
\subsection{What rebuilding does to an order difference}\label{sec:pulse}
Let $G(x,t)$ be the gradient at a stopped target $t$, and let $M=(F_S+F_L)/2$. Write $C(x,t)$ as in Proposition~\ref{prop:cubic} with $G$ in place of $G_0$. Inject $M\pm C/2$ once, then apply $M$ on both branches. This removes further order differences at a common input.

\begin{theorem}[Feedback after a single injection]\label{thm:pulse}
Suppose $G$ is $C^3$, $T$ is $C^2$ and $G(x_*,T(x_*))=0$. At this pair write
\[
 P=M_x,\qquad A=P+M_t DT.
\]
Start at $x_*+\epsilon z$ with its rebuilt target. With $g_z=(G_x+G_t DT)z$, put
\[
 c_z=\tfrac12 uv(v-u)D_x^2G[g_z,g_z].
\]
For each fixed $k$, the parameter gap ($+$ minus $-$) after $k$ further rounds is
\[
 \epsilon^2 A^k c_z+O_k(\epsilon^3)
\]
under separate rebuilding. Sharing the targets of an unperturbed midpoint trajectory replaces $A$ by $P$.

There is also a smooth TD example with contractive frozen steps on an invariant strip where a single reversal gives exactly the gap $C$. With L on both branches thereafter, one converges to the Bellman solution and the other diverges. Removing $C$ or replaying the L targets makes both converge to that solution.
\end{theorem}
\begin{proof}[Proof sketch]
Initially $G=\epsilon g_z+O(\epsilon^2)$, so $C=\epsilon^2 c_z+O(\epsilon^3)$. For fixed $k$, the inputs stay within $O_k(\epsilon)$ of the fit. Their $O_k(\epsilon^2)$ gap passes through the derivative of $M$ up to third-order error. Only separate rebuilding feeds the difference back through $M_t DT$. Appendix~\ref{app:feedback} gives the expansion and a bounded example.

For escape, use a frozen loss with gradient $(x-t,y+y^2)$. Reversal changes only $y$ in round one, by $uv(v-u)y^2(1+y)^2$. Set $z=x+y$ and rebuild $t=(3z+z^2)/2+\kappa y^2$. With $p=(1-u)(1-v)$, the gap in $x$ satisfies
\[
 \Delta x_{n+1}=p\Delta x_n+(1-p)\Delta t_n.
\]
For a range of $\kappa$ and starts near $z=0$, the two orders give opposite signs of $z_1$. The positive branch grows geometrically from round two while the negative branch tends to $-1$. Each later target gap reinforces the $x$ gap (Appendix~\ref{app:escape}).
\end{proof}
The cubic term is third order in step sizes and second order in displacement. Appendices~\ref{app:align}--\ref{app:transmission} bound its alignment, the next label difference and the response across fits.

\subsection{Reversing the same two steps in neural TD}
\label{sec:neural}
We use the mechanism in Theorem~\ref{thm:pulse} to pose two empirical questions. Does the cubic term capture the difference between the orders? Does feeding predictions back into the targets sustain that difference?

\paragraph{Matched runs.}
We fixed the protocol after pilot experiments and drew five new 15-state off-policy problems with a large common value offset. Each successor came from a $99\%$ hub and $1\%$ uniform mixture. For each problem we paired 20 initializations of a 4,801-parameter ReLU network. Both orders used the same batch of 256 transitions per round. We set $c=0.5/L_0$ using the initial regression curvature. S took $0.05c$ then $0.95c$, and L reversed them. Failure by round 1,000 meant a parameter norm above $100\|\theta_0\|_2$, a value norm above $100\|V^\star\|_D$, or a nonfinite norm (Appendix~\ref{app:order}).

S failed in 94 of 100 runs (17--20 per problem) and L in none (Fig.~\ref{fig:matched-mechanism}). The paired gap was 94 percentage points with a $95\%$ bootstrap interval of $[89,98]$ conditional on these problems. Full batches gave 91 versus zero. Both orders sometimes had $0.95c\lambda_{\max}(H_k)>2$ for the local loss Hessian $H_k$ (Table~\ref{tab:order-curv}).

\paragraph{What distinguishes the survivors?}
Equal steps also avoided all failures, but none of those runs reached $5\%$ relative value error. With L, 93 reached that threshold. The common offset lets a constant predictor reach this tolerance. In a post hoc comparison, 72 L runs beat even the best constant. Only two L runs reached $10^{-4}$ relative error. Reducing the reward scale sharply narrowed the failure gap (Appendices~\ref{app:order} and~\ref{app:switch}).

\paragraph{Changing the order difference.}
At each input we compute both endpoints and their midpoint $M$. We use $M\pm C/2$ to keep just the cubic part of the difference and $M\pm(R+J)/2$ to remove it (Proposition~\ref{prop:cubic}). Each branch rebuilds its own targets. These interventions preserve the midpoint at a common input, though the resulting updates need not be gradient steps.
\begin{table}[t]
\centering\small
\caption{\textbf{Changing the order difference in neural TD.} Failures by round 1,000 from 48 shared round-10 states. The gap is small first minus large first in percentage points, with a 95\% interval resampling the 16 independent problem groups.}
\label{tab:cubic}
\begin{tabular}{@{}lrrr@{}}
\toprule
Difference & Small & Large & Gap [95\% CI]\\
\midrule
Full & 46 & 0 & $95.8\ [89.6,100]$\\
Only $C$ & 46 & 1 & $93.8\ [87.5,100]$\\
Without $C$ & 22 & 37 & $-31.3\ [-45.8,-16.7]$\\
\bottomrule
\end{tabular}
\end{table}

We fixed this test before drawing 16 new groups. Each group shared rewards, features and initialization across three transition laws. Starting from ten common S rounds, all branches saw identical future batches. Keeping only $C$ preserved 45 of the 46 original S failures and nearly the full gap. Removing $C$ reversed the sign of the gap (Table~\ref{tab:cubic}). At $0.6$ times the reward scale, keeping $C$ still gave 46 versus one failures, while the reversal after removing it was inconclusive (Appendix~\ref{app:intervene}). These results concern the difference about the actual midpoint, which retains other nonlinear effects.

\subsection{Tracing the difference through rebuilt targets}
\label{sec:replay}
Freezing successor predictions after ten rounds prevented 92 of 93 later S failures in the original experiment. But freezing also changes what the network learns. To preserve a moving objective, we next replayed the labels from a reference trajectory.

\paragraph{What replay removes.}
Consider a common two-step fitting rule $M$ applied to two parameters $x^+,x^-$ and their labels $t^+,t^-$. At a fixed input $x$, the first squared-loss step of size $a$ changes by $aJ_x^\top(t^+-t^-)/N$ when we replace $t^-$ by $t^+$. Here $J_x$ is the Jacobian of the $N$ predictions. To isolate this effect over both steps, compute all four endpoints $M_{ij}=M(x^i,t^j)$. The observed gap splits exactly as
\[
\begin{aligned}
 M_{++}-M_{--}&=X+Y,\\
 X&=\tfrac12\sum_{j=\pm}(M_{+j}-M_{-j}),\\
 Y&=\tfrac12\sum_{i=\pm}(M_{i+}-M_{i-}).
\end{aligned}
\]
The term $X$ measures how a parameter gap survives a fit with common labels. The term $Y$ measures how the changed labels feed back into the parameters. Replaying one label sequence sets $Y$ to zero at each round. It can also change $X$ immediately and in later rounds. Thus the replay contrast measures the effect of changing the target rule over a trajectory (Appendix~\ref{app:transmission}).

\paragraph{An isolated difference.}
In 48 fresh starts we injected $M\pm C/2$ once and used $M$ thereafter. After five rounds, separate rebuilding gave a larger value gap than replaying the midpoint trajectory's labels in 42 pairs. The geometric mean ratio was $7.71$ $[3.39,15.36]$, largely because replay attenuated the initial gap. By round 20 the ratio was $0.72$ $[0.22,2.17]$. Perturbations matched in parameter norm and initial value distance gave similar short-term amplification (Appendix~\ref{app:direction}).

\paragraph{Repeated reversals.}
We then tested actual gradient steps. In 72 further starts after ten S rounds, we ran S for $k$ more rounds and L for the remainder. Replaying the labels of the all-L continuation held the failure count to at most one throughout the comparison.
\begin{center}
\small
\begin{tabular}{@{}lrrrrr@{}}
\toprule
Additional S rounds $k$ & 0 & 1 & 5 & 20 & 990\\
\midrule
Separate rebuilding & 0 & 2 & 5 & 20 & 70\\
Common moving targets & 0 & 1 & 1 & 1 & 1\\
\bottomrule
\end{tabular}
\end{center}
Theorem~\ref{thm:pulse} shows that one reversal can suffice. In the network, the single-reversal gap was inconclusive ($2.8$ points, $95\%$ interval $[0,6.9]$). At $k=990$, 70 of 72 S runs failed with their own targets, compared with one on replay (Appendix~\ref{app:paths}).

\section{Target Feedback in Online Control}
\label{sec:mujoco}
In online control, changing the critic can alter the policy, the transitions collected and the targets assigned to them. We first let the policies collect their own data, then tested both orders on a common stream.

\paragraph{Online reversal.}
After 256 random actions and ten S fits, each run branched into S and L. Each round added one transition to a rolling buffer and took two gradient steps on one batch of 128. We used a ReLU critic with two width-64 hidden layers and a tanh policy updated every other round. We used the same step fractions as in Sec.~\ref{sec:neural} and set $c$ from the initial buffer curvature. We recorded failure by round 512 if the parameter norm exceeded 100 times its initial value, the warmup root mean square of $Q$ exceeded $10^4$ times a reward scale, or a diagnostic became nonfinite (Appendix~\ref{app:mjc}). S failed in 196 of 480 runs and L in one. The paired contrast held on all three tasks (Holm-adjusted $p<0.001$, Table~\ref{tab:stream}).

\begin{table}[b]
\centering\small
\caption{\textbf{Critic failures on MuJoCo.} Each block uses 160 fresh seeds per task. In the first, each order drives its own policy. In the second, a large-first critic drives a common stream. The small-first critics either rebuild their own targets or take the driver's labels.}
\label{tab:stream}
\begin{tabular}{@{}lrrrrr@{}}
\toprule
&\multicolumn{2}{c}{Own streams}&\multicolumn{3}{c}{Common stream}\\
\cmidrule(lr){2-3}\cmidrule(lr){4-6}
& S & L & Driver L & S, own & S, L labels\\
\midrule
Hopper &115&0&0&104&24\\
Walker2d &70&1&1&95&36\\
HalfCheetah &11&0&0&10&3\\
\bottomrule
\end{tabular}
\end{table}

\paragraph{Same data, different targets.}
Two S critics shared the evolving policy and batches of an L driver. One built its own labels and one used those of L. Their first updates agreed because the initial targets were identical. At later rounds the label difference for transition $i$ was
\[
 \Delta t_i=\gamma_i\big[ Q_S(s'_i,\pi_L(s'_i))-Q_L(s'_i,\pi_L(s'_i))\big],
\]
where $Q_S$ builds its own targets, $Q_L$ drives the policy $\pi_L$ and $\gamma_i$ vanishes at termination. The two terms use the same successor state and action. Changing the source of later labels reduced failures by 50 percentage points on Hopper and 37 on Walker2d (Holm-adjusted $p<10^{-9}$). The 4.4-point drop on HalfCheetah was inconclusive ($p=0.065$). All comparisons ended by round 512 or at driver failure, which censored one Walker2d outcome.

\paragraph{What the comparison measures.}
On the common stream, the S critics using L labels still failed 63 times, while the L drivers failed once. Sharing targets attenuated the order effect without eliminating it. Target motion improved short-horizon failure forecasts in two width-64 TD networks, but the gain did not transfer reliably to online control (Appendices~\ref{app:cheap}--\ref{app:mjc}).

In a separate million-step study of policy updates with shared Adam, reversing two Spread steps changed actions at all 12,000 matched checkpoints. Return differences remained inconclusive across ten pairs per task (Appendix~\ref{app:control}).

\section{Conclusion}
Reversing two steps changes where the second gradient is evaluated. Rebuilding the target can carry that difference into later rounds. At a displaced start, the two paths can reach the same minimizer with opposite local stability. Away from a fit, even one reversal can change the basin of attraction. In the networks we tested, the largest effects came from repeating the reversal.

These results suggest a practical test. Compare the two orders on the same batches, then repeat with a shared sequence of moving targets. The change in the gap measures how sensitive the learner is to target feedback. The remaining gap shows what step order can do even when both learners see the same labels.
\section*{Impact Statement}
A small fitting error can mask sensitivity to repeated updates. Monitoring both quantities may help detect failures before deployment. The experiments provide no safety guarantee for a deployed policy.

\section*{AI Disclosure Statement}
Codex proposed mathematical constructions and proofs, the cubic decomposition, and tests of target feedback and predictability. It assisted with drafting, language editing and the preparation of figures and tables. Codex generated the research code used to run the experiments and perform numerical checks. Anthropic's Claude assisted with manuscript revision and the literature search and checked the reported statistical results against the raw data. GPT, Claude, and DeepSeek provided internal feedback on drafts, including suggestions on the layout of figures and tables. The authors take full responsibility for the manuscript, code, and scientific claims.

\input{references.tex}
\clearpage
\input{appendix.tex}
\end{document}

%% file: t277_matched_heat.tex
\subsection{Finite fitting and cross-round stability}
\label{sec:matched-heat}

We fix a context and represent a centered Gaussian actor by $BZ$, with $B\in\mathbb R^{d\times r}$, $r\ge d$, $Z\sim\mathcal N(0,I_r)$ and covariance $\Sigma=BB^\top$. Exact quadratic Drift gives $U=AB$, where $A$ is symmetric and $0\prec A\prec I$. Spread fits the Gaussian with covariance $C+I$ from $C=UU^\top=A\Sigma A$ using squared CF error at standard Gaussian frequencies. We hold the target fixed during fitting. Exact Drift isolates the effect of finite Spread. The implementation of DriftSpread instead takes one optimizer step for each stage. We use covariance coordinates because the optimal factor need not be unique.

\begin{figure*}[t]
\centering
\includegraphics[width=\textwidth]{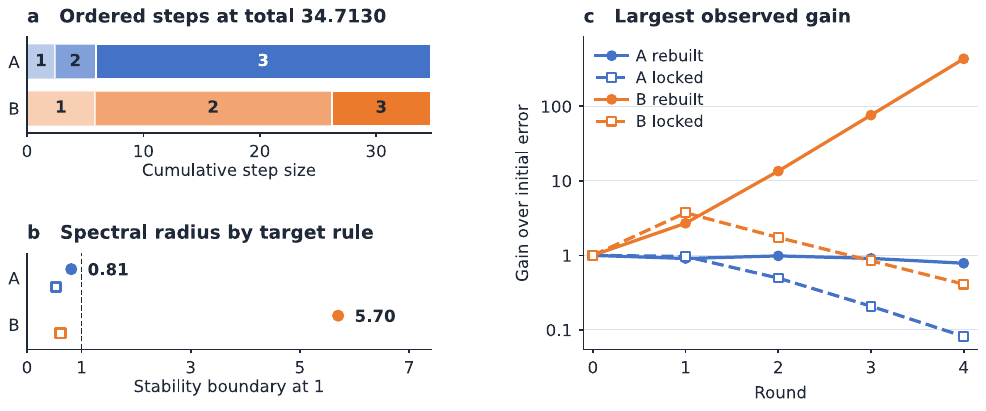}
\caption{\textbf{Two exact fits at the same total step size have opposite stability under rebuilding.} (a) Segment widths give the ordered steps at the root centers. (b) Spectral radii on all 28 symmetric directions. Both schedules attract under locking. (c) Maximum gain over 112 specified perturbations per condition at each round, on a log scale. Schedule B amplifies perturbations initially under both rules. Only rebuilding sustains this growth through round four.}
\label{fig:nominal-stability}
\end{figure*}

\paragraph{Exact and one-step maps.}
Exact Spread realizes $\Sigma^+=A\Sigma A+I$. This map converges from any initial covariance to $\Sigma_*=(I-A^2)^{-1}$. In an eigenbasis of $A$, write $a_i$ for its eigenvalues and $C_*=\operatorname{diag}(s_i)$ with $s_i=a_i^2/(1-a_i^2)$. Define
\begin{align}
R_j(C)&=(jI+2C)^{-1},\quad
D_j(C)=\det(jI+2C)^{-1/2},\nonumber\\
L(C)&=D_1(C)R_1(C)-D_2(C)R_2(C).
\label{eq:matched-response}
\end{align}
One population gradient step of the CF loss at $U$ updates the parameters to $B^+=[I+tL(C)]U$. Here $t\ge0$ is twice the gradient step size of the squared CF loss. The post-Drift covariance then evolves by
\begin{equation}
\mathcal T_t(C)=A[I+tL(C)]C[I+tL(C)]A.
\label{eq:matched-map}
\end{equation}

\paragraph{Reaching the target with one shared step.}
Let $\ell_i=L(C_*)_{ii}>0$ and $\tau_i=(a_i^{-1}-1)/\ell_i$. 

\begin{theorem}[Shared-step reachability]
\label{thm:shared-step}
(i) A single shared step $t\ge0$ satisfies $\mathcal T_t(C_*)=C_*$ if and only if $\tau_1=\cdots=\tau_d$.
(ii) This condition fails for every Drift spectrum with at least three distinct eigenvalues, and for every anisotropic spectrum contained in $(0,1/2]$.
(iii) For every mismatched spectrum there is a relative covariance neighborhood of $C_*$, including non-diagonal covariances, in which no two consecutive iterates can both lie, even when a feedback rule picks an arbitrary nonnegative step each round.
\end{theorem}

Two distinct eigenvalues can still match. For $d=2$, $a_1=1/2$ and some $a_2\approx0.8721$, the common step also makes the target locally attracting in the full covariance space (proofs in Appendix~D).

\paragraph{A seven-dimensional test at the default scale.}
With frequency variance $q$ and heat covariance $hI$, set $m=hq$, $X=qC$ and normalized step $t=2q\gamma$ for learning rate $\gamma$. DriftSpread uses $m=1/d$~\citep[Eq.~(30)]{luo2026drift}. Take $d=7$ and $A=\operatorname{diag}(3/10,3/5,\ldots,3/5)$. The exact post-Drift fixed point and its frozen target are
\[
 X_*=\operatorname{diag}(9/637,9/112,\ldots,9/112),\quad
 H_*=X_*+I/7.
\]
Let $H_g(X)=H_*+g(X-X_*)$. Locking uses $g=0$ and rebuilding uses $g=1$. With exact fitting the next post-Drift covariance is $X^+=AH_g(X)A$. Since $AH_*A=X_*$, the error contracts by a factor at most $0.36g$ in operator norm.

\begin{theorem}[One-step gap and two-step reachability]
\label{thm:default-gap}
From $X_*$ with target $H_*$, the smallest one-step error
$\min_{t\ge0}\|X_*^{-1/2}X^+(t)X_*^{-1/2}-I\|_{\rm op}$
lies in $(0.54950,0.54951)$. Two positive steps suffice for an exact fit, with total $B_*\in(34.71302324,34.71302328)$.
\end{theorem}
The two distinct variances have increasing one-step multipliers. Balancing their opposite relative errors gives the minimax step $t\simeq4.81256$. With two steps the two required second-step lengths agree at a first step near $3.31143$ (Appendix~\ref{app:bandwidth-control}). We now fix their total and allow a third step. This leaves room for distinct paths to the same endpoint.

\begin{theorem}[Opposite stability at equal count and total]
\label{thm:separation}
Under rebuilding ($g=1$), there are two schedules of three positive steps with the same total $B_*$. Each fits $H_*$ exactly and returns to $X_*$. The round-map Jacobians at $X_*$ on the full symmetric covariance space have spectral radii in $(0.8105,0.8111)$ and $(5.6999,5.7002)$, respectively. Hence $X_*$ is locally attracting under the first schedule and unstable under the second.
\end{theorem}

\emph{Proof idea.} With $H$ fixed, the Gaussian CF loss depends on $C$ only through $\det(I+2C)^{-1/2}-2\det(I+C+H)^{-1/2}$. We write $E(R)=\det(R)^{-1/2}R^{-1}$ and use $C=UU^\top$. This gives the factor multiplier $K_t=I+t[E(I+2C)-E(I+C+H)]$ and the update $C^+=K_tCK_t^\top$. At $X_*$, the two variance groups obey $c_{j,a}=k_{j,a}^2c_{j-1,a}$. The certificate sets both final group residuals and $\sum_jt_j-B_*$ to zero. Consider a round perturbation $Y$. We keep $\delta H=gY$ fixed through the inner steps, set $Z=\delta C$ and $V=\delta K_t$, and propagate $Z^+=VCK_t^\top+K_tZK_t^\top+K_tCV^\top$ from $Z_0=Y$. Drift then gives $Y\mapsto AZ_3A^\top$. This uses the finite-step chain rule of Proposition~\ref{prop:general-jacobian} directly on the covariance update. The two fits agree at the nominal point. Their intermediate $C$ and $K_t$, however, differ, and so do their Jacobians. Appendix~E.1 derives $V$, certifies the roots (with their centers), and checks all $2+20+6$ symmetric directions. Finite-sample gradient rescaling can move the nominal fixed point.

\paragraph{Transient growth and local stability.}
Both schedules are locally attracting when locked, with spectral radii $0.533$ and $0.614$. We perturbed $X_*$ along each of 28 symmetric basis directions, with both signs and Frobenius magnitudes $10^{-7}$ and $10^{-6}$. At each round, we divided the distance to the corresponding unperturbed trajectory by the initial distance and took the maximum over these 112 perturbations. For B the first-round maximum was larger under locking ($3.72$) than under rebuilding ($2.70$). By round four it had fallen to $0.41$ under locking and risen to $434$ under rebuilding (Fig.~\ref{fig:nominal-stability}, Appendix~\ref{app:four-round}). These maxima cover the tested directions. In particular, A has one-round operator norm $1.164$ under rebuilding even though every tested basis direction shrank.

Unlike Theorem~\ref{thm:order}, these schedules differ in their individual step sizes. The certificate compares exact fits at equal total and count. Appendix~\ref{app:matched-more} gives additional results on step counts, periodic orbits and long-run rank.

%% file: appendix.tex
\appendix
\section*{Appendices}
\setcounter{table}{0}
\setcounter{figure}{0}
\renewcommand{\theHequation}{appendix.\arabic{equation}}
\renewcommand{\theHtable}{appendix.\arabic{table}}
\renewcommand{\theHfigure}{appendix.\arabic{figure}}
\renewcommand{\thetable}{S\arabic{table}}
\renewcommand{\thefigure}{S\arabic{figure}}
\paragraph{Roadmap.} The following guide links each claim to its supporting analysis.
\begin{itemize}\setlength{\itemsep}{1pt}
\item \textbf{Step order.} Theorem~\ref{thm:order} and its proof are self-contained in Sec.~\ref{sec:scalar}. The result uses a displaced start. Corollary~\ref{cor:stationary} explains the stationary case. Appendix~\ref{app:basin} proves Theorem~\ref{thm:basin} and Appendix~\ref{app:cubic} derives Proposition~\ref{prop:cubic}.
\item \textbf{Shared-step reachability and the default-scale gap} (Theorems~\ref{thm:shared-step}--\ref{thm:default-gap}): proofs in Appendix~\ref{app:matched-heat}; interval certificates in Appendix~\ref{app:bandwidth-control}; finite-step boundary in Appendix~\ref{app:t277-boundary}.
\item \textbf{Stability separation} (Theorem~\ref{thm:separation}): root boxes, Jacobian derivation and all 28 directions in Appendix~\ref{app:bandwidth-control}; four-round finite perturbations under rebuilding and locking in Appendix~\ref{app:four-round}.
\item \textbf{Further matched-heat results} (frequency threshold, two-cycle bias, long-run rank): Appendices~\ref{app:matched-more} and~\ref{app:default-rank-face}.
\item \textbf{Effective energy and rank selection} (Proposition~\ref{prop:snapshot}, Theorems~\ref{thm:kkt}--\ref{thm:diag-flow}): Appendices~\ref{app:selection} and~\ref{app:second-moments}; shared and joint finite clouds in Appendices~\ref{app:finite-sampling}, \ref{app:all-clouds} and~\ref{app:joint-finite-rank}; pre-tanh coordinates and action heads in Appendix~\ref{app:fixed-feature-visual}.
\item \textbf{TD stability and order effects.} Appendix~\ref{app:td} covers linear TD and the stationary neural comparison. Appendix~\ref{app:order} covers ReLU, switching and reward scale. Appendices~\ref{app:intervene} and~\ref{app:forecast} cover interventions and forecasts (see also Appendix~\ref{app:risk}).
\item \textbf{Feedback.} Appendix~\ref{app:feedback} proves Theorem~\ref{thm:pulse} and relates labels to escape (Appendix~\ref{app:escape}).
\item \textbf{Controlled diagnostics and Ring}: Appendices~\ref{app:p2-conditions}, \ref{app:ring-protocol}, \ref{app:ring-sensitivity} and~\ref{app:t309-ring}.
\item \textbf{Finite-sampling diagnostics}: Appendices~\ref{app:t309-gaussian} and~\ref{app:t309-probe}.
\item \textbf{Online critics and policies.} Controlled target replay and forecasts (Appendix~\ref{app:mjc}), two-step reversal (Appendix~\ref{app:control}), reproduction (Appendix~\ref{app:c0}), eight versus one step (Appendix~\ref{app:c1}), Walker2d diagnostic (Appendix~\ref{app:walker-diag}), and stress test with code-path control and preregistration deviations (Appendix~\ref{app:c5}).
\end{itemize}

\section{Static covariance and diagonal flow}
\label{app:selection}
\subsection{What a single step optimizes}\label{sec:spectral}
For an actor $f_\theta(c,z)$ with context $c$ and latent $z$, let $\phi_\theta(\omega\mid c)=\mathbb E_z e^{i\omega^\top f_\theta(c,z)}$. For real noise CF $m_\eta$, define
\[
 C_\eta(\theta)=\mathbb E_{c,\omega}[(1-m_\eta(\omega))|\phi_\theta(\omega\mid c)|^2].
\]

\subsection{Snapshot gradient and population limit}
\begin{proposition}[Snapshot gradient and shared-cloud factor]
\label{prop:snapshot}
Fix the context, latent and frequency laws and a real noise CF $m_\eta$ (for heat, $e^{-\lambda\eta\|\omega\|^2}$). Use the CF and $C_\eta$ defined above. Assume that the actor is differentiable and differentiation under all candidate CF and squared-loss expectations is justified by local integrable domination. The target in the squared CF loss $\mathbb E|\phi_\theta-m_\eta\phi_{\bar\theta}|^2$ is held fixed in differentiation. Then
(i) at each newly constructed snapshot $\bar\theta$, the gradient of the squared CF loss against the stopped heat target equals $\nabla C_\eta(\bar\theta)$;
(ii) if a fresh iid cloud of $N$ latents, drawn given the post-Drift parameters and context, is shared by the candidate and the stopped target, averaging over the cloud multiplies the population gradient integrand at each $(c,\omega)$ by $1-1/N$. Averaging over contexts and frequencies sampled independently of the cloud given the context gives $(1-1/N)\nabla C_\eta(\bar\theta)$, which vanishes at $N=1$;
(iii) additionally suppose the critic is fixed and differentiable, and $\|J_{f_\theta}^\top\nabla_a Q(f_\theta)\|$ is locally dominated by an integrable random variable, where $J_{f_\theta}$ differentiates the actor in $\theta$. With population gradients, one Drift step on half the squared error of size $\epsilon$ toward the stopped Euler target $f_{\bar\theta}+\eta\nabla_a Q(f_{\bar\theta})$ followed by one Spread step of size $\gamma\epsilon$ gives the parameter increment $-\epsilon\nabla F(\theta)+O(\epsilon^2)$ for
\[
F(\theta)=-\eta\,\mathbb E\, Q(f_\theta)+\gamma\, C_\eta(\theta),
\]
with an $O(\epsilon^2)$ remainder per cycle when the population Spread field is locally Lipschitz, the Drift field is locally bounded, and the expected critic value is locally finite. For the conditional mean increment given the initial parameters, with population Drift and the fresh shared Spread cloud of (ii), $\gamma$ is replaced by $\gamma(1-1/N)$.
\end{proposition}

\begin{proof} The residual against the stopped target is $(1-m_\eta)\phi_{\bar\theta}$. Differentiating through the candidate therefore gives the derivative of $C_\eta$. This specializes the fixed-target squared-MMD gradient of \citet[Appendix~C.2]{deng2026drifting}. For the shared cloud, expanding the $N^2$ pairs gives $\mathbb E[|\widehat\phi|^2\mid c,\omega]=N^{-1}+(1-N^{-1})|\phi|^2$ (Appendices~G--H). DriftSpread shares this post-Drift draw across the two CF estimates~\citep[Eqs.~(23)--(25)]{luo2026drift}. The diagonal terms of the cloud expansion are constant. Each off-diagonal term has the population expectation by independence. Differentiating the expectation thus gives (ii). For (iii), the stopped regression gradient at its starting point is $-\eta\mathbb E[J_{f_\theta}^\top\nabla_aQ(f_\theta)]$. Domination identifies this with $-\eta\nabla_\theta\mathbb E Q(f_\theta)$. The Drift displacement is $O(\epsilon)$, so replacing the post-Drift Spread field by its initial value in the increment costs $O(\epsilon^2)$ by local Lipschitz continuity. Conditioning on the post-Drift snapshot and applying (ii) gives the sampled statement.
\end{proof}

In two-axis Gaussian examples, no fixed nonnegative common step matches both axes of the expected covariance for any $N\ge2$. Joint finite sampling can also raise algebraic rank in one Spread step (Appendices~G--J). Finite-difference checks on a small tanh generator confirm Proposition~\ref{prop:snapshot} to within $10^{-10}$. These checks do not extend the Gaussian results to nonlinear networks.

\subsection{Rank selection in Gaussian policies}
\label{sec:rank}

Take $Q(a)=-a^\top K a/2$ with $K\succ0$ and a centered Gaussian actor with covariance $\Sigma\succeq0$. Let $b\ge0$ be the effective spectral coefficient of Proposition~\ref{prop:snapshot}. The energy then becomes
\[
F(\Sigma)=\frac\eta2\operatorname{tr}(K\Sigma)+b\,\mathbb E_\rho\bigl[(1-m_\eta)e^{-\omega^\top\Sigma\omega}\bigr].
\]

\begin{theorem}[Optimality on the PSD cone]
\label{thm:kkt}
Fix the context and frequency law $\rho$; let $\eta>0$, $K\succ0$, $b\ge0$, and let $m$ be real with $w=1-m\in[0,2]$ and $\mathbb E_\rho[w\|\omega\|^2]<\infty$. Then $\Sigma\succeq0$ minimizes $F$ if and only if $G(\Sigma)\succeq0$ and $G(\Sigma)\Sigma=0$, where
\[
G(\Sigma)=\frac{\eta K}{2}-b\int w(\omega)\,\omega\omega^\top e^{-\omega^\top\Sigma\omega}\,\rho(d\omega).
\]
For $b>0$ the minimizer is unique if, for every nonzero symmetric $D$, the weighted frequency measure assigns positive mass to $\{\omega:\omega^\top D\omega\ne0\}$. For $b=0$ the unique minimizer is $\Sigma=0$.
\end{theorem}

\begin{theorem}[Diagonal flow]
\label{thm:diag-flow}
Under the assumptions of Theorem~\ref{thm:kkt}, let $K$ be positive diagonal and $a_i=\sigma_i z_i$ with independent standard normal $z_i$ and $\sigma_i(0)>0$, and assume $\mathbb E_\rho[w\|\omega\|^4]<\infty$. Along the Euclidean $\sigma$-gradient flow, with $x_i=\sigma_i^2$, $F(x(t))\to\min_{x\ge0}F(x)$, and if the diagonal minimizer $x_*$ is unique then $x(t)\to x_*$. For a general nonradial $\rho$, diagonal and full PSD minima may differ.
\end{theorem}

\paragraph{Static covariance optimality.}
Use the assumptions of Theorem~\ref{thm:kkt}. The objective is convex because the exponential is convex in its affine covariance argument and $bw\geq0$. It is continuous on the PSD cone by dominated convergence. The lower bound $F(\Sigma)\geq\eta\lambda_{\min}(K)\operatorname{tr}(\Sigma)/2$ gives bounded sublevel sets and hence existence. Along every feasible line segment, differentiation under the integral is dominated by the weighted second moment and gives the directional derivative $\langle G(\Sigma),Z-\Sigma\rangle$ toward $Z\succeq0$. Convexity makes its nonnegativity for all $Z\succeq0$ necessary and sufficient for optimality. Taking $Z=0$ and $Z=2\Sigma$ gives $\langle G,\Sigma\rangle=0$. Rank-one choices of $Z$ then give $G\succeq0$. For PSD $G$ and $\Sigma$, the trace pairing is $\|G^{1/2}\Sigma^{1/2}\|_F^2$, so zero trace is equivalent to $G\Sigma=0$. Conversely, these two conditions give the directional inequality for every feasible $Z$. If $b>0$ and the weighted frequency measure separates every nonzero symmetric difference, the exponential has a strict Jensen inequality on positive-measure frequencies for any two distinct covariances. This gives strict convexity and uniqueness.

\paragraph{Diagonal dynamics.}
The following second-moment and selection statements concern a fixed quadratic critic with positive diagonal $K$, $\eta>0$, $b\geq0$, $0\leq w\leq2$, $\int w\|\omega\|^2d\rho<\infty$, and $x(0)>0$. Gaussianity specifies the actor latent $z$, not the frequency law $\rho$. Set $x_i=\sigma_i^2$, $a_i=\eta K_{ii}/2>0$, and $v_i=\omega_i^2$. Then
\[
 F(x)=a^\top x+b\int we^{-v^\top x}d\rho,\qquad
 \dot x_i=-4x_i\partial_iF(x).
\]
This is the specified diagonal Euclidean $\sigma$-flow. Its covariance rank is $\operatorname{rank}(\operatorname{diag}(x))$.

\paragraph{Positive trajectories and objective gap.}
Write $M_2=\int w\|\omega\|^2d\rho$. The bound $|\partial_iF|\leq a_i+bM_2$ and the interior Hessian bound $ws^2e^{-ms}\leq ws/(em)$, where $s=\sum_i v_i$ and $x_i\geq m>0$, give interior local Lipschitz regularity. Integration of the logarithmic equation gives $x_i(t)\geq x_i(0)e^{-4(a_i+bM_2)t}>0$ at finite times. Since $\dot F=-4\sum_i x_i(\partial_iF)^2\leq0$ and $F\geq a^\top x$, the trajectory is bounded and extends uniquely to every $t\geq0$.

For a closed-domain minimizer $p\geq0$, define
\[
 D(p\Vert x)=\sum_i[p_i\log(p_i/x_i)-p_i+x_i],
\]
with summand $x_i$ when $p_i=0$. Convexity gives $\dot D\leq-4g(t)$ for $g(t)=F(x(t))-\min F$. Thus
\[
 0\leq g(t)\leq \frac{D(p\Vert x(0))}{4t},\qquad
 t g(t)\longrightarrow0.
\]
Indeed $g$ is nonincreasing and integrable, and $tg(t)\leq2\int_{t/2}^t g(u)du\to0$. Both $O(1/t)$ and $o(1/t)$ describe only the objective gap. Every cluster point minimizes the diagonal energy. Uniqueness therefore implies convergence as in Theorem~\ref{thm:diag-flow}. The Bregman potential and general descent framework are due to ABB \cite{abb2004}, author-manuscript identity (24) and Proposition 4.1. The fourth-moment convex-extension mapping for this integral energy is local. The positive trajectories and boundary-comparator bounds under second moments are the direct arguments above; the boundary rates below also come from local calculations. ABB Corollary 4.1 assumes a linear objective and cannot supply these nonlinear-energy rates or its projection selection.

\paragraph{Zero spectral coefficient.}
When $b=0$, $F=a^\top x$ is linear and has unique minimizer $0$. The specified flow is $x_i(t)=x_i(0)e^{-4a_it}$ and converges to $0$.

\paragraph{Selection for $b>0$.}
Let $S=\arg\min_{x\geq0}F(x)$ and $I=\{i:\exists p\in S,\ p_i>0\}$. For $p,q\in S$, Jensen equality gives $v^\top(p-q)=0$ for $w\,d\rho$ almost every frequency and $a^\top(p-q)=0$. Hence
\[
 (p-q)^\top[\log x(t)-\log x(0)]=0.
\]
Monotonicity of $D(p\Vert x(t))$ implies, when $p_i>0$,
\[
 x_i(t)\geq p_i\exp[-1-D(p\Vert x(0))/p_i]>0.
\]
Every cluster point $q$ therefore has support exactly $I$. Taking a subsequence in the logarithmic invariant yields
\[
 \sum_{i\in I}(p_i-q_i)\log[q_i/x_i(0)]=0,\quad p\in S.
\]
This is the convex first-order necessary and sufficient condition, holding with equality, for minimizing $D(\cdot\Vert x(0))$ on $S$. Strict convexity of that divergence makes its minimizer unique. Boundedness then yields full-trajectory convergence to
\[
 x_\infty=\arg\min_{p\in S}D(p\Vert x(0)).
\]
If $I$ is empty, $S=\{0\}$ directly. The limit has maximum support within the fixed closed-domain optimum set, so its diagonal covariance rank is $|I|$. The dual-subspace projection mechanism is due to Gunasekar et al.\ \cite{gunasekar2018}, Sections 2.2--2.3, equations (5), (6) and (10). Their projection theorem requires realizable linear prediction and a limiting iterate with zero loss, under its stated loss and potential assumptions. The entropy-potential simplex example immediately follows Theorem 1a; Example 2 concerns primal momentum. The local argument here supplies the optimum set, second-moment positive trajectories, convergence and closed-domain maximum support for this integral energy. Its projection characterization is consistent with the known Bregman characterization; ABB's linear-objective Corollary 4.1 does not imply it.

\paragraph{A legal nonunique example.}
Take $\rho$ to be the point mass at $(1,1)$ and a Gaussian heat weight with value $w_0>0$. Choose $a=(1,1)$ and $b=2/w_0>0$. With $s=x_1+x_2$,
\[
 F(x)=s+2e^{-s},\qquad S=\{x\geq0:x_1+x_2=\log2\}.
\]
The two logarithmic derivatives agree, so $x_1/x_2$ is conserved and $\dot s=-4s(1-2e^{-s})$. From any positive initial point $s$ approaches $\log2$, giving
\[
 x_\infty=\frac{\log2}{ x_1(0)+x_2(0)}x(0),\qquad
 \operatorname{rank}(\operatorname{diag}(x_\infty))=2.
\]
The same optimum segment contains rank-one endpoints. This example uses a non-Gaussian frequency law permitted by the second-moment assumptions, separately from P1's Gaussian frequency experiment.

For the convex first-order criterion, see \citet[Sec.~4.2.3]{boyd2004convex}. For $b>0$, strict convexity is controlled by active-frequency separation. The integral Hessian $b\int wvv^\top e^{-v^\top x}d\rho$ being positive definite is a sufficient interior condition. Full-support Gaussian frequencies with Gaussian heat supply a sufficient separation condition. The selection statement is restricted to this fixed diagonal energy and continuous flow. Finite-step SGD, Adam, arbitrary factors, and full PSD dynamics remain outside its scope.

\section{Matched second moments and scalar critical rates}
\label{app:second-moments}
Fix $p\in(3,5)$, $b,c>0$ and $x(0)>0$. Write $x=\sigma^2$. With $w(\omega)=1-e^{-c\omega^2}$ and $a$ the linear coefficient of the variance, set
\[
 F(x)=ax+b\mathbb E[we^{-x\omega^2}],\quad
 \dot x=-4x\partial_xF(x),
\]
\[
 \dot\sigma=-2\sigma\left.\partial_xF(x)\right|_{x=\sigma^2}.
\]

Let $Z_p=\sum_{n\geq1}n^{-p}$ and assign probability $n^{-p}/Z_p$ to $\omega=\lambda n$. Then
\[
 M_2(p,\lambda)=\frac{\lambda^2}{ Z_p}\sum_{n\geq1}n^{2-p}(1-e^{-c\lambda^2n^2}).
\]
This function is continuous and strictly increasing in $\lambda>0$, tends to zero as $\lambda\downarrow0$, and tends to infinity as $\lambda\to\infty$. For a fixed $m>0$, choose the unique $\lambda_p$ with $M_2(p,\lambda_p)=m$. The choice $m=M_2(4,1)$ gives $\lambda_4=1$ by this definition and uniqueness. Across $p$, reselect $\lambda_p$ to match $M_2$ and use the same critical parameter $a=bm$, $b,c$ and initial value.
The weighted second moment is finite, whereas the weighted fourth moment diverges.

Put $\beta=(p-3)/2\in(0,1)$. At criticality,
\begin{align*}
 \partial_xF(x)&=\frac{b\lambda_p^2}{ Z_p}\sum_{n\geq1}n^{2-p}
 (1-e^{-c\lambda_p^2n^2})\\
 &\hspace{25mm}\cdot(1-e^{-x\lambda_p^2n^2}).
\end{align*}
For $h=\lambda_p\sqrt{x}$ and $\phi_p(u)=u^{2-p}(1-e^{-u^2})$, the unweighted sum is $h^{p-3}h\sum_{n\geq1}\phi_p(nh)$. For fixed $p$, the endpoint bounds are
\[
 h\sum_{nh\leq\varepsilon}\phi_p(nh)
 \leq\max\left(1,\frac{1}{5-p}\right)\varepsilon^{5-p},
\]
\[
 h\sum_{nh\geq R}\phi_p(nh)
 \leq \frac{2^{p-3}}{ p-3}R^{3-p},\qquad 0<h\leq R/2.
\]
Both constants depend on the fixed $p$; they diverge at their respective endpoints. Continuity on compact subintervals and these bounds give the Riemann-sum limit. Substitution $v=u^2$ and integration by parts give
\[
 \int_0^\infty\phi_p(u)du=\frac{\Gamma(1-\beta)}{2\beta}.
\]
Restoring the heat weight subtracts a term bounded by
\[
 x\lambda_p^2\sum_{n\geq1}n^{4-p}e^{-c\lambda_p^2n^2}=O(x)
\]
inside the sum, with constant depending on fixed $p,c,\lambda_p$. Therefore
\[
 \partial_xF(x)\sim k_px^\beta,\qquad
 k_p=\frac{b\lambda_p^{p-1}}{ Z_p}\frac{\Gamma(1-\beta)}{2\beta}.
\]
The positive trajectory decreases to zero. Since
\[
 \frac{d}{ dt}x^{-\beta}=4\beta\frac{\partial_xF(x)}{ x^\beta}\longrightarrow4\beta k_p,
\]
we obtain
\[
 x(t)\sim(4\beta k_pt)^{-1/\beta},
\]
\[
 F(x(t))-F(0)\sim\frac{k_p}{1+\beta}x(t)^{1+\beta}.
\]
For $p=7/2,4,9/2$, the variance exponents are respectively $4,2,4/3$ and the objective-gap exponents are $5,3,7/3$. At $p=4$, $\lambda_4=1$ under the specified definition of $m$, and $k_4=b\sqrt{\pi}/Z_4$, giving
\[
 t^2x(t)\longrightarrow\frac{Z_4^2}{4b^2\pi},\qquad
 t^3[F(x(t))-F(0)]\longrightarrow\frac{Z_4^2}{12b^2\pi}.
\]
Thus the same $M_2$ and critical parameter do not determine the critical rate. The objective gradient $\partial_xF$ is not locally Lipschitz at zero because $0<\beta<1$. ABB's author-manuscript condition (16) is consequently unavailable, and its Section 4.3 Proposition 4.2 cannot directly supply these rates or constants. These are direct scalar calculations, not consequences of Theorem~\ref{thm:diag-flow} or the cited precedents. Finite-step SGD, Adam, and general multidimensional frequency laws remain outside this example.

\input{t277_boundary.tex}

\input{t277_matched_heat_proof.tex}
\input{t277_bandwidth_control_proof.tex}
\input{t277_longrun_proof.tex}
\input{t277_default_rank_face_proof.tex}
\input{t277_high_a_proof.tex}
\input{t277_finite_sampling_proof.tex}
\input{t277_all_cloud_proof.tex}
\input{t277_ring_endpoint_sensitivity.tex}

\input{t309_frozen_diagnostics.tex}
\input{t277_joint_finite_rank.tex}
\input{t277_fixed_features_visual.tex}

\section{Four-round perturbation diagnostic}
\label{app:four-round}
Each run starts from the seven-dimensional nominal covariance plus or minus a normalized symmetric basis direction, scaled to Frobenius norm $10^{-7}$ or $10^{-6}$. The basis has seven diagonal and 21 off-diagonal directions. We test the two schedules at their double-precision root-box centers with either locking or rebuilding. For each condition we use a separately evolved unperturbed reference with the same schedule and rule. The ratio is the Frobenius distance to that reference divided by the initial perturbation norm. We verified positive definiteness at each recorded step. These runs cover the specified finite directions, magnitudes and four rounds.
\par\smallskip\noindent\begin{minipage}{\columnwidth}
\expandafter\def\csname @captype\endcsname{table}
\centering\small
\caption{Maximum deviation ratios by condition. Each row contains 56 trajectories.}
\begin{tabular}{@{}lllrrrr@{}}
\toprule
Fit & Rule & Size & R1 & R2 & R3 & R4\\
\midrule
A & locked & $10^{-7}$ & 0.9658 & 0.4955 & 0.2076 & 0.08168 \\
A & locked & $10^{-6}$ & 0.9658 & 0.4955 & 0.2076 & 0.08169 \\
A & rebuilt & $10^{-7}$ & 0.9073 & 0.9832 & 0.9099 & 0.7836 \\
A & rebuilt & $10^{-6}$ & 0.9073 & 0.9833 & 0.9099 & 0.7837 \\
B & locked & $10^{-7}$ & 3.723 & 1.737 & 0.8453 & 0.4105 \\
B & locked & $10^{-6}$ & 3.723 & 1.738 & 0.8455 & 0.4106 \\
B & rebuilt & $10^{-7}$ & 2.697 & 13.5 & 76.2 & 434.1 \\
B & rebuilt & $10^{-6}$ & 2.697 & 13.5 & 76.21 & 434.3 \\
\bottomrule
\end{tabular}
\end{minipage}\par

\section{Finite-sampling SGD conditions}
\label{app:p2-conditions}
Table~\ref{tab:p2_v2} reports the prespecified two-dimensional plain SGD experiment with exact frequency integration and finite latent clouds. The four conditions share the initial RNG state within each of three seed blocks. The results comprise $240{,}000$ cycles and $480{,}000$ parameter steps. All terminal variances are positive. The accompanying code includes the full 2,000-cycle tail for every run and a runner that recomputes the endpoint and tail statistics.

\begin{table}[t]
\centering\small
\begin{tabular}{@{}cccll@{}}\toprule
$N$ & $\beta$ & $b$ & Direction 1 & Direction 2\\\midrule
2 & $1/4$ & $1/8$ & small & small\\
2 & $1/2$ & $1/4$ & small & small\\
32 & $1/4$ & $31/128$ & small & small\\
32 & $1/2$ & $31/64$ & small & maintained\\
\bottomrule\end{tabular}
\caption{Finite-step SGD (P2). All three paired seeds agree within each condition. Over the final 2000 cycles, small means maximum variance $\le 10^{-6}$ and maintained means minimum variance $\ge 10^{-4}$. $b=\beta(1-1/N)$.}
\label{tab:p2_v2}
\end{table}

\section{Neural Ring protocol and full endpoints}
\label{app:ring-protocol}

NR1 tests whether optimizer-state organization can matter beyond the two-parameter Gaussian actor. The task follows the ring critic of DriftSpread~\citep[Appendix~E.1]{luo2026drift}: Q(a)=-(||a||\ensuremath{{}^2}-1.6\ensuremath{{}^2})\ensuremath{{}^2}/(4*.8\ensuremath{{}^2}), temperature .25 and exact critic-flow duration .025. Our declared paper-derived implementation uses a .8z residual 2-64(tanh)-64(tanh)-2 actor with 4482 trainable parameters. Its initialization and optimizer settings are specified below. The ring critic is nonquadratic and the actor is nonlinear; the Gaussian rank and diagonal-flow theorems do not apply to its learning trajectory.

Four prespecified arms use seeds 0, 1, and 2, paired initial arrays and indexed random streams: D0, Drift-only SGD; S1, sequential Drift/Spread SGD; AS, sequential Adam with shared moments and time counter; AP, sequential Adam with separate moments and counters per phase. D0/S1 use learning rate .025, and both phases of AS/AP use .001 with decays $(.9,.999)$ and stabilizer $10^{-8}$. Each NR1 run completes 400 streaming cycles and draws 2,048 fresh training latents per cycle. S1, AS, and AP also draw 128 frequencies from $\mathcal N(0,40I_2)$ for Spread and reuse that cycle's Drift latents. This differs from drawing a conditionally iid fresh Spread cloud after Drift. There are 8,400 main phase updates across 12 runs. These are streaming cycles, not dataset epochs. AS/AP isolates the declared state-organization intervention, including the time counter; it does not isolate an individual moment. SGD-versus-Adam comparisons also change learning rate. Both validation scores favor S1 at matched cycles and D0 at matched optimizer calls (2--400), in all three seeds. S1 takes longer over the recorded 400-cycle runs. Without intermediate timestamps, equal-time rankings remain unresolved (Appendix~I).

The cycle-400 evaluation uses 4,096 generated actions, 4,096 independent Boltzmann-reference actions and 256 held-out frequencies from the same law, using an independent stream and a common bank across arms within each seed. Joint CF discrepancy is the mean squared empirical CF difference over those frequencies. Radial KS compares generated squared radii to the analytic truncated-normal reference CDF; it is a one-sample radial statistic, not a two-sample or full-joint-law test. Mean Q is the analytic ring critic averaged on generated actions, not an environment return. Final, validation, training and display random streams are separate. No best final iterate or seed was selected. The reference law is evaluation-only.

\begin{table}[htbp]
\caption{Ring endpoints (three fixed seeds). Entries give the mean with sample standard deviation beneath it. Joint CF is the squared discrepancy. AD and AZ are follow-up controls.}
\centering\small
\setlength{\tabcolsep}{4pt}
\begin{tabular*}{\columnwidth}{@{\extracolsep{\fill}}lrrr@{}}
\toprule
Arm & Joint CF & Radial KS & Mean $Q$\\
\midrule
D0 & \shortstack[r]{0.025930\\[-1pt]\textcolor[gray]{.36}{\ensuremath{\pm}0.006566}} & \shortstack[r]{0.626869\\[-1pt]\textcolor[gray]{.36}{\ensuremath{\pm}0.007652}} & \shortstack[r]{-1.264962\\[-1pt]\textcolor[gray]{.36}{\ensuremath{\pm}0.012022}}\\[2pt]
S1 & \shortstack[r]{0.025810\\[-1pt]\textcolor[gray]{.36}{\ensuremath{\pm}0.006520}} & \shortstack[r]{0.625174\\[-1pt]\textcolor[gray]{.36}{\ensuremath{\pm}0.007900}} & \shortstack[r]{-1.265541\\[-1pt]\textcolor[gray]{.36}{\ensuremath{\pm}0.012072}}\\[2pt]
\addlinespace[3pt]
AS & \shortstack[r]{0.001053\\[-1pt]\textcolor[gray]{.36}{\ensuremath{\pm}0.000352}} & \shortstack[r]{0.077684\\[-1pt]\textcolor[gray]{.36}{\ensuremath{\pm}0.025039}} & \shortstack[r]{-0.128124\\[-1pt]\textcolor[gray]{.36}{\ensuremath{\pm}0.007608}}\\[2pt]
AP & \shortstack[r]{0.004112\\[-1pt]\textcolor[gray]{.36}{\ensuremath{\pm}0.000621}} & \shortstack[r]{0.211897\\[-1pt]\textcolor[gray]{.36}{\ensuremath{\pm}0.020216}} & \shortstack[r]{-0.465256\\[-1pt]\textcolor[gray]{.36}{\ensuremath{\pm}0.011286}}\\[2pt]
\addlinespace[3pt]
AD & \shortstack[r]{0.008232\\[-1pt]\textcolor[gray]{.36}{\ensuremath{\pm}0.000887}} & \shortstack[r]{0.357878\\[-1pt]\textcolor[gray]{.36}{\ensuremath{\pm}0.009654}} & \shortstack[r]{-0.024577\\[-1pt]\textcolor[gray]{.36}{\ensuremath{\pm}0.001941}}\\[2pt]
AZ & \shortstack[r]{0.008690\\[-1pt]\textcolor[gray]{.36}{\ensuremath{\pm}0.000623}} & \shortstack[r]{0.373960\\[-1pt]\textcolor[gray]{.36}{\ensuremath{\pm}0.019700}} & \shortstack[r]{-0.017672\\[-1pt]\textcolor[gray]{.36}{\ensuremath{\pm}0.002110}}\\[2pt]
\bottomrule
\end{tabular*}
\end{table}

At cycle 400, both final discrepancy scores are lower for AS than AP in every paired seed. AP-minus-AS differences are $.003059\pm.000914$ for CF and $.134213\pm.005278$ for radial KS (paired mean and sample standard deviation). These are descriptive outcomes under the reused-cloud protocol.

The follow-up reuses the AS endpoints and adds Adam Drift-only (AD) and a shared-state arm (AZ) with a second Adam call using explicit zero gradients. AS and AZ use the same learning rate and 800 calls per seed. Each AZ zero-gradient call advances the state and moves the parameters. AS-minus-AZ differences are $-.007637\pm.000673$ for CF and $-.296276\pm.010792$ for radial KS, both lower for AS in all three pairs. In the first-cycle replay, AZ already lowers the fixed-target loss (Appendix~I). The active gradient changes subsequent moments and computation. AD already forms a narrow ring, and AD and AZ have higher mean critic values despite larger distribution discrepancies.

We retain final scores and separate display actions for the twelve original runs. AD and AZ also retain final evaluation arrays. Actor weights and the original twelve final arrays are unavailable. In a post-hoc check conditional on the trained policies, simultaneous 95\% bounds for final action sampling place AS below AP, AD, and AZ in radial KS at each fixed seed. The D0--S1 and AD--AZ intervals include zero at every seed. Appendix~I also checks CF estimator and evaluation-sample sensitivity.

\section{MuJoCo reproduction of the single-step baseline}
\label{app:c0}
We ran the official JAX implementation with its MuJoCo-v3 protocol on Hopper, Walker2d and HalfCheetah, seeds 0--4, $10^6$ environment steps each, evaluating 10 episodes every $10^4$ steps, on an RTX~5090 (the original used an RTX~4090). Per-seed returns of the original paper are not available, so the reference is the mean and standard deviation read from its learning curves, widened by the reading error. The acceptance rule was that our five-seed mean at $10^6$ steps lie inside that band.

\begin{table}[ht]
\centering\small
\caption{Five-seed endpoint return (mean $\pm$ sample SD) against the band read from the published curves.}
\label{tab:c0}
\begin{tabular}{lrrc}
\toprule
Task & ours & reference band & inside\\
\midrule
Hopper & $3798\pm474$ & $[3493, 4076]$ & yes\\
Walker2d & $5205\pm1203$ & $[5456, 6732]$ & no\\
HalfCheetah & $14162\pm2754$ & $[14261, 16090]$ & no\\
\bottomrule
\end{tabular}
\end{table}

Each miss traces to one seed: HalfCheetah seed~3 plateaued near $9{,}300$ (the other four average about $15{,}380$), and Walker2d seed~1 had an endpoint of $3{,}145$ but a last-ten mean of $5{,}600$. All seeds are kept and the fixed rule records two misses. The reading-based reference cannot establish a population difference, and we found no implementation error after checking configurations, update counts and numerical health. Comparisons in Sec.~\ref{sec:mujoco} therefore use our own runs as the baseline.

\section{Eight versus one Spread step on MuJoCo}
\label{app:c1}
The $k=8$ arm keeps the post-Drift CF target, particles and frequencies fixed across the eight inner steps and uses one-eighth of the original Spread learning rate per step, with the shared Adam optimizer unchanged. Equal summed learning rate does not imply equal Adam displacement. The primary metric, fixed before the runs, is the mean of the last ten evaluations (910k--1M steps); Table~\ref{tab:c1-seeds} lists every pair. The endpoint metric is also reported in the released results and does not change any conclusion.

\begin{table}[ht]
\centering\small\setlength{\tabcolsep}{4pt}
\caption{Per-seed last-ten mean return, $k=1$ / $k=8$.}
\label{tab:c1-seeds}
\begin{tabular}{lrrr}
\toprule
Seed & Hopper & Walker2d & HalfCheetah\\
\midrule
0 & 3728 / 3554 & 5815 / 5735 & 14696 / 12246\\
1 & 3291 / 3633 & 5600 / 5537 & 15416 / 14620\\
2 & 3713 / 3663 & 6256 / 4825 & 15561 / 10061\\
3 & 3187 / 3660 & 5757 / 4898 & 9311 / 14207\\
4 & 4054 / 3729 & 5480 / 4991 & 15621 / 15301\\
\bottomrule
\end{tabular}
\end{table}

Two-sided exact sign tests give $p=1.00$ (Hopper), $0.0625$ (Walker2d, the smallest attainable with five pairs) and $0.375$ (HalfCheetah); no correction across tasks is applied and no pooled test was run. The $k=8$ runs took $2.79$--$2.93\times$ the wall-clock time of $k=1$.

\section{Preregistered sensitivity diagnostic on Walker2d}
\label{app:walker-diag}
\paragraph{Protocol.} The metric, perturbation size, number of rounds and decision rule were committed before the formal runs. For each seed, 64 states are frozen from the common $10^4$-step random warmup, with 128 fixed latent draws per state. Every $10^4$ steps, a cloned learner is perturbed along four normalized random actor-parameter directions (relative size $10^{-3}$, applied to the online and published actor), and the reference and perturbed clones each run $R=4$ full critic--Drift--Spread updates with shared batches and random keys. The gain of round $r$ is the Frobenius distance between the two stacks of conditional action covariances (of $\tanh$ of the generator output) divided by the initial distance. The live learner, replay contents and random state were verified unchanged by hashing, and the returns of the instrumented runs coincide with the uninstrumented runs at all 100 evaluations.

\paragraph{Primary result.} For each run, $S$ is the time average over 100k--1M of the direction-median of the log round-4 gain. The paired differences $S_8-S_1$ were $-0.00009$, $-0.00188$, $+0.00123$, $+0.00057$, $+0.00124$ for seeds 0--4 (mean $+0.00022$, 95\% $t$ interval $[-0.00139, 0.00182]$). The preregistered rule (support if at least four of five are positive and the interval excludes zero) classifies this as not supported. Mean $S$ was $-0.0234$ for $k=1$ and $-0.0232$ for $k=8$, so perturbations contracted in both settings.

\paragraph{Linear-regime check.} At 100k, 500k and 1M steps the gain was recomputed with relative size $10^{-4}$. The direction-median ratio of round-4 gains lay in $[0.8,1.2]$ at 28 of 30 checkpoints and outside at two ($1.29$ and $1.56$), which by the preregistered rule would lower any positive conclusion by one level; the conclusion was already negative.

\paragraph{Denser scale check and first stress-test attempt.} We planned a preregistered stress test that multiplies the Spread learning rate (verified to leave the critic and Drift updates of the same input state bit-identical) and asks whether the diagnostic rises above one before return collapse. Its rule required the gain ratio between perturbation sizes $\epsilon/10$ and $\epsilon$ to lie in $[0.8,1.2]$ at every diagnostic point, for $\epsilon=10^{-3}$ or $10^{-4}$. In the first pilot (Walker2d, seed~0, $k=1$, default learning rate, $2\times10^5$ steps, diagnostics every $5\times10^3$ steps), 74 of 78 checks passed, but the direction-median ratio was $2.64$ and $1.75$ at two points for $\epsilon=10^{-3}$ and $2.20$ and $0.68$ at two points for $\epsilon=10^{-4}$, with single-direction ratios up to $4.3$. Both candidates therefore failed and this first version stopped before any high-learning-rate run. Later debugging traced the scale dependence to branch switches in the piecewise-smooth update. The Walker2d results above should therefore be read as finite-perturbation measurements at $\epsilon=10^{-3}$; a revised stress test with a branch-locked diagnostic is reported in Appendix~\ref{app:c5}.

\paragraph{Descriptive quantities.} Across 100k--1M, the mean per-state pre-tanh variance was $0.077$--$0.081$ for $k=1$ and $0.134$--$0.140$ for $k=8$, and the mean effective rank $2.56$--$2.67$ and $2.69$--$3.08$ respectively, with $k=8$ higher in every pair. The rank correlation between per-seed $S_8-S_1$ and the return difference was $-0.7$ ($n=5$, exploratory). Around the largest drop in each run's evaluation return, the round-4 gain rose in the preceding interval in only two of ten runs. These summaries were not preregistered and are not causal.

\section{Stress test at larger Spread scales}\label{app:c5}

\paragraph{Protocol.}
We multiplied the Spread (actor) learning rate by $m\in\{2,4\}$ on Walker2d-v3 and Hopper-v3 and compared $k{=}1$ with $k{=}8$ (each inner step $1/8$ of the total Spread step, fixed post-Drift target, shared Adam state) over seeds 0--4, giving 40 runs of $10^6$ environment steps. All other hyperparameters are the tuned $k{=}1$ values. Return is the mean of the ten evaluations in $[910\text{k}, 1\text{M}]$. A run \emph{collapses} if, after 100k steps, three consecutive evaluations fall below a frozen threshold; this is an operational event and may reflect delayed learning rather than irreversible divergence. All seeds are retained. The questions, decision rules and analysis code were frozen before the 40 runs started.

\paragraph{Branch-locked diagnostic.}
The first attempt (Appendix~\ref{app:walker-diag}) stopped because the four-round gain depended on the perturbation size. Debugging on frozen snapshots traced the spikes to switches between branches of the piecewise-smooth update: the twin-critic minimum, the C51 target-head selection, and the floor, ceiling and clipping operations of the categorical projection. The revised diagnostic records every branch decision of the unperturbed four-round update, holds them fixed for the perturbed copy, and runs in float64 on a clone, so live float32 training is untouched (checked by live/replay/RNG hashes). It is therefore the gain of the active smooth piece. On frozen snapshots, locking removed all historical spikes, with locked-gain ratios between $\varepsilon$ and $10^{-7}$ in $[0.99988, 1.00004]$.

\paragraph{Deviations from the preregistration.}
(i) The preregistered scale gate for the branch-locked sensitivity diagnostic failed at one point: at $m{=}1$, 10k steps, two of four directions had initial distance below the preset validity floor $10^{-10}$ at $\varepsilon{=}10^{-7}$ ($6.89\times10^{-11}$, $8.51\times10^{-11}$), so the ratio was not computable; the other two ratios were $1.017$ and $1.002$, and all other 59 valid gate points had direction-median ratios within $[0.8,1.2]$. After seeing this, the authors restored the early-warning question (Q-A) without changing the diagnostic, the floor or the threshold; Q-A results below hold \emph{under this deviation}. (ii) The preregistered grid rule gave $m\in\{1,4\}$; after the return-only pilot ladder the authors fixed $\{2,4\}$ before the formal runs. Both revisions are recorded in the preregistration history.

\begin{table*}[t]
\centering
\caption{Stress test, return (mean $\pm$ SD over five seeds) and collapse counts ($k{=}1$ / $k{=}8$, out of five). Differences are $k{=}8$ minus $k{=}1$, paired by seed, with uncorrected 95\% $t$ intervals.}
\label{tab:c5}
\small
\setlength{\tabcolsep}{7pt}
\begin{tabular}{llrrrc}
\toprule
Task & $m$ & $k{=}1$ & $k{=}8$ & Difference [CI] & Collapses \\
\midrule
Walker2d & 2 & $5856\pm712$ & $5354\pm819$ & $-502$ [$-1080$, $77$] & 1 / 1 \\
Walker2d & 4 & $5798\pm1102$ & $5761\pm283$ & $-38$ [$-1753$, $1678$] & 0 / 0 \\
Hopper & 2 & $3869\pm81$ & $3505\pm310$ & $-364$ [$-685$, $-43$] & 0 / 2 \\
Hopper & 4 & $3952\pm145$ & $3295\pm912$ & $-657$ [$-1797$, $483$] & 2 / 2 \\
\bottomrule
\end{tabular}
\end{table*}

\paragraph{Return (Q-B).}
Table~\ref{tab:c5}: $k{=}8$ had lower mean return in all four cells (paired differences negative in 5/5 seeds for Walker $m{=}2$ and Hopper $m{=}2,4$, exact sign test $p{=}0.0625$ each; 4/5 for Walker $m{=}4$, $p{=}0.375$). No cell met the preregistered support criterion, and no multiple-comparison correction was applied. We therefore read this as absence of a gain from $k{=}8$, not as evidence of degradation.

\paragraph{Code-path control.}
The formal $k{=}1$ runs used the original single-step code, while $k{=}8$ used the multistep code. After seeing the results, we reran the only cell whose interval excluded zero (Hopper, $m{=}2$) with $k{=}1$ on the multistep path (one inner step), seeds 0--4, under a decision rule frozen before launch. The difference $k{=}8-k{=}1$ became $-116$ [$-523$, $290$] (negative in 4/5 seeds), meeting the frozen rule for ``sign does not depend on the code path'' but no longer excluding zero. Switching the $k{=}1$ code path alone changed mean return by $-247$ [$-904$, $410$] and raised the seed SD from $81$ to $564$. Implementation-level variation is thus of the same order as the effect of $k$, which is why we report only the absence of a gain.

\paragraph{Early warning (Q-A).}
For each run, $W$ is the time-maximum, from 100k steps on, of the direction-median log four-round gain of the branch-locked diagnostic (float64 clone, $\varepsilon{=}10^{-6}$, $R{=}4$, 64 states $\times$ 128 latents, every 10k steps), restricted to the window before collapse or a matched window. Over the 40 runs (8 with a collapse, all 40 $W$ valid), the pooled AUC for separating collapsed from non-collapsed runs was $0.41$ (run-level bootstrap 95\% CI $[0.19, 0.65]$), and only 1 of 8 collapses was preceded by an alarm. Under the deviation above, the diagnostic does not anticipate collapses. The locked gain measures local four-round amplification on the active piece of a piecewise-smooth map; it is not a spectral radius and does not bound long-run stability.

\paragraph{Limitations.}
Hyperparameters were tuned for $k{=}1$ and not retuned for $k{=}8$; equal total learning rate under Adam does not imply equal parameter displacement, so the experimental $k$ differs from the gradient-step $k$ of Section~\ref{sec:general}; results cover two tasks, two scales and one implementation.

\section{Further results on matched heat fitting}\label{app:matched-more}
This section extends the analysis of Section~\ref{sec:matched-heat}; proofs are in the appendices cited in each paragraph.

\paragraph{The default frequency rule.}
For frequency variance $q=\sigma^2$ and heat covariance $hI$, write $m=hq$ and $\widetilde C=qC$. DriftSpread's default is $m=1/d$~\citep[Appendix~A.2.4, Eq.~(30)]{luo2026drift}. In our fixed-Drift population model, a matched isotropic target is locally attracting in all symmetric covariance directions for every $d$ and $0<a<1$ at this scale. In the separately matched example $A=(3/5)I_7$, the trace and traceless multipliers move from $(-1.04,0.547)$ at $m=1$ to $(0.422,0.872)$ at $m=1/7$.

For scalar Drift $A=aI_d$, $d\ge2$ and $0<m\le1/d$, every rank-$r>0$ covariance with equal positive eigenvalues converges to $s_rP$ for all $0<a<1$, where $P$ projects onto the initial support and $s_r>s_d$ for $r<d$. Arbitrary initial spectra have the same limit for $0<a\le12/13$, and, under any fixed bound on the initial positive spectral ratio, also for $a$ sufficiently close to one, uniformly over the initial scale. Zero directions stay at zero under this update, whereas exact fitting fills them (Appendix~F).

For $0<m\le2$, matching permits at most two distinct Drift eigenvalues, and each multiplicity of the smaller one gives a decreasing branch of matched pairs. For $0<m\le1/d$, every interior point of such a branch is locally attracting, although one multiplier approaches one as the larger eigenvalue approaches one. At $m=1$ the $2+62$ branch has both an attracting and an unstable segment. At $m=1/d$, two distinct values in $(0,3/5]$ already preclude a match. Theorem~\ref{thm:default-gap} quantifies the nominal gap. For nearby diagonal $X$, measure distance by $\|X-X_*\|_{\rm op}$. Freeze $H=X+I/7$ and use shared nonnegative steps. In the radius-$10^{-13}$ box, one, two and three distinct entries among the six high coordinates require exactly two, three and four steps, respectively, under total cap 45, for all multiplicities. In the radius-$10^{-7}$ box with at least three distinct high entries, no schedule of at most four steps under cap 35 fits all seven coordinates. Five-step feasibility at cap 35 remains open. For any cap from 35 to 45 the smallest target-whitened error in at most two steps lies between $3.485\Delta$ and $3.526\Delta$, where $\Delta$ is the maximum minus the minimum of those six entries. See Appendix~\ref{app:bandwidth-control} for the bounds and computational exclusions.

\paragraph{Wider frequency scales.}
Fix $0<m\le2$ and let $j$ be the multiplicity of the smaller eigenvalue. For sufficiently large $j$, every interior matched point is locally attracting if $m\le2\tanh(1/2)$ and unstable if $m>2\tanh(1/2)$, uniformly over the other multiplicity $n$. At $m=1$ and $j=2$, for each sufficiently large fixed $n$, the matched branch has exactly one stability threshold (Appendix~E).

\paragraph{One-step tuning and long-run rank.}
With Drift eigenvalues $1/10,1/5,3/10$, each repeated twice, and $0<m\le1$, the best convergent fixed step has worst-direction relative standard deviation error one, and the best relative covariance operator error is also one; a rank-two limit that matches the strongest block exactly attains both. At the default $m=1/6$, the two steps that minimize these errors after one update from $C_*$ both converge from full-row-rank starts to rank two, with retained variance more than four times the target, and hence have strictly larger long-run error than the asymptotic optimum (Appendix~E).

\paragraph{A known-target direction-weighted control.}
In the same six-dimensional spectrum at $m=1$, the coordinate-wise matching steps are about $13.1$, $6.2$ and $4.0$. Applying the fixed weight $T=\operatorname{diag}(\tau_i)$ to the same response gives $P(C)=A[I+TL(C)]$ and $C^+=P(C)CP(C)^\top$ with $P(C_*)=I$, and the full covariance derivative has norm below $0.99$ in a fixed scaled norm, giving local attraction. These weights require the known target covariance, so this control is a diagnostic, not a practical method.

\paragraph{Stability after matching at unit frequency variance.}
Take $A=aI_d$ and the unique matching step for $(a,d)$. The target is locally attracting in the full symmetric covariance space for every $0<a<1$ if $d\le6$. For $a=3/5$ it is linearly unstable in the common scale direction for every $d\ge7$, and the same matched map has a positive isotropic two-cycle. At $d=7$ one such cycle is certified locally attracting, including for non-diagonal perturbations, and its time-averaged actor covariance exceeds the exact target by $2.3$--$2.5\%$ in every direction; exact Spread converges to $\Sigma_*$ from either phase. At a fixed matched step, strict convexity of the log scale multiplier gives an upward average bias for every nonconstant positive isotropic periodic orbit (Appendix~D). This differs from the positive two-cycle in the scalar squared-factor example of \citet[Theorem~2]{chen2023two}, whose log multiplier is strictly concave on the interval joining the cycle phases; for their step parameter $11/10$, the cycle mean squared factor is $21/22$ of its target.

\section{Step allocation in linear and neural TD}\label{app:td}
\paragraph{Model.} A single-action Markov reward process with 50 states, transition rows drawn from Dirichlet$(1)$, rewards from $\mathcal N(0,1)$, and eight i.i.d.\ standard normal features normalized to unit column norm; $D$ is the stationary distribution, $\gamma=0.9$, all in float64. With $H=F^\top DF$, $K=\gamma F^\top DPF$ and $b=F^\top Dr$, the exact recurrence is $G=H^{-1}K$ and the TD fixed point is $\theta^\star=(H-K)^{-1}b$. Each round builds the target from the current parameters, holds it for two gradient steps of the half weighted squared Bellman regression loss, and rebuilds it. The round-map Jacobian is $J=R+(I-R)G$ with $R=(I-\epsilon_2H)(I-\epsilon_1H)$ (Proposition~\ref{prop:general-jacobian}); we do not assume that $H$ and $G$ commute.

\begin{table}[ht]
\centering\small\setlength{\tabcolsep}{4pt}
\caption{\textbf{Same total, same fixed point, different splits} (linear TD, two steps per target update). Steps are in units of $1/\lambda_{\max}(H)$. First-round amplification is the deterministic median over ten directions. Divergence means a parameter norm above $100\|\theta^\star\|$ within 2000 rounds, with 256 sampled transitions per round.}
\label{tab:td}
\begin{tabular}{lcccc}
\toprule
Split & Steps & $\rho(D\Phi)$ & First round & Diverged\\
\midrule
Stable & $(0.48, 1.72)$ & $0.39$ & $0.26$ & 0/20\\
Unstable & $(0.02, 2.18)$ & $1.14$ & $0.58$ & 20/20\\
Equal & $(1.10, 1.10)$ & $0.42$ & $0.23$ & 0/20\\
\bottomrule
\end{tabular}
\end{table}

\paragraph{Selection rule (fixed before training).} MDP seeds $0,1,\ldots$ in order, rejecting $\rho(G)\ge1$. For each seed, scaled totals $c\lambda_{\max}(H)=1,1.05,\ldots,6$ in increasing order and fractions $\epsilon_1/c=0.01,\ldots,0.49$; the first total with candidates of radius below $0.9$ and above $1.1$ gives the minimal- and maximal-radius candidates, plus the equal split. Seed~0 qualified at $c\lambda_{\max}=2.2$ ($c=66.80$). All 1225 evaluated candidates are retained.

\paragraph{Runs.} Deterministic: ten random directions of relative size $10^{-6}$ around $\theta^\star$, 200 rounds of actual full-batch gradient updates, cross-checked against $J^t$. Long-run rates were estimated from the last 20 points before the floating-point floor: $0.356$, $1.142$ and $0.378$ for the stable, unstable and equal splits (predicted $0.387$, $1.142$, $0.423$; the stable estimates include transients). Stochastic: seeds 0--19 shared across splits, 256 transitions per round from $D$ and $P$ used for both inner steps, a random initial perturbation of relative size $10^{-6}$, 2000 rounds, divergence when $\|\theta\|>100\|\theta^\star\|$. The preregistered criterion (stable $\le2/20$, unstable $\ge18/20$) was met: 0/20, 20/20 and 0/20.

\paragraph{Interpretation.} The setting was selected to exhibit the effect, so it shows existence, not prevalence. In the largest Hessian mode, a single step of the same total would be unstable ($|1-2.2|>1$); the equal split damps it, and the unstable split places almost the whole total in its second step.

\subsection{Prevalence in linear TD} The protocol and code were frozen before any instance was computed. Each of two generators gave 10{,}000 MDPs with 50 states, four actions, eight Gaussian features normalized to unit column norm and $\gamma=0.9$. The dense generator draws each transition row from Dirichlet$(1)$. The Garnet variant~\citep{archibald1995garnet} gives each state--action pair three successors with random interval probabilities and adds a $1\%$ uniform restart, so the stationary distribution is unique and positive. A uniformly random deterministic target policy fixes the transition matrix. On-policy weights use its stationary distribution, and off-policy weights use that of the uniform behavior policy. For every instance, we computed the exact two-step round map $I-(cI-\epsilon_1\epsilon_2H)(H-K)$ at eleven scaled totals $c\lambda_{\max}(H)$ and first-step fractions $0.01,\ldots,0.50$. A split counts as stable if $\rho<1-10^{-8}$ and as unstable if $\rho>1+10^{-8}$; matrices in this band or failing residual checks are undecided. Event E1 is that the grid holds both a stable and an unstable split. Event E2 is that the equal split is stable and some other split is unstable. A step of at least $2/\lambda_{\max}(H)$ already overshoots the fixed-target regression. We therefore also report E1 restricted to the safe splits, whose two steps are both below this bound.

Table~\ref{tab:td-prevalence} lists E1 for all totals. For totals up to $3.5$, E2 had the same counts as E1 in all four groups, so the equal split was stable whenever stable and unstable splits coexisted. At total $4$, the equal steps lie on the overshoot boundary, and E2 is undecided. At totals $5$ and $6$, the equal split is unstable and E2 is zero. At total $2.2$, which the existence instance used, the dense separations lie entirely outside the safe range, so fixed-target overshoot explains them. In Garnet, however, $16.2\%$ (on-policy) and $9.6\%$ (off-policy) of instances show the separation within the safe range. At total $2.0$, every split is safe. Apart from the undecided entries at total $4$, Wilson $95\%$ intervals have half-width at most $1.0$ percentage point. These rates describe the two specified generators and the finite grid, not TD tasks in general.

\begin{table}[ht]
\centering\small\setlength{\tabcolsep}{3pt}
\caption{\textbf{Prevalence of split-dependent stability} (event E1; number of instances out of 10{,}000 per generator and weighting). ``All'': any split on the grid. ``Safe'': only splits whose two steps are both below $2/\lambda_{\max}(H)$; a dash marks an empty safe set. At total $4$, a further 179 Garnet on-policy instances are undecided; all other entries have no undecided instances.}
\label{tab:td-prevalence}
\begin{tabular}{lcccccccc}
\toprule
& \multicolumn{4}{c}{All splits} & \multicolumn{4}{c}{Safe splits}\\
\cmidrule(lr){2-5}\cmidrule(lr){6-9}
& \multicolumn{2}{c}{Dense} & \multicolumn{2}{c}{Garnet} & \multicolumn{2}{c}{Dense} & \multicolumn{2}{c}{Garnet}\\
$c\lambda_{\max}$ & on & off & on & off & on & off & on & off\\
\midrule
$0.5,1.0$ & 0 & 0 & 0 & 0 & 0 & 0 & 0 & 0\\
$1.5$ & 0 & 0 & 95 & 0 & 0 & 0 & 95 & 0\\
$2.0$ & 662 & 636 & 3939 & 4117 & 662 & 636 & 3939 & 4117\\
$2.2$ & 9693 & 9693 & 6326 & 7656 & 0 & 0 & 1621 & 962\\
$2.5$ & 9997 & 9998 & 8357 & 9741 & 0 & 0 & 102 & 1\\
$3.0$ & 10000 & 10000 & 9456 & 9996 & 0 & 0 & 0 & 0\\
$3.5$ & 10000 & 10000 & 9721 & 10000 & 0 & 0 & 0 & 0\\
$4.0$ & 10000 & 10000 & 9821 & 10000 & -- & -- & -- & --\\
$5.0$ & 10000 & 10000 & 10000 & 10000 & -- & -- & -- & --\\
$6.0$ & 10000 & 10000 & 9911 & 9981 & -- & -- & -- & --\\
\bottomrule
\end{tabular}
\end{table}

\subsection{Redistribution at a stationary neural TD solution}
\label{app:local-td}
The first qualifying candidate in a targeted search was the ninth tested (31 untested). Its $8$--$16$--$1$ tanh network fits regularized on-policy TD on 50 states. The gradient norm was below $2\times10^{-11}$. For fixed-target Hessian maximum eigenvalue $L$, splits $(0.12,1.88)/L$ and $(0.02,1.98)/L$ passed the respective radius gates $<0.9999$ and $>1.05$. Post hoc, reversing either pair changed its Jacobian by less than $5\times10^{-14}$ in relative Frobenius norm.

Within 2,000 rounds, $0/20$ and $20/20$ perturbations grew beyond $100$ times their initial norm $10^{-6}\|\theta^\star\|_2$. In the primary sampled test (256 transitions per round), neither split produced nonfinite values or norms above $100\|\theta^\star\|_2$ in 20 runs.

\section{Step order in neural TD from random initialization}
\label{app:order}
\paragraph{How we chose the comparison.}
Three pilots motivated the order contrast and reward scale. We condensed the development history relative to the disclosure planned in the protocol. The design was selected through exploration. We froze the protocol and decision rule locally before generating five new problems. All confirmation counts exclude pilot data.

\paragraph{Problems and initialization.}
Each problem has 15 states with $D=I/15$, discount $0.99$ and transition probabilities $P_{ij}=0.99\,\mathbf{1}_{j=14}+0.01/15$ (zero-based indices). Only rewards and features vary across problems. Independently draw $r_i\sim\mathcal N(2,0.5^2)$ and a $15\times8$ matrix of standard normals. Normalize each column to unit length and multiply by $\sqrt{15}$. The reference value $V^\star=(I-0.99P)^{-1}r$ has $D$-norm between $161.6$ and $258.5$. A fully connected $8$--$64$--$64$--$1$ network uses two ReLU hidden layers, a linear output, zero biases and Gaussian weights of variance two divided by the input width of each layer. We train all 4,801 parameters in double precision without skip connections or weight decay.

\paragraph{Paired updates.}
Both steps minimize half the mean squared residual against $r_i+0.99 V_{\bar\theta}(j)$ on the same 256 transitions ($i\sim D$, $j\sim P_{i\cdot}$) or under their full distribution. We set $\bar\theta$ at the start of each round. Locks instead fix $\bar\theta$ at initialization or after round 10 while sampling continues. Orders share initialization, transitions and $c=0.5/L_0$, where $L_0$ is the largest algebraic eigenvalue of the initial full regression Hessian with targets frozen. The first step uses $5\%$, $95\%$ or $50\%$ of $c$ and the second uses the balance.

\paragraph{Reproduction.}
PCG64 uses SeedSequence $(20261222,100,2,m)$ for problem $m=0,\ldots,4$. Append $(1,s)$ for initialization or $(2,s)$ for batches, $s=0,\ldots,19$. Inverse CDF sampling draws 256 state uniforms before 256 successor uniforms per round. Synthetic tests checked updates against automatic differentiation and Lanczos against the explicit Hessian.

\paragraph{Outcomes.}
At round boundaries we stop for nonfinite parameters or predictions, $\|\theta\|_2>100\|\theta_0\|_2$, or $\|V_\theta\|_D>100\|V^\star\|_D$. We call this event divergence. For survivors we measure $e=\|V_\theta-V^\star\|_D/\|V^\star\|_D$ after 1,000 rounds. The primary tolerance is $e<0.05$. We report $e<10^{-4}$ descriptively.

\begin{table*}[!t]
\centering\small
\caption{\textbf{All five schedules and target rules.} Counts use the available runs $n$. Error quantiles include all survivors. The last column is the median first event round among divergent runs. One sampled run diverged by round 10, before the branch was available.}
\label{tab:order}
\begin{tabular}{llrrrrlr}
\toprule
Mode & Schedule & $n$ & Diverged & $e<.05$ & $e<10^{-4}$ & Median $e$ [quartiles] & Round\\
\midrule
Sampled & Small first &100&94&1&0&.504 [.143, .833]&113.5\\
& Large first &100&0&93&2&.00147 [.00072, .00293]&--\\
& Equal &100&0&0&0&.772 [.746, .795]&--\\
& Lock at 10 &99&1&0&0&.961 [.934, .972]&18\\
& Lock at 0 &100&0&0&0&.991 [.987, .994]&--\\
\midrule
Full batch & Small first &100&91&0&0&.914 [.509, .936]&105\\
& Large first &100&0&93&73&$9.57{\times}10^{-12}$ [$1.83{\times}10^{-14}$, .000164]&--\\
& Equal &100&0&0&0&.772 [.743, .795]&--\\
& Lock at 10 &100&4&0&0&.961 [.936, .972]&18\\
& Lock at 0 &100&0&0&0&.991 [.987, .994]&--\\
\bottomrule
\end{tabular}
\end{table*}

\begin{table*}[!t]
\centering\small
\caption{\textbf{Results by problem.} Each schedule cell gives two counts (diverged / finished below $5\%$ error) among 20 assigned runs. The round-10 control excludes one early event on sampled problem 1. Prevented counts use only later small-first divergences. The final column reports the paired difference in percentage points with its 95\% interval.}
\label{tab:order-mdp}
\begin{tabular}{lcccccccc}
\toprule
Mode & ID & Small first & Large first & Equal & Lock 10 & Lock 0 & Prevented & Gap [CI]\\
\midrule
Sampled & 0 & 20/0 & 0/20 & 0/0 & 0/0 & 0/0 & 20/20 & 100 [100, 100]\\
Sampled & 1 & 17/1 & 0/20 & 0/0 & 1/0 & 0/0 & 15/16 & 85 [70, 100]\\
Sampled & 2 & 19/0 & 0/20 & 0/0 & 0/0 & 0/0 & 19/19 & 95 [85, 100]\\
Sampled & 3 & 19/0 & 0/19 & 0/0 & 0/0 & 0/0 & 19/19 & 95 [85, 100]\\
Sampled & 4 & 19/0 & 0/14 & 0/0 & 0/0 & 0/0 & 19/19 & 95 [85, 100]\\
Full batch & 0 & 18/0 & 0/19 & 0/0 & 0/0 & 0/0 & 18/18 & 90 [75, 100]\\
Full batch & 1 & 18/0 & 0/20 & 0/0 & 4/0 & 0/0 & 14/18 & 90 [75, 100]\\
Full batch & 2 & 16/0 & 0/20 & 0/0 & 0/0 & 0/0 & 16/16 & 80 [60, 95]\\
Full batch & 3 & 19/0 & 0/19 & 0/0 & 0/0 & 0/0 & 19/19 & 95 [85, 100]\\
Full batch & 4 & 20/0 & 0/15 & 0/0 & 0/0 & 0/0 & 20/20 & 100 [100, 100]\\
\bottomrule
\end{tabular}
\end{table*}

\begin{table*}[!t]
\centering\small
\caption{\textbf{Curvature checks.} A path counts once if any observed ratio exceeds two. Points count distinct round boundaries within each path. Medians and maxima summarize observations, including those below two.}
\label{tab:order-curv}
\begin{tabular}{lllrrrr}
\toprule
Mode & Schedule & Hessian & Paths $>2$ & Points $>2$ & Median & Maximum\\
\midrule
Sampled & Small first & Population & 20/20 & 36/111 & 0.765 & 57,650.93\\
Sampled & Small first & Next batch & 20/20 & 36/111 & 0.786 & 48,330.55\\
Sampled & Large first & Population & 15/20 & 29/100 & 0.736 & 12.55\\
Sampled & Large first & Next batch & 15/20 & 29/100 & 0.710 & 12.57\\
Sampled & Equal & Population & 0/20 & 0/100 & 0.357 & 1.90\\
Sampled & Equal & Next batch & 0/20 & 0/100 & 0.365 & 1.98\\
Full batch & Small first & Population & 20/20 & 35/109 & 0.730 & 11,036.43\\
Full batch & Large first & Population & 16/20 & 29/100 & 0.711 & 15.36\\
Full batch & Equal & Population & 0/20 & 0/100 & 0.350 & 1.90\\
\bottomrule
\end{tabular}
\end{table*}

\paragraph{Decision rule and results.}
The primary sampled comparison required at most five divergences and at least 80 runs below $5\%$ error with the larger step first, at least 75 divergences with the smaller step first, and a difference of at least 70 percentage points. Among small-first runs that diverged after round 10, the lock had to prevent at least $80\%$ of later divergences, and at most five runs could diverge under the initial lock. Both modes passed separately (Tables~\ref{tab:order} and~\ref{tab:order-mdp}). The prevention counts were $92/93$ and $87/91$. A lock changed the regression objective. Although it often prevented divergence, no locked run reached $5\%$ error against the original value function.

\paragraph{Post hoc constant benchmark.}
The optimal constant is the mean of $V^\star$. Its relative error equals the population standard deviation of rewards divided by $\|V^\star\|_D$, giving $(0.226,0.259,0.321,0.229,0.223)\%$. Large first beat the unrounded benchmark in $(19,16,16,12,9)$ sampled and $(18,20,17,18,11)$ full-batch runs out of 20 per problem. Only eight sampled errors fell below one tenth of the benchmark.

\paragraph{Uncertainty.}
For discordant counts $(94,0)$ and $(91,0)$, exact two-sided McNemar tests give $p=1.01\times10^{-28}$ and $8.08\times10^{-28}$. The 95\% percentile intervals for the differences are $[89,98]$ and $[85,96]$ percentage points. We resampled paired seeds within each fixed problem 10,000 times. These intervals exclude variation across problems.

\paragraph{Curvature.}
For the first four seeds per problem we multiplied the larger step by the largest Hessian eigenvalue at available rounds 0, 5, 10, 20, 50 and the last finite boundary before failure. Each point counts once. Lanczos products include the residual term and use zero derivatives at ReLU kinks. Crossing two did not imply divergence (Table~\ref{tab:order-curv}).

\subsection{Switching orders under continued target updates}
\label{app:switch}
\paragraph{Exploratory design.}
We drew five new reward and feature pairs with eight paired initializations each. We reused each pair and initialization across three transition laws. All mix in $1\%$ uniform mass. The remaining $99\%$ goes to the hub, splits between the hub ($50\%$) and cyclic successor ($49\%$), or follows a Dirichlet$(1,1,1)$ draw on three uniformly chosen distinct successors per row. We retained the confirmation architecture, step normalization, horizon and event rule. The 120 comparisons share random inputs across laws. We report descriptive counts.

\begin{table*}[!ht]
\centering
\caption{\textbf{Divergences in 40 sampled runs per entry.} S and L denote small and large first. An arrow indicates a permanent switch after round 10. The last two columns give S and L counts for fixed orders under modified rewards.}
\label{tab:switch}
\small
\begin{tabular}{lrrrrcc}
\toprule
& \multicolumn{4}{c}{Original rewards} & \multicolumn{2}{c}{Modified rewards (S, L)}\\
\cmidrule(lr){2-5}\cmidrule(lr){6-7}
Transition & S & L & $\mathrm{S}\to\mathrm{L}$ & $\mathrm{L}\to\mathrm{S}$ & $0.01r$ & Centered\\
\midrule
Hub & 37 & 0 & 2 & 37 & $(7,0)$ & $(9,9)$\\
Hub and cycle & 39 & 0 & 0 & 40 & $(1,0)$ & $(3,3)$\\
Sparse & 40 & 0 & 0 & 40 & $(0,0)$ & $(0,0)$\\
\bottomrule
\end{tabular}
\end{table*}

\paragraph{Switching both ways.}
All 240 original-scale sampled runs survived ten rounds. We then compared both orders from each saved state using the same transitions. Each branch rebuilt its own targets. All unchanged branches reproduced the original traces exactly. Switching to large first prevented 114 of 116 failures and introduced none (Table~\ref{tab:switch}). Across the three laws, 33, 22 and 0 of 40 switched runs reached $5\%$ error and 26, 11 and 0 beat the best constant. Switching to small first introduced 117 failures.

\paragraph{Scale sensitivity.}
Multiplying rewards by $0.01$ or subtracting $(1-\gamma)\operatorname{mean}(V^\star)$ sharply reduced the gap. Subtraction preserves all state differences. Both changes affect $L_0$ and the absolute stopping threshold. Fixing both at their original values post hoc gave $(7,0)$, $(1,0)$ and $(0,0)$ failures under either modification.

\section{Reversal away from a fitted point}
\label{app:basin}
\subsection{Proof of Theorem~\ref{thm:basin}}
For the two-state chain, the sign of the state is an eigenfunction with eigenvalue $5/9$. The Bellman operator fixes the constant component at $200$ and maps the coefficient $x^2$ to $t=1-g+gx^2$ with $g=0.99(5/9)=0.55$. The loss at a candidate $y$ is $\ell(y)=\tfrac12(y^2-t)^2$, up to an additive constant if successors are sampled in the expectation. Both states give the same squared error to their expected targets. We use the population update. The parameterization can be realized by two tied scalar weights with a fixed baseline.

The gradient is $2y(y^2-t)$. At the start, $\ell''(x)=2[(3-g)x^2-(1-g)]$. Thus $(a+b)\ell''(x_0)/2=1/2$ for $a=0.48$, $b=9.12$. At either fit the two fixed-target derivatives are $1-2a$ and $1-2b$. Differentiating through target rebuilding gives a round derivative of
\[
g+(1-g)(1-2a)(1-2b)=0.23968
\]
in either order. This example makes no claim that every inner step contracts.

For $h=(1-g)(1-x^2)$ define
\[
 B_{a,b}=a+b(1+ah)(1-2ax^2-a^2x^2h).
\]
Since $z=x(1+ah)$ and $t-z^2=h(1-2ax^2-a^2x^2h)$, the round map satisfies
\[
\begin{aligned}
 F_{a,b}(x)&=x+xhB_{a,b},\\
 F_{a,b}(x)-1&=(x-1)Q_{a,b}(x),\\
 Q_{a,b}(x)&=1-(1-g)x(x+1)B_{a,b}.
\end{aligned}
\]
Subtracting the two orders gives the expression in Sec.~\ref{sec:basin}. The map is odd. We can therefore control convergence to $-1$ by applying $Q$ on the positive half-line.

We give outward bounds so that the numerical parts of the proof are reproducible. All decimal inputs denote exact rationals. Represent each interval by integer endpoints in units of $10^{-75}$. For products take the smallest and largest of the four endpoint products, divide by $10^{75}$ and round down and up, respectively. Use the displayed two-step formula for iterates and the factored $Q$ for error bounds, dividing each stated interval for $Q$ into 1,000 equal pieces before evaluation. The integer check for these inequalities uses no floating-point comparisons.

The interval $[0.45269,0.45270]$ contains $x_0$. Under $F_{b,a}$ its image lies in $[-0.99892,-0.99849]$. On $[0.998,1]$ we obtain $0.2396<Q_{b,a}<0.3971$. Hence this positive interval is invariant and the absolute error to one decreases geometrically. Under $F_{a,b}$ two rounds instead give $13.93<x_2<13.97$. For $|x|\ge5$ we have $a(1-g)(x^2-1)\ge3$, hence $|z|\ge2|x|$. Since $t\le x^2$, $b(z^2-t)\ge3bx^2\ge3$. Thus $|F_{a,b}(x)|\ge4|x|$ and induction proves escape. The separation holds throughout the initial interval at these fixed steps, while the exact initial normalization is imposed only at $x_0$.\hfill$\square$

\subsection{Two independently trained weights}
An open set of initial conditions also gives separation without weight tying. Use one self-loop, reward $0.01$, discount $g=0.99$, prediction $p=w_1w_2$ and actual step sizes $a=0.3,b=5.7$. These steps do not impose the previous normalization. The target is $t=0.01+0.99p$. The diagonal $w_1=w_2=x$ is invariant. Each partial derivative on it is $x(x^2-t)$, so the same maps apply. Starting at $1.35$, large first gives $1.3479<x_1<1.3480$. The interval check gives $0.9483<Q_{b,a}<0.9942$ on $[1,1.35]$. Small first gives $69<x_{26}<70$.

For large first use local coordinates $(e,w_1)$, $e=p-1$, near $(1,1)$. The first gradient has a factor $e$ and the second residual also has this factor. Thus the round displacement is $e$ times a smooth vector and $e^+=eR(w)$ with $R(1,1)=0.9484$ by the diagonal derivative. On a small ball, $|R|\le q<1$ and displacement is bounded by $K|e|$. In a smaller neighborhood the distance to the ball boundary exceeds $K|e_0|/(1-q)$. By induction the iterates stay inside and converge to the fitted manifold. The tangential derivative is one. Continuity of a finite prefix gives convergence from an open neighborhood of the initial pair.

For small first put $u=(w_1+w_2)/2$ and $d=(w_1-w_2)/2$. Consider $|u|\ge60$ and $2|d|\le|u|-30$, so $p=u^2-d^2\ge0.75u^2$. A step of size $\eta$ maps $(u,d)$ to $((1-k)u,(1+k)d)$ where $k=\eta(p_{\rm current}-t)$. If $k\ge8$ and $30k\ge2|u|$, then $|u'|\ge7|u|$ and
\[
 (1+k)(|u|-30)\le(k-1)|u|-30.
\]
The region is invariant. The first step satisfies both conditions since $k\ge0.003(0.75u^2-1)$. For the second step the same target obeys $t\le u^2$, giving $k\ge5.7(0.75-1/49)(u')^2$. The diagonal trajectory enters the interior after 26 rounds. Continuity again gives an open neighborhood. Intersecting the two neighborhoods proves the claim.

\subsection{Exact polynomial expansion for ReLU networks}
\label{app:cubic}
Let $G$ be the frozen-target gradient with derivative zero at a ReLU kink. The initial masks define a polynomial extension of the network, even at points outside that activation region. Its gradient $G_0$ agrees with $G$ at $\theta$. Write $w=G(\theta)$, $E=G-G_0$ and $d_j=D^jG_0(\theta)[w^{\otimes j}]$. For a scalar output and three affine layers, biases included, the extended squared loss has degree at most six. Substituting the finite expansion of $G_0(\theta-aw)$ into both endpoints gives
\[
\begin{aligned}
 F_S&=\theta-uw-vG(\theta-uw),\\
 F_L&=\theta-vw-uG(\theta-vw),\\
 F_S-F_L&=\sum_{j=2}^5\frac{(-1)^j(uv^j-vu^j)}{j!}d_j+J,\\
 J&=uE(\theta-vw)-vE(\theta-uw).
\end{aligned}
\]
The $j=2$ summand is $C$ and the rest give $R$. The term $J$ vanishes if both intermediate points keep the initial masks. With a fixed smooth activation pattern and bounded derivatives, the difference is $O(\|w\|^2)$ near a fit. We do not assume this bound across kinks. The sign of the cubic term need not favor either schedule. The corresponding scalar gradient in Theorem~\ref{thm:basin} has second derivative $12x$. Substitution of $w=-2xh$ and steps $a/2,b/2$ yields $3ab(b-a)x^3h^2$.

\section{Interventions on the order difference}
\label{app:intervene}
\paragraph{Design.}
We used the network, initialization, normalization, batch size and stopping rule of Appendix~\ref{app:order} with the three transition laws in Appendix~\ref{app:switch}. For each of 16 independent groups we drew one reward vector, feature matrix and initialization. We shared the underlying random draws across laws and reward multipliers. The resulting 48 starts at each multiplier are paired and dependent within group. We fixed the replication protocol locally before generating new groups. The PCG64 seeds are $(20261227,327,m,k,0)$ for $m=100,\ldots,115$, with $k=0,1,2,3$ for the problem, initialization, samples and sparse transition matrix, respectively. We kept all draws. All survived the first ten rounds with the smaller step first. When multiplying rewards by $0.6$, we recomputed the solution and initial curvature before training.

For every later round, each branch uses its own current parameters and a common batch of 256 transitions. At that input, compute both complete endpoints against one frozen target. Form their midpoint $M$ in parameter space. The original branches use $F_S$ or $F_L$. The four modified branches use $M\pm C/2$ or $M\pm(F_S-F_L-C)/2$, with plus corresponding to S. We compute the quadratic coefficient of $G_0(\theta+t w)$ by polynomial arithmetic and multiply by $uv(v-u)$ to obtain $C$. Subsequent rounds rebuild targets from the resulting parameters. We keep the same future sample stream across branches, even though the branches generally cease to share the same inputs. This intervention changes the update rule and does not establish a pathwise error bound for a Taylor approximation.

\begin{table*}[t]
\centering\small
\caption{\textbf{All intervention outcomes.} Each cell lists small first and large first, in that order. The first three columns of counts use 16 pairs per transition law. The remaining counts pool 48 pairs. Value counts require crossing the value threshold by the first stop. Accuracy requires survival with relative error below $5\%$.}
\label{tab:intervene}
\begin{tabular}{@{}clrrrrrr@{}}
\toprule
Reward multiplier & Difference & Hub & Hub and cycle & Sparse & Any failure & Value & Accurate\\
\midrule
$1$ & Full & 14/0 & 16/0 & 16/0 & 46/0 & 45/0 & 0/23\\
& Only $C$ & 14/1 & 16/0 & 16/0 & 46/1 & 46/1 & 0/22\\
& Without $C$ & 12/11 & 8/11 & 2/15 & 22/37 & 21/36 & 6/6\\
\midrule
$0.6$ & Full & 13/0 & 16/0 & 14/0 & 43/0 & 41/0 & 2/28\\
& Only $C$ & 15/1 & 16/0 & 15/0 & 46/1 & 46/0 & 1/29\\
& Without $C$ & 9/3 & 2/5 & 0/7 & 11/15 & 11/14 & 24/26\\
\bottomrule
\end{tabular}
\end{table*}

\paragraph{Decision and uncertainty.}
The original reward scale was primary. We required at least 45 surviving pairs, a gap of at least 70 percentage points both for the original map and with only $C$, and a large-first failure rate at most $10\%$ with only $C$. Removing $C$ had to reduce the signed gap by at least 50 points with a positive lower 95\% bound. We resampled the 16 groups with replacement 10,000 times, keeping every comparison within a group together, and took percentile intervals. All criteria held. The reduction was $127.1$ points $[110.4,143.8]$ because the gap changed sign. A reversal was not required. Of the two sets of 46 small-first failures, 45 overlapped. Thus equal counts do not imply identical cases. At the secondary scale the gaps for full, only $C$ and without $C$ were respectively $89.6$ $[77.1,100]$, $93.8$ $[87.5,100]$ and $-8.3$ $[-27.1,6.3]$ points (Table~\ref{tab:intervene}).

\paragraph{Development and checks.}
In 30 earlier comparisons at the original scale, replacing the difference by $C+R$ gave 30 versus zero failures and retaining $J$ alone gave five versus seven. The original counts were 29 versus zero. Inspection of the cubic approximation motivated a post hoc test on those same starts. Retaining only $C$ gave 30 versus zero and removing it gave ten versus 24. These results informed the design and are excluded from the replication. On 30 round-ten empirical probes, the relative error $\|C-(C+R)\|/\|C+R\|$ had median $2.14\%$ and maximum $41.72\%$. Automatic differentiation on the next 30 sampled batches agreed with the polynomial calculation of $C$ to relative error below $4\times10^{-16}$. These checks do not imply accuracy throughout training.

\subsection{Can early iterates predict failure?}
\label{app:forecast}
We distinguished reproducing a gap between schedules from forecasting individual failures under the original small-first update. Starting at round ten, we formed the empirical joint distribution of the 2,560 observed transitions. Using the known features, observed deterministic rewards and the training step sizes, we simulated 128 deterministic rounds on this distribution. We rebuilt the target at each round. No future batch or solution value entered the forecast. The step sizes themselves use the initial population curvature. We recorded predictions before generating the full future sample streams.

An alarm occurs if the simulated parameter norm exceeds 100 times the initial norm or becomes nonfinite. For an alarm at simulated step $i$ the score is $228-i$. Otherwise it is the peak ratio of the simulated norm to the initial norm. The actual event also includes value failures. A second score uses $M+C/2$ in the simulation. Each score costs up to 128 additional simulated rounds. The empirical update need not equal the expected stochastic two-step update.

\paragraph{Mixed reward scales.}
After checking the implementation on 18 earlier runs, we fixed a first test with ten new groups, two initializations, three laws and reward multipliers $0.01,0.1,0.3,1$. The original simulator caught 53 of 71 failures with five false alarms among 169 survivors. Its balanced accuracy was $0.858$ versus $0.535$ for a round-ten threshold of two on the largest step times the top empirical loss Hessian eigenvalue. The paired 95\% group bootstrap interval for the difference was $[0.225,0.403]$. Both planned criteria held (balanced accuracy at least $0.75$ and a positive lower bound). Yet a post hoc rule that flagged mean rewards above one achieved $0.903$. The pooled area under the receiver operating characteristic curve (AUROC) was $0.959$, but both survivors at the original scale triggered false alarms.

\paragraph{Independent single-scale test.}
We chose the intermediate multiplier $0.6$ before generating the replication samples to increase the chance of observing both outcomes. We required at least five examples of each class, AUROC at least $0.75$ and a lower 95\% group bootstrap bound above $0.5$. The original simulator scored $161/215\approx0.74884$ to five decimal places, missing the cutoff. Its interval was $[0.563,0.902]$ using the 9,609 of 10,000 resamples containing both outcomes. It caught 26 of 43 failures with zero false alarms among five survivors. The cubic simulator scored $0.658$, the continuous curvature statistic $0.577$, and mean reward $0.786$. At the original scale, the corresponding four scores were $0.772$, $0.255$, $0.489$ and $0.826$, with only two survivors. Switching to large first only on alarm would have left 17 and seven failures at the two respective scales. Switching all runs at round ten left none. We found no safety advantage for conditional switching in these tests.

\begin{table*}[t]
\centering\small
\caption{\textbf{Online control with shared Adam.} Returns are means and sample standard deviations across ten seeds. S and L use the smaller and larger step first. Intervals for L minus S have at least 95\% simultaneous coverage under the paired $t$ assumptions by Bonferroni adjustment. Wins count seeds favoring L.}
\label{tab:online}
\begin{tabular}{@{}lrrrrrc@{}}
\toprule
Task & S & L & Equal & One & Simultaneous CI & Wins\\
\midrule
Hopper & $3614\pm389$ & $3486\pm591$ & $3541\pm328$ & $3525\pm665$ & $[-497,241]$ & 4\\
Walker2d & $5462\pm804$ & $5733\pm383$ & $5757\pm481$ & $5764\pm715$ & $[-588,1130]$ & 5\\
HalfCheetah & $14309\pm1214$ & $14653\pm1115$ & $14680\pm743$ & $15144\pm556$ & $[-1066,1754]$ & 6\\
\bottomrule
\end{tabular}
\end{table*}

\section{Two-step reversal in online control}
\label{app:control}
\paragraph{Design.}
We used the three MuJoCo-v3 tasks of Appendix~\ref{app:c0}. After the earlier split and stress tests, we fixed a new protocol locally with seeds 31000--31009 for every task. Each seed used four Spread schedules at the default total learning rate. The two primary schedules put the smaller or the larger step first, and the two descriptive controls used equal steps or a single step. All shared Adam moments with Drift. Within a fit we held the target, particles and frequencies fixed. Equal total learning rates need not imply equal parameter displacement.

Each run lasted $10^6$ environment steps with batch size 256. We evaluated ten episodes every 10,000 steps, using the average of the last ten evaluations as the primary outcome. We checked matching initial learner states, first batches and observation banks within each group of four. Online interaction and replay could diverge after the first update. We used seeds as paired units. The earlier one-step reproduction and eight-step results remain separate (Appendices~\ref{app:c0} and~\ref{app:c1}).

The unadjusted $95\%$ paired $t$ intervals for L minus S were $-128\ [-412,157]$, $271\ [-392,934]$ and $344\ [-743,1431]$ in table order.
\paragraph{Tests and precision.}
We required at least two significant effects of the same sign and no opposite significant effect after Holm adjustment at familywise level $0.05$. In Table~\ref{tab:online} order, the unadjusted two-sided paired $t$ tests gave $p=0.336,0.379,0.492$. All Holm-adjusted values were one. The corresponding two-sided sign tests gave $0.754,1,0.754$. No simultaneous interval fell within our descriptive reference band of $\pm10\%$ of the historical one-step mean (half-widths $359.5$, $578.2$ and $1412.1$). These bands are specific to the study.

\paragraph{Paired local updates.}
At each evaluation we replayed both orderings from the same state with the same batch and random key, without advancing the training random stream. We compared actions on 64 fixed observations and 32 latent draws per observation. All 12,000 comparisons across the four training schedules had nonzero root mean square differences. In the 6,000 checks on S and L runs the replayed output for the executed order matched the actual output. The observations are repeated measures, not independent seeds. With Adam, even holding a sequence of two update directions fixed, reversing the step sizes can change the endpoint when those directions differ. This control therefore does not test the ordinary gradient expansion in Proposition~\ref{prop:cubic}.

\section{Population optimization diagnostics}\label{app:numerics}
Appendix~\ref{app:selection} characterizes the limiting flow. We test how closely the covariance after finite updates approaches its predicted limit. The protocol was fixed before optimization. It uses two centered two-dimensional Gaussian tasks, five fitting/optimizer choices and three predetermined positive initializations, which give 30 runs of $100{,}000$ cycles each. Operational rank counts variances above $10^{-6}$. The first task follows the critic, temperature, displacement and kernel setting of DriftSpread~\citep[Appendix~C]{luo2026drift}. The second is a declared partial-rank construction. Both tasks use a Gaussian frequency law with analytic expectations; the theorems allow general $\rho$. The initializations are deterministic checks, not independent training seeds, and no best iterate was selected.

An exact-fitting oracle implements the finite-$\eta$ Gaussian variance recursion. It is a reference operation, not an equal-compute learned baseline. The one-step cases use SGD at two predeclared learning rates, or Adam~\citep{kingma2015adam} with shared or separate phase states.

\textbf{Original task.} The intended Boltzmann variances are $(0.0625,4)$. The exact-fitting oracle approaches $(0.0651,4.003)$, as its finite-$\eta$ recursion predicts. For one-step SGD, the predicted energy minimum is $(0.0499,12.59)$. Finite SGD ends at $(0.0485,12.64)$ with learning rate $0.1$ and at $(0.0496,12.60)$ with $0.025$. The smaller step thus lies closer to the predicted minimum. Both runs are far from the oracle in the second variance.

\textbf{Partial-rank task.} Here the Boltzmann variances are $(0.25,1)$, but the energy minimizer is $(0,0.532)$, on a rank-one face. Across the three initializations, the terminal second variances are $0.542$ at SGD rate $0.1$ and $0.534$ at rate $0.025$. The first scale stays positive but becomes subnormal in all six runs, and its square underflows to zero.

\textbf{Adam.} The energy minimum need not predict the outcome of Adam. In the original task, shared-state Adam ends with a very small first variance and a second variance near $2.32$, whereas separate-state Adam inflates the variance to roughly $580$. Neither result establishes a collapse or divergence theorem.

\onecolumn
\section{How rebuilding propagates a cubic order difference}\label{app:feedback}
\newcommand{\self}{\mathrm{self}}
\newcommand{\sharedtarget}{\mathrm{shared}}

A frozen regression can generate an order difference on its own. To isolate subsequent feedback, inject that difference once and make all later updates use the same rule. We first compute the response near a fitted point. We then construct a TD example in which a single cubic injection selects distinct limiting solutions under rebuilding, even though every frozen inner step contracts. The example has an unstable feedback mode. It does not assert that the measured neural networks operate near such a fixed point.

\subsection{A source term and its propagation}
Let $G(x,t)$ denote the gradient with respect to the fitted parameter $x$ at a stopped target $t$. Take $0<u<v$. Let $F_S$ fit with $(u,v)$ and $F_L$ with $(v,u)$ using the same target throughout that round. Write $M=(F_S+F_L)/2$ and, with $w=G(x,t)$, define
\[
 C(x,t)=\tfrac12uv(v-u)\,D_x^2G(x,t)[w,w].
\]
For a ReLU network this expression refers to the polynomial obtained by fixing the masks at the round input. The smooth local result below applies inside a neighborhood with fixed masks. The exact example in Appendix~\ref{sec:example} is smooth throughout.

\begin{theorem}[Second-order response to reversal]\label{th:jet}
Assume $G$ is $C^3$, the target rule $T$ is $C^2$, and $G(x_*,T(x_*))=0$. Evaluate the following derivatives at this pair:
\[
 H=G_x,\; U=G_t,\; K=DT,\quad
 P=(I-vH)(I-uH),\qquad B=-[(u+v)I-uvH]U,\quad A=P+BK.
\]
Both rebuilt maps have derivative $A$. Starting both orders at $x_*+\epsilon z$, let them rebuild after every round. For each fixed $n$ the S minus L difference is
\begin{align}
 x_n^S-x_n^L&=\epsilon^2\sum_{j=0}^{n-1}A^{n-1-j}\mathcal C(A^jz)+O_n(\epsilon^3),\label{eq:sum}\\
 \mathcal C(h)&=\tfrac12uv(v-u)\,D_x^2G_*[(H+UK)h,(H+UK)h].\nonumber
\end{align}
Replacing the two endpoints at every round by $M\pm C/2$ gives the same coefficient. Subtracting $\pm C/2$ from the original endpoints makes it zero.
\end{theorem}

\begin{proof}
For fixed $t$, $F_S=x-uw-vG(x-uw,t)$. Expanding the last gradient to second order and subtracting the reverse order cancels all terms of orders zero and one in $w$. Thus $F_S-F_L=C+O(\|w\|^3)$. Differentiating the two inner steps at the fitted pair gives partial derivatives $P$ and $B$ for both orders. The chain rule gives $A$. For fixed $j$, both inputs are $x_*+\epsilon A^jz+O_j(\epsilon^2)$ and the difference is $O_j(\epsilon^2)$ by induction. Add and subtract the S map evaluated at the L input. The first difference transports the existing separation by $A$ up to $O_j(\epsilon^3)$, and the second adds $\epsilon^2\mathcal C(A^jz)+O_j(\epsilon^3)$. Iteration proves~\eqref{eq:sum}. For the modified endpoints use the same decomposition with $M$ as the common map. The input dependence of the quadratic source contributes only at third order.
\end{proof}

\paragraph{A single injection.}
Use $M\pm C/2$ in the first round and $M$ thereafter. Let both branches either rebuild separately or receive the same sequence of targets from a reference trajectory that always uses $M$. A target locked at $T(x_*+\epsilon z)$ is also admissible. All norms here are Euclidean or induced by them. For $k$ later rounds the leading differences are
\[
 \Delta^{\self}_{1+k}=\epsilon^2 A^k\mathcal C(z)+O_k(\epsilon^3),\qquad
 \Delta^{\sharedtarget}_{1+k}=\epsilon^2 P^k\mathcal C(z)+O_k(\epsilon^3).
\]
The common target cancels in the difference even if it moves, provided it remains $O_k(\epsilon)$ from $T(x_*)$. A joint target formed by averaging both predictions obeys the same expansion. The extra transport is exactly
\[
 (A^k-P^k)\mathcal C(z)=\sum_{i=0}^{k-1} A^{k-1-i}BK P^i\mathcal C(z).
\]
No commutation assumption is needed. If $\|P\|\le r<1$ and a unit left eigenvector $\ell^*$ of $A$ has eigenvalue $\lambda$ with $|\lambda|>1$ and $\ell^*\mathcal C(z)\ne0$, the leading rebuilt coefficient has norm at least $|\lambda|^k|\ell^*\mathcal C(z)|$. The shared coefficient has norm at most $r^k\|\mathcal C(z)\|$. These are bounds on coefficients at fixed horizon. They do not interchange limits in $k$ and $\epsilon$.

\paragraph{Finite paths, including activation changes.}
For a paired update let $D_j$ be the selected order difference at round $j$, with signs $+$ and $-$ on the two branches. At their respective inputs $x^\pm$ and stopped targets $t^\pm$, define $\bar t=(t^++t^-)/2$. The next separation is exactly
\begin{align*}
 \Delta_{j+1}={}&\underbrace{M_j(x^+,\bar t)-M_j(x^-,\bar t)}_{\text{transport at a common target}}
 +\underbrace{\tfrac12[D_j(x^+,t^+)+D_j(x^-,t^-)]}_{\text{order injection}}\\
 &+\underbrace{M_j(x^+,t^+)-M_j(x^+,\bar t)
             +M_j(x^-,\bar t)-M_j(x^-,t^-)}_{\text{differential target response}} .
\end{align*}
This follows by addition and subtraction, with any fixed derivative convention at a kink. The last term vanishes for shared targets. The injection itself can also depend on the target, which motivates turning it off after one round. A shared target does not freeze the common trajectory.

\subsection{A convergent frozen fit and two different feedback limits}\label{sec:example}
Consider a zero-reward TD problem with discount $0.99$. Sample two source states equally. Their predictions are $\sqrt 2(x+y^2)$ and $\sqrt 2 y$. The first transitions to a successor with prediction $\sqrt 2 T(x,y)/0.99$ and the second terminates. The successor may itself terminate on its next transition. It is not sampled as a source. This is a restricted regression distribution, so a fitted point need not solve the Bellman equation on every state. The stopped population loss in candidate variables $(X,Y)$ is
\[
 L(X,Y;t)=\tfrac12[(X+Y^2-t)^2+Y^2].
\]
The successor feature is deliberately nonlinear. Put
\[
 u=\tfrac1{40},\quad v=\tfrac{19}{40},\quad r=uv,\quad q=u+v-r,\quad p=1-q,\quad
 d=1-\frac{r}{q}\bigl(2-\tfrac{u+v}{2}\bigr)=\tfrac{2991}{3124}.
\]
For $D=0.01$ define
\[
 \phi(x)=\tfrac32 x-\frac{x^3}{2D^2},\qquad T(x,y)=\phi(x)+(d+\eta)y^2,\quad
 0\le\eta\le10^{-4}.
\]
The step ratio is $1:19$, and the total times the frozen Hessian norm is $0.5$ at the origin. We do not renormalize at the perturbed input.

\begin{theorem}[Order selects the feedback limit]\label{th:global}
Start both branches at $(0,\epsilon)$ for $0<|\epsilon|\le10^{-3}$. For each fixed $|t|\le D+10^{-6}$, every original inner step is contractive on $|x|\le0.011$, $|y|\le0.001$ in Euclidean norm. Let $\Delta_\infty$ denote the limiting S minus L difference in the first coordinate. With separate rebuilding, the following limits hold:
\begin{center}
\begin{tabular}{@{}lccc@{}}
\toprule
Choice of endpoints & S limit & L limit & $\Delta_\infty$\\
\midrule
Original two orders & $(D,0)$ & $(-D,0)$ & $2D$\\
Only the cubic difference, $M\pm C/2$ & $(D,0)$ & $(-D,0)$ & $2D$\\
Original endpoints with $\pm C/2$ removed & $(D,0)$ & $(D,0)$ & $0$\\
One cubic injection, then $M$ forever & $(D,0)$ & $(-D,0)$ & $2D$\\
\bottomrule
\end{tabular}
\end{center}
With the target locked at its initial value, all branches converge to $(T(0,\epsilon),0)$. With any common moving target bounded by $D+10^{-6}$ in absolute value, the paired distance tends to zero. This includes reference replay and the mean of the two current predictions.
\end{theorem}

\begin{proof}
\textbf{Exact polynomial identities.}
Write $e=x+y^2-t$, $w=(e,y(1+2e))$, $w_y=y(1+2e)$. For steps $a,b$ in either order the intermediate coordinates are $(x-ae,y-aw_y)$. Direct substitution gives
\[
 (F_{a,b})_x=x+q(t-x)+y^2[-q+r(2-a)+4r(1-a)e-4ra e^2].
\]
In particular,
\[
 C_x=r(v-u)w_y^2,\qquad F_S-F_L-C=(0,-2r(v-u)(u+v)w_y^3).
\]
Thus removing $C$ leaves precisely the midpoint in the first coordinate. Retaining only $C$ gives exactly the original first-coordinate update at a given input. Under rebuilding, the midpoint has the form
\begin{align}
 M_x&=x+Q(\phi(x)-x)+b_0 y^2,\label{eq:mid}\\
 Q&=q-r(3-e)y^2,\qquad b_0=q\eta+r(3-e)(1-d-\eta)y^2.\nonumber
\end{align}
These equalities are polynomial identities. The coefficient $d$ centers the two leading signed terms at $\eta=0$.

\textbf{Bounds on the entire path.}
Take $|x|\le0.011$, $|y|\le10^{-3}$. Since $|\phi(x)|\le D$, every allowed target obeys $|t|\le D+10^{-6}$. Thus $|e|<0.022$ and
\[
 H=\begin{pmatrix}1&2y\\2y&1+2e+4y^2\end{pmatrix},\qquad
 0.95 I\preceq H\preceq1.05 I.
\]
The row sums of $|H-I|$ give the bound. Each true inner map has Lipschitz constant at most $1-0.95a$ on this box. Its new $x$ is a convex combination of $x$ and $t-y^2$, and its new $y$ is $y(1-a-2ae)$. Thus each inner step stays inside. The two true steps reduce $|y|$ by a factor at most $(1-0.956u)(1-0.956v)$. For either modified rule the extra deviation from a true endpoint or the midpoint in $y$ is bounded by $r(v-u)(u+v)|w_y|^3$. The resulting factor is below $0.54$. The first coordinate is an original endpoint or their midpoint. All rules therefore preserve the box. This does not assert that the synthetic endpoints are gradient steps.

\textbf{Signs and escape from zero.}
Within the box, $0.48<Q<0.49$, $0\le b_0<0.00005$, and $C_x/2>0.0024 y^2$ for $y\ne0$. At the first update, the two original and two cubic-only branches take opposite signs and satisfy $|x_1|>0.002\epsilon^2$. The branches with $C$ removed both have $x_1>0$, including $\eta=0$, because $b_0>0$ when $y\ne0$.

Write $s=|x|$. On $[0,1.1D]$ the function $f_Q(s)=(1-Q)s+Q\phi(s)$ is increasing for every allowed $Q$, since $\phi'\ge-0.315$. It fixes $0,D$ and satisfies $f_Q(s)\ge1.18s$ for $s\le D/2$. For the original and cubic-only orders the signed addition to $f_Q(s)$ points outward in each respective half of the box. For the branches with $C$ removed it points outwards on the positive half. Thus each reaches $s\ge D/2$ and stays there.

For a single injection followed by $M$, the negative branch instead has an inward term bounded by $0.00005y^2$. While $s\le D/2$ and $s\ge0.001y^2$, its next magnitude is at least $1.13s$ and the inequality $s\ge0.001y^2$ persists because $|y^+|\le0.54|y|$. Once $s\ge D/2$, monotonicity and $f_Q(D/2)\ge1.18D/2$ keep it there. The inward term is at most $5\cdot10^{-11}$, below the margin $0.18D/2$. The positive branch has only outward drift.

\textbf{Limits.}
For $D/2\le s\le1.1D$,
\[
 f_Q(s)-D=(s-D)\left[1-\frac{Q s(s+D)}{2D^2}\right].
\]
The bracket lies between zero and $0.82$. All additional terms are bounded by a constant times $y^2$ and decay geometrically. Iterating the resulting error inequality proves $s\to D$. Under any shared target, the first-coordinate difference instead satisfies $\Delta_{j+1}=p\Delta_j+O((y_j^+)^2+(y_j^-)^2)$, where superscripts denote the two branches. This tends to zero. A constant target gives the same recursion for each individual error to that target.
\end{proof}

\paragraph{Where the amplification enters.}
At the origin $P=pI$, $A=\operatorname{diag}(p+1.5q,p)$, and $\mathcal C((0,1))=(r(v-u),0)$. The two orders have the same first derivative, with an unstable first direction and a stable second direction. For a single injection, the leading separation after $k$ further rounds is $r(v-u)\epsilon^2$ times $1.2440625^k$ with rebuilding and $0.511875^k$ with a shared target. Theorem~\ref{th:global} establishes the limits separately. These calculations illustrate the local part of Theorem~\ref{thm:pulse} with $x_*=(0,0)$, $z=(0,1)$ and $c_z=\mathcal C(z)$. If one interpolates between the reference target and self feedback with weight $\rho$ on the latter, the first-direction multiplier becomes $p+1.5q\rho$ and crosses one at $\rho=2/3$. This last statement concerns the linearized response only.

\paragraph{From a vanishing initial gap to a fixed separation.}
For a single injection each magnitude exceeds $0.002\epsilon^2$ after the first round. Until reaching $D/2$, both grow by at least a factor $1.13$ per round. Once there they stay in opposite outer halves of the box. Consequently $|\Delta|\ge D$ after at most
\[
 1+\left\lceil\frac{\log(D/(0.004\epsilon^2))}{\log(1.13)}\right\rceil
\]
rounds, including the injection. This bound uses the invariant regions, not a uniform extrapolation of the fixed-horizon expansion.

\begin{center}
\small
\begin{tabular}{@{}lrrrr@{}}
\toprule
Single injection & Round 1 & Round 6 & Round 21 & Round 101\\
\midrule
Self & $5.34\,10^{-9}$ & $1.59\,10^{-8}$ & $4.21\,10^{-7}$ & $0.0200$\\
Reference replay & $5.34\,10^{-9}$ & $1.88\,10^{-10}$ & $8.15\,10^{-15}$ & $4.41\,10^{-38}$\\
\bottomrule
\end{tabular}
\end{center}
The table illustrates first-coordinate differences for $\epsilon=10^{-3}$ and $\eta=0$ using 85-digit arithmetic. The reference is the midpoint trajectory without an injection.

\paragraph{Scope.}
The centering matters. Outside the stated range, at $\eta=0.01$, $q\eta>r(v-u)(1.044)^2/2$. The same box bounds hold for $e$ and $Q$, and $b_0\ge q\eta$. Both original orders then enter the positive half and converge to $(D,0)$. At $\eta=0$ the first positive displacement after removal is only of order $\epsilon^4$, so finite precision may obscure its sign. The construction uses a projected feedback mode with gain exceeding one, engineered nonlinear features and incomplete source coverage. Its two limits are different solutions of the sampled regression. Neither limit is an unbounded trajectory. The common moving target controls for changes in the target level while removing differential feedback. It does not identify a unique cause of failure in a deep ReLU network, where activation changes and common target motion can also matter.

\subsection{Measuring feedback along a moving network trajectory}

\paragraph{Design.}
We drew 16 independent base groups disjoint from those in Table~\ref{tab:cubic}, each with one initialization, feature matrix and reward vector. We tested three transition laws per group, giving 48 paired starts at each of two reward scales. The laws use a hub, a hub with a cycle, or three random successors with Dirichlet weights. All include a uniform restart. The secondary multiplier $0.6$ shares random draws with the primary scale. The 15-state, 4,801-parameter ReLU network uses 256 transitions per round and the same batch for both steps. We split the total step size $0.5/L_0$ in proportions $5\%$ and $95\%$, using the initial frozen population curvature $L_0$. All runs survived ten small-first rounds. We branched at the same parameters and shared subsequent transition streams. Intervals use 10,000 paired percentile resamples of the 16 groups. We fixed the comparisons locally before generating this panel.

\paragraph{Repeated injection.}
For each order contrast, compare separate rebuilding to holding successor predictions fixed at round ten. A failure by round 1,000 is a nonfinite iterate or prediction, parameter norm above $100$ times the initial norm, or value RMS above $100$ times the solution RMS. Let $D_{a,b}$ denote the small-first minus large-first event proportion for target rule $a$ and order contrast $b$. Define $I_b=D_{\self,b}-D_{\rm lock,b}$. The primary contrast is $I_{\rm full}-I_{\rm minus}$, where the latter removes $C$ from the order difference at the actual midpoint. It compares signed gaps and is not a mediated fraction.

\begin{center}
\small
\begin{tabular}{@{}clccc@{}}
\toprule
Scale & Order difference & Self (S,L) & Locked (S,L) & $I_b$ in points [95\% interval]\\
\midrule
1 & Full & 48, 0 & 0, 0 & $100.0\ [100.0,100.0]$\\
& Only $C$ & 47, 0 & 2, 0 & $93.8\ [83.3,100.0]$\\
& Without $C$ & 19, 36 & 0, 0 & $-35.4\ [-47.9,-20.8]$\\
\midrule
0.6 & Full & 36, 0 & 0, 0 & $75.0\ [58.3,89.6]$\\
& Only $C$ & 38, 0 & 0, 0 & $79.2\ [62.5,93.8]$\\
& Without $C$ & 7, 10 & 0, 0 & $-6.3\ [-20.8,8.3]$\\
\bottomrule
\end{tabular}
\end{center}
The primary contrast (in percentage points) was $135.4$ $[120.8,147.9]$ and the secondary contrast was $81.3$ $[56.3,104.2]$. The degenerate bootstrap interval in the first row reflects a constant sample outcome. It cannot quantify uncertainty about unobserved failures. Locking nearly eliminates every failure, so the contrast may reflect a floor effect. Only 22 of 48 original large-first runs at scale one achieved less than $5\%$ relative error. No locked run did.

\paragraph{A moving shared target.}
For each pair, instead average the two current successor predictions before each fit. Stop both branches at the first event and score $+1$ if S failed first, $-1$ if L failed first, and zero for simultaneous or no failures. Under the full update at scale one, five pairs had S first, eleven had L first, two failed simultaneously and thirty had no failure. With only $C$, 31 were S first and 17 failed simultaneously. Thus differential feedback is not necessary for failures in the synthetic rule. Separate versus shared rebuilding increased the mean signed score by $1.125$ $[1.000,1.250]$ for the full update and $0.333$ $[0.188,0.479]$ for only $C$. Both passed the planned directional criterion. At scale $0.6$ the respective differences were $0.750$ and $0.146$. The second fell short of the required $0.30$. The directional criterion required both differences to be at least $0.30$ with positive interval lower bounds. These priorities do not estimate 1,000-round marginal risks under shared targets.

\subsection{A single injection and differential transport}

\paragraph{No further order forcing.}
At round 11 set the two parameters to $M\pm C/2$ and the reference to $M$. In all later rounds every trajectory uses the same midpoint rule with its own input. The reference always rebuilds. Under self feedback each branch supplies its own successor values. Under replay both receive the reference successor values. A third pair locks predictions at round ten. We measured the RMS difference between the two branches' value vectors. All 48 pairs per scale were observed through 20 further rounds. The primary horizon was five further rounds. We floored distances at $10^{-12}$ for ratios. All 48 primary pairs exceeded this floor in both arms. We required at least 45 such pairs and a ratio interval strictly above one. For the repeated test we required at least 45 prefixes, both full and cubic-only self gaps of at least $0.70$, both corresponding $I_b$ values of at least $0.50$ and a primary contrast of at least $0.50$ with a positive interval lower bound, all on the proportion scale. The primary panel met these thresholds. The other lags and secondary comparisons describe sensitivity.

\paragraph{Transport on a nonstationary path.}
Let $z_j$ be the unperturbed midpoint trajectory, $T_j$ its batch-specific target and $M_j$ its midpoint map with the target argument explicit. Put $P_j=\partial_x M_j$, $B_j=\partial_t M_j$ at $(z_j,T_j(z_j))$, and $K_j=DT_j(z_j)$. Starting with the single vector $d_0=C$ at the first midpoint, the two tangent recursions are
\[
 d_{j+1}^{\self}=(P_j+B_jK_j)d_j^{\self},\qquad d_{j+1}^{\rm replay}=P_j d_j^{\rm replay}.
\]
Indeed, replace the first injection by $\pm\alpha C/2$. At $\alpha=0$ the paths coincide. Differentiating their difference gives these updates. For a fixed finite horizon and a smooth neighborhood of the reference path, Taylor expansion of the two symmetric branches gives the value difference $\alpha DV(z_k)d_k+O_k(\alpha^3)$ when the maps are $C^3$. At a kink we use the implementation's zero derivative convention and make no smooth remainder claim. The measurement uses $\alpha=1$. This pathwise product generalizes the constant matrices of Theorem~\ref{thm:pulse} to changing batches along a moving trajectory. The pathwise check was added after the finite differences were observed. It uses actual batches and is not a forecast.

\begin{center}
\small
\begin{tabular}{@{}crrrrc@{}}
\toprule
Scale & Lag & Self / replay [95\% interval] & Tangent ratio & Self / initial & Self larger\\
\midrule
1 & 1 & $2.68\ [2.02,3.63]$ & 2.74 & 1.05 & 43/48\\
& 5 & $7.71\ [3.39,15.36]$ & 7.47 & 1.18 & 42/48\\
& 10 & $4.17\ [0.97,13.92]$ & 3.88 & 1.32 & 38/48\\
& 20 & $0.72\ [0.22,2.17]$ & 0.22 & 2.55 & 26/48\\
\midrule
0.6 & 1 & $2.40\ [1.99,2.99]$ & 2.42 & 1.04 & 48/48\\
& 5 & $9.07\ [6.73,12.45]$ & 9.48 & 1.31 & 47/48\\
& 10 & $14.73\ [10.13,21.69]$ & 15.05 & 1.66 & 47/48\\
& 20 & $7.44\ [2.43,18.68]$ & 5.44 & 2.57 & 43/48\\
\bottomrule
\end{tabular}
\end{center}

All ratios are geometric means of paired distance ratios. At scale one and lag five the self and replay distances relative to the injected gap were $1.18$ $[0.89,1.60]$ and $0.153$ $[0.083,0.336]$. Thus self feedback mostly preserved a difference that replay attenuated. The interval for absolute growth under self feedback includes one. Tangent and measured self-versus-replay directions agreed on 45 of 48 pairs at this horizon. Value vector relative errors were below $1\%$ on 37 self and 36 replay pairs, with large errors in some remaining cases. At lag 20 the scale-one advantage was absent. The data support a short-horizon feedback effect in this design. They do not show that an isolated cubic contribution explains every long-run failure.

\clearpage
\subsection{Which other directions produce a comparable response?}\label{app:direction}

An order reversal supplies a particular perturbation $C$. To test its specificity we kept the pulse design of Appendix~\ref{app:feedback} and changed only the injected vector $d$ in $M\pm d/2$. All directions have $\|d\|_2=\|C\|_2$. We fixed the comparison locally before drawing 24 new independent groups. Each group supplies the same three transition laws at both reward scales, with one initialization per group. We observed all 72 starts per scale at the primary lag of five rounds.

\paragraph{Controls.}
Let $V$ collect the 15 state values and let $\delta(d)=V(M+d/2)-V(M-d/2)$. Our primary control matches $\|\delta(C)\|_2$ as well as $\|C\|_2$. We also matched the full signed vector $\delta(C)$, drew isotropic parameter directions, and tested the directions of the frozen gradient, the actual order difference and the remaining difference $F_S-F_L-C$. We rescaled even the latter two to the norm of $C$. These tests concern direction at one input. Table~\ref{tab:cubic} instead retains the original sizes and intervenes repeatedly.

For each start we paired four Gaussian draws across the three randomized controls. For an isotropic direction we normalized the draw. For the primary control we projected it onto the null space of $DV(M)$ and normalized this projection to obtain $n$. We rotated $n$ toward a unit vector in the row space and bisected the angle using the actual nonlinear output distance. The row direction was the leading right singular vector oriented toward the draw, plus $0.25$ times the normalized row projection of the draw, renormalized. We used the leading vector alone if the mixture fell short. For the signed match we solved a nonlinear least-squares problem over row vectors $a$ in the same row space, with $d=\|C\|(n+a)/\|n+a\|$. Both constructions use only information available at injection. Neither draws uniformly from the set of matches. All 2,304 directions were available. Maximum relative mismatches were below $10^{-9}$ for parameter length, output distance and signed output difference under their respective constraints.

\paragraph{Paired readout.}
Write $S_d$ and $R_d$ for the value RMS gaps under separate rebuilding and moving reference replay at lag five. Let $I_d$ be the gap at injection and $G_d=S_d/R_d$. We averaged log ratios over draws within a start, then over the three laws within each group. We resampled whole groups 10,000 times for paired percentile intervals. The primary comparison was $G_C/G_d$ for the distance match at scale one. We required at least 22 complete groups and an interval strictly above one to claim greater relative gain. All 24 groups were complete and all primary distances exceeded $10^{-12}$.

\begin{center}
\small
\begin{tabular}{@{}lrrrrl@{}}
\toprule
Direction, scale one & $I_d/I_C$ & $S_d/I_d$ & $R_d/I_d$ & $G_d$ & $G_C/G_d$ [95\% interval]\\
\midrule
Cubic $C$ & 1 & 1.588 & 0.213 & 7.440 & Reference\\
Output distance match & 1 & 1.205 & 0.169 & 7.130 & $1.044\ [0.910,1.201]$\\
Signed output match & 1 & 1.433 & 0.177 & 8.076 & $0.921\ [0.860,0.988]$\\
Isotropic & 0.022 & 2.293 & 1.288 & 1.780 & $4.181\ [2.904,5.905]$\\
Frozen gradient & 0.978 & 1.710 & 0.338 & 5.063 & $1.470\ [1.317,1.633]$\\
Order difference & 0.542 & 1.576 & 0.290 & 5.440 & $1.368\ [1.224,1.539]$\\
Remaining difference & 0.114 & 1.695 & 0.991 & 1.710 & $4.351\ [3.168,6.026]$\\
\bottomrule
\end{tabular}
\end{center}

The entries are geometric means with marginal intervals. The primary comparison was inconclusive. Relative to the distance match, $C$ gave larger gaps under both rebuilding ($1.318$ times) and replay ($1.263$ times). The signed match interval becomes $[0.838,1.009]$ after Bonferroni adjustment over six comparisons. At scale $0.6$, the ratios against the distance and signed matches were $0.651$ $[0.554,0.762]$ and $0.779$ $[0.708,0.843]$, respectively. Two scale-one branches crossed a threshold in round 26, affecting only the lag-20 isotropic and remaining-direction comparisons, each with 23 complete groups.

An isotropic perturbation changes the initial values very little. Matching the output distance also restricts direction. At scale one the mean absolute cosine with $C$ was $0.789$ in parameter space and $0.992$ between the two value differences. For a unit direction $z$, let $\nu_1>\nu_2$ be the largest two singular values of $DV(M)$ and $v_1$ its leading right singular vector. Then
\[
 \|DV(M)z\|^2\le \nu_2^2+(\nu_1^2-\nu_2^2)|v_1^\top z|^2.
\]
This follows by separating the leading singular component from the rest. At scale one both $C$ and the distance match averaged $0.886$ in linearized gain relative to $\nu_1$. Solving the inequality per direction, clipping a negative squared lower bound at zero, gives a mean lower bound of $0.818$ on the absolute projection for each group of directions. This restriction concerns the linearized gain. The data establish neither a unique role for $C$ nor equivalence of all matched directions.

\clearpage
\subsection{When does the cubic term point along a sensitive direction?}\label{app:align}

The preceding comparison raises a local question. Can we bound the alignment of $C$ without evaluating the third derivative of the regression loss? We use derivatives of the output map at the round input $q$ to bound the response at the midpoint $M$. These points can have different activation masks.

Write the frozen loss as $\frac12(V-t)^\top \Omega(V-t)$ up to a constant, with diagonal empirical weights $\Omega$ and statewise mean labels $t$ on sampled states. At $q$ use the initial-mask extension and put
\[
 J=DV(q),\quad r=\Omega(V(q)-t),\quad w=J^\top r\ne0,\quad d=w/\|w\|,\quad
 K=D^2V(q)[d,\cdot].
\]
Define
\[
 b_1=J^\top \Omega Kd,\qquad b_2=2K^\top \Omega Jd,\qquad b=b_1+b_2,\qquad
 \beta=\tfrac12uv(v-u)\|w\|^2.
\]
The first term maps output curvature back through the Jacobian. The second accounts for the change in that Jacobian along the gradient.

\begin{proposition}[Alignment from output derivatives]\label{prop:align}
Let $\eta$ bound the norm of $e=\sum_i r_i D^3 V_i(q)[d,d,\cdot]$, identifying a linear functional with its vector. Suppose $b\ne0$ and let $L$ be any nonzero linear readout of parameter displacement with a unit leading right singular vector $v_1$. Set $a=|v_1^\top b|/\|b\|$ and $\rho=\eta/\|b\|$. If $\rho<a$, then $C\ne0$ and
\[
 \frac{\|LC\|}{\|L\|_{\rm op}\|C\|}
 \ \ge\ \frac{|v_1^\top C|}{\|C\|}
 \ \ge\ a\sqrt{1-\rho^2}-\rho\sqrt{1-a^2}.
\]
The second bound is sharp given only the ball $\|e\|\le\eta$ in dimension at least two.
\end{proposition}
\begin{proof}
Differentiate the frozen loss three times along $d,d,h$, treating $d$ as fixed. Applying the product rule gives $h^\top(b_1+b_2+e)$, so Proposition~\ref{prop:cubic} yields $C=\beta(b+e)$. Orient $v_1$ toward $b$. The ray from zero through $b+e$ makes an angle of at most $\arcsin\rho$ with $b$, by the distance from $b$ to the ray. Its angle with $v_1$ is thus at most $\arccos a+\arcsin\rho<\pi/2$. Taking cosines gives the second inequality. A tangent ray in their plane turning away from $v_1$ attains it, using any plane containing $b$ if they are collinear. Projecting $LC$ on the corresponding left singular vector gives the first inequality.
\end{proof}

\paragraph{A bound using just layer norms.}
For a three-layer scalar network let $a_1,a_2,a_3$ be the Frobenius norms of the layer blocks of $d$, including the first bias and excluding the other biases. Put $\bar x_i=(x_i,1)$. One may take
\[
 \eta_0=2\sqrt{a_1^2a_2^2+a_1^2a_3^2+a_2^2a_3^2}\sum_i |r_i|\,\|\bar x_i\|.
\]
Indeed, only the trilinear path through all three layers survives the third derivative. Inserting a unit test vector $h$ in layer one gives two permutations bounded in sum by $2\|h_1\|a_2a_3\|\bar x_i\|$, since masks have norm at most one. The other insertions give the cyclic terms. Cauchy--Schwarz over disjoint blocks and the triangle inequality over states prove the bound. A tighter option is $\eta_1=\sum_i |r_i|\|D^3V_i(q)[d,d,\cdot]\|$. For fixed $q,d$ the first bound shrinks linearly as the residual is scaled down, while $b$ stays fixed.

\paragraph{How a dominant output mode enters.}
Let $u_1,v_q$ be a leading singular pair of $J$, with singular values $\sigma_1>\sigma_2$. For $y=\Omega Kd$ with $u_1^\top y\ne0$, expanding $b_1=J^\top y$ in singular vectors gives
\[
 \tan\angle(b_1,v_q)\ \le\
 \frac{\sigma_2}{\sigma_1}\frac{\|(I-u_1u_1^\top)y\|}{|u_1^\top y|},
\]
where the angle is acute or zero. Indeed, the parallel component has magnitude $\sigma_1|u_1^\top y|$, while the perpendicular component has norm at most $\sigma_2\|(I-u_1u_1^\top)y\|$. Thus a spectral gap can favor alignment when output curvature excites that mode. If $b_2$ lies in the same circular cone of half-angle below $\pi/2$ about the oriented $v_q$, so does $b$ by convexity. For a readout at $M$ one must also account for rotation of the leading direction. Proposition~\ref{prop:align} uses the actual readout direction there.

Gradient alignment alone is insufficient. For $V(x,y)=x(1+y)$ at the origin with label $-1$ and unit weight, $w=(1,0)$ is the leading direction of $J$, yet $b+e=(0,2)$. Here the cubic term is orthogonal to that direction.

\clearpage
\subsection{A finite bound on the next rebuilt labels}\label{app:targetbound}

Let $S$ select successor rows from the next batch of size $N$ and $P=\gamma S/\sqrt N$. Thus $\|P\delta(C)\|$ is the actual RMS difference between the next two sets of stopped labels. Rewards cancel. Under shared replay the difference is zero. Under separate rebuilding we can lower-bound it even if the injected networks cross activation boundaries.

\begin{corollary}[Finite target difference]\label{cor:finite-target}
Set $d_0=\beta b$, $z_\pm=M\pm d_0/2$ and $s=\beta\eta/2$. Here $\eta$ is any valid error bound from Proposition~\ref{prop:align}, even if $\rho\ge a$. Suppose that for each sign and state,
\[
 |V_i(z_\pm+h)-V_i(z_\pm)|\le s\,\ell_i^\pm\qquad(\|h\|\le s).
\]
Writing $[\,\cdot\,]_+$ and absolute values componentwise, we have
\[
 \|P\delta(C)\|\ \ge\
 \big\|P\big[|\delta(d_0)|-s(\ell^++\ell^-)\big]_+\big\|.
\]
\end{corollary}
\begin{proof}
Since $C=d_0+\beta e$, each actual endpoint lies in its corresponding ball. The reverse triangle inequality bounds each absolute output difference from below. For nonnegative discounts, the selector copies individual coordinates with a common nonnegative scale, so the inequality survives taking the norm.
\end{proof}

\paragraph{Evaluating the radii.}
For each center let $W_2,W_3$ denote the second and third weight matrices, $h_i,k_i$ the two hidden activations and $x=\|\bar x_i\|$. A valid choice at this center is
\[
 l_2^2=\|W_2\|_{\rm op}^2 x^2+(\|h_i\|+sx)^2+1,\qquad
 \ell_i^2=\|W_3\|_{\rm op}^2 l_2^2+(\|k_i\|+sl_2)^2+1.
\]
To verify this, let $r_j$ be the size of the perturbation in layer $j$, including its bias. ReLU is nonexpansive, so the first activation changes by at most $xr_1$. The second changes by at most
$\|W_2\|_{\rm op}xr_1+r_2\sqrt{(\|h_i\|+sx)^2+1}\le l_2\sqrt{r_1^2+r_2^2}$.
Applying the same argument at the output yields $\ell_i\sqrt{r_1^2+r_2^2+r_3^2}\le s\ell_i$. No fixed-mask assumption is needed between the centers and the actual endpoints.

\paragraph{Post hoc check on the direction panel.}
For value alignment we used $L=DV(M)$ and measured $|v_1^\top C|/\|C\|$. For the finite response we divided the actual label RMS difference by $\|P DV(M)\|_{\rm op}\|C\|$ and the lower bound by $\|P DV(M)\|_{\rm op}(\|d_0\|+2s)$, an upper bound on this denominator. Both denominators were positive. The common normalization uses a local derivative, while the numerator uses actual finite differences. Entries below are means of 72 per-start values at each scale. The two lower bounds use $\eta_0$ and $\eta_1$, respectively.

\begin{center}
\small
\begin{tabular}{@{}lrrrr@{}}
\toprule
Quantity & Scale & Layer bound & Per-state bound & Measured\\
\midrule
Value alignment & 1 & 0.847 & 0.867 & 0.881\\
                & 0.6 & 0.680 & 0.706 & 0.719\\
Normalized next-label response & 1 & 0.582 & 0.664 & 0.738\\
                & 0.6 & 0.478 & 0.560 & 0.607\\
\bottomrule
\end{tabular}
\end{center}

At scale one the mean absolute alignments of $b_1$ and $b_2$ with $v_1$ were $0.974$ and $0.806$. Their mean signed mutual cosine was $0.808$, and $\eta_0/\|b\|$ averaged $0.067$. The layer bound on alignment reached $0.8$ on 54 of 72 starts. At scale $0.6$ it did so on 20 of 72. The per-state finite bound was positive on all 144 starts. The calculations use floating point and these thresholds are descriptive. A large initial target difference need not persist through later fits. The bounds concern the source and its first transfer to labels, leaving the multi-round comparison to Appendix~\ref{app:direction}.

\clearpage
\subsection{One reversal followed by identical gradient steps}\label{app:escape}

This proves the escape claim in Theorem~\ref{thm:pulse}. The construction separates the coordinate that receives the order difference from the coordinate that diverges. All later rounds can consist of the same two genuine gradient steps on both branches.

\paragraph{TD model.}
Sample two source states equally. They have zero reward and values $\sqrt{2}x$ and $\sqrt{2}y\sqrt{1+2y/3}$. The second terminates. The first leads to a successor with value $\sqrt{2}T(x,y)/\gamma$, where $\gamma=0.99$. This successor terminates with reward $-\sqrt{2}/\gamma$ and is never sampled as a source. Thus $(-1,0)$ represents the Bellman solution even at the successor. As in Appendix~\ref{sec:example}, we use an engineered feature and incomplete source coverage. Write
\[
 z=x+y,\quad \phi(z)=(3z+z^2)/2,\quad T(x,y)=\phi(z)+\kappa y^2,\qquad
 0.956\le\kappa\le0.957.
\]
At stopped target $t$ the loss in candidate coordinates is
\[
 L(X,Y;t)=\tfrac12[(X-t)^2+Y^2]+\tfrac13Y^3.
\]
Work on $\mathbb R\times[0,10^{-3}]$, where the model is smooth on a neighborhood. For $u=1/40$, $v=19/40$, put $r=uv$, $q=u+v-r$ and $p=1-q$. Each step of size $a\in\{u,v\}$ maps the strip into itself and contracts distances by at most $1-a$ for every fixed target. Indeed, the update is $(X-a(X-t),Y-a(Y+Y^2))$ and the Hessian is $\operatorname{diag}(1,1+2Y)$.

\begin{theorem}[Escape from a single cubic order difference]\label{thm:escape}
Start at $y_0=\epsilon$, $0<\epsilon\le10^{-3}$, $|x_0+y_0|\le10^{-4}\epsilon^2$. Use S on one branch and L on the other in round one. Use L on both branches forever after. Under separate rebuilding, the S branch has $x_n\to+\infty$, while the L branch converges to $(-1,0)$. The same conclusions hold with the midpoint rule $M$ on both branches after round one. In either case, removing $C$ in round one makes both branches converge to $(-1,0)$. Replaying the unmodified L branch's targets on both branches also makes them converge to $(-1,0)$.
\end{theorem}

\begin{proof}
\textbf{Source.} For steps $(a,b)$ in either order the first coordinate is $x'=px+qt$. The second coordinate is independent of $t$. Since its gradient is quadratic, subtraction of the two orders gives exactly
\[
 F_S-F_L=C=(0,r(v-u)y^2(1+y)^2).
\]
Thus $\Delta x_1=0$ and $\Delta y_1>0$, with differences taken as S minus L. Removing $\pm C/2$ from the two endpoints replaces both by their midpoint. Each second-coordinate map is increasing and contracts by at most $p=0.511875$, so $0\le y_n\le p^n\epsilon$ and $0<\Delta y_n\le p^{n-1}\Delta y_1$ on the original paired paths.

\textbf{Signs.} Substitution of $t=T(x,y)$ gives
\begin{align*}
 z'&=f(z)+d_a(y)y^2,\qquad f(z)=z+\tfrac q2 z(1+z),\\
 d_a(y)&=q\kappa-(u+v)+3r-ra+2r(1-a)y-ray^2 .
\end{align*}
The midpoint uses $a=(u+v)/2$ in this affine expression for $d_a$. Each $d_a$ increases in $y$ and $\kappa$ on the given ranges. Evaluating the corners gives
\[
 0.00197<d_u<0.0025,\qquad -0.0034<d_v<-0.0028,\qquad
 -0.0007<d_{(u+v)/2}<-0.00018.
\]
Since $|f(z_0)|<0.000125\epsilon^2$, the S branch starts with $z_1^+>0.00184\epsilon^2$. Both the L branch and a midpoint start have $z_1\in(-0.5,0)$.

\textbf{Invariant regions.}
On the positive branch, either permitted continuation gives
\[
 z_2^+\ge (1+q/2)z_1^+-0.0034p^2\epsilon^2
 >0.00139\epsilon^2>0.02(y_2^+)^2.
\]
Whenever $z\ge0.02y^2$ and $z>0$, the next $z$ is at least $(1+q/2-0.0034/0.02)z>1.07z$. Since $y$ shrinks, the region persists. On the negative branch, $|z|$ grows by at least a factor $1+q/4$ until $z\le-0.5$. The function $f$ is increasing on $[-1.01,0]$, with $f(-1.01)-0.0034\cdot10^{-6}>-1.01$ and $f(-0.5)<-0.5$. Thus the branch enters and stays in $[-1.01,-0.5]$. There $f(z)+1=(z+1)(1+qz/2)$ with multiplier in $(0,0.878)$. The additive error decays geometrically, proving convergence to $-1$. This also proves the removal claim.

\textbf{Transmission.}
Writing $\Delta t_n=T(x_n^+,y_n^+)-T(x_n^-,y_n^-)$, the sign and strip bounds give, for every $n\ge1$,
\begin{align*}
 \Delta t_n&=\tfrac12(3+z_n^++z_n^-)\Delta z_n
      +\kappa(y_n^++y_n^-)\Delta y_n\ \ge\ 0.995\Delta z_n,\\
 \Delta x_{n+1}&=p\Delta x_n+q\Delta t_n
       =q\sum_{j=1}^n p^{n-j}\Delta t_j\ \ge\ 0.995q z_n^+ .
\end{align*}
The entire first-coordinate difference comes from target differences. In particular $\Delta x_2\ge0.995q\Delta y_1$. The lower bound grows at least geometrically from $n=2$. With any common target sequence the $x$ coordinates remain identical, and replay from the L branch therefore gives the same limit as L.
\end{proof}

The starting region has width $2\cdot10^{-4}\epsilon^2$ in $z_0$. The theorem gives no prevalence estimate.

\subsection{Separating target response from parameter transport}\label{app:transmission}

Labels can cancel in the batch gradient. Consider two inputs $x^\pm$, their respective labels $t^\pm$ on the same batch, and the two-step midpoint fit $M$. Put $\Delta t=t^+-t^-$ and $\bar t=(t^++t^-)/2$. The part of the next parameter difference that changes sign on exchanging the two labels is
\[
 Y=\tfrac12\sum_{\sigma\in\{+,-\}}\big[M(x^\sigma,t^+)-M(x^\sigma,t^-)\big],
\]
where we count both branches even if their inputs coincide. At fixed $x$, write $J_x$ for the Jacobian of the vector of $N$ batch predictions and $g(x,t)=J_x^\top(V(x)-t)/N$. For each order $(a,b)$ put $h_\pm=x-ag(x,t^\pm)$. Let $\operatorname{avg}$ average over the two inputs and the two orders. Define
\[
 U=\operatorname{avg}\left[\left(aJ_x+\tfrac b2(J_{h_+}+J_{h_-})\right)^\top\Delta t/N\right],
 \qquad E=\operatorname{avg}\left[b\|g(h_+,\bar t)-g(h_-,\bar t)\|\right].
\]
Then
\[
 Y=U-\operatorname{avg}\left[b\{g(h_+,\bar t)-g(h_-,\bar t)\}\right],
 \qquad \|Y\|\ge [\|U\|-E]_+ .
\]
The first-step difference is $aJ_x^\top\Delta t/N$. Insert $\bar t$ when subtracting the second gradients. This uses both label assignments and permits mask changes with the derivative convention of Proposition~\ref{prop:cubic}.

\begin{proposition}[A sufficient condition for growth across fits]\label{prop:accumulate}
At each round $n$ use the same fitting rule on the two branches, either $M$ or one common order (then average only over the inputs). Denote the signed parameter gap by $d_n=x_n^+-x_n^-$ and the common-label part by
\[
 X_n=\tfrac12\sum_{\sigma\in\{+,-\}}
       [M_n(x_n^+,t_n^\sigma)-M_n(x_n^-,t_n^\sigma)],
\]
where $M_n$ denotes that rule. For unit vectors $l_n$ let $s_n=l_n^\top d_n$. Suppose $s_m>0$ and for $m\le n<N$,
\[
 l_{n+1}^\top X_n\ge p_n s_n,\qquad
 l_{n+1}^\top U_n-E_n\ge b_n\|\Delta t_n\|,\qquad
 \|\Delta t_n\|\ge k_n s_n
\]
with $b_n,k_n\ge0$ and $p_n+b_n k_n>0$. Then $\|d_N\|\ge s_m\prod_{n=m}^{N-1}(p_n+b_n k_n)$. If the product tends to infinity and one branch stays bounded, the other escapes.
\end{proposition}
\begin{proof}
Adding the four endpoint terms gives $d_{n+1}=X_n+Y_n$. The finite identity above implies $l_{n+1}^\top Y_n\ge l_{n+1}^\top U_n-E_n$. Induction proves the product bound. Without a sign condition the two terms can cancel.
\end{proof}

In Theorem~\ref{thm:escape}, take $l_n$ along $x$ and use the scalar label convention of its loss. Then $l_{n+1}^\top X_n=p\Delta x_n$, $l_{n+1}^\top U_n=(u+v)\Delta t_n$ and $E_n=uv\Delta t_n$. Once $z_n^+\ge1.01$, the target formula gives $\Delta t_n\ge1.5\Delta x_n$, since $z_n^-\ge-1.01$ and $\Delta y_n>0$. The resulting multiplier is $p+1.5q=1.2440625$. Whether this condition persists in deep networks is open.

\subsection{Following the effect of each target update}\label{app:paths}

\paragraph{Finite paths.}
After the single injection in Appendix~\ref{app:direction}, fix a horizon $k$ and a reference sequence from the unperturbed midpoint run. Let $D_j$ be the final signed difference in parameters or values when both branches rebuild separately for $j$ rounds, then replay the reference labels through $k$. Thus $D_0$ uses replay throughout and $D_k$ uses separate rebuilding throughout. For $1\le j\le k$, define $\widetilde D_j$ by exchanging the two branches' labels at round $j$ only, with the same first $j-1$ rebuilt rounds and the same replay suffix. Whenever all paths are observed,
\[
 D_k=D_0+\sum_{j=1}^k H_j+\sum_{j=1}^k B_j,\qquad
 H_j=\tfrac12(D_j-\widetilde D_j),\qquad B_j=\tfrac12(D_j+\widetilde D_j)-D_{j-1}.
\]
The sum telescopes. For the parameter readout at $k=j=1$, $H_1=Y$. For longer paths the replay suffix transports each comparison through the actual nonlinear fits. The remainder $B_j$ includes changes in the common label level and nonlinear responses even under exchange. This decomposition depends on the reference and switch order.

\paragraph{Post hoc readout on the 24 groups of Appendix~\ref{app:direction}.}
After one cubic injection, the median of $\|Y\|/\|C\|$ was $0.864$ at scale one and $0.476$ at scale $0.6$. The corresponding medians of $[\|U\|-E]_+/\|C\|$ were $0.840$ and $0.476$. The bounds were positive on 71 and 72 of 72 starts, respectively. The table measures the projection $\langle\sum_j H_j,D_k\rangle/\|D_k\|^2$ for the parameter readout and the size of the summed remainder relative to the change from replay. All 144 starts were available through lag 20.
\begin{center}
\small
\begin{tabular}{@{}ccrrr@{}}
\toprule
Scale & Lag & Projection, median [quartiles] & Positive & Median $\|\sum B_j\|/\|D_k-D_0\|$\\
\midrule
1 & 1 & $0.724\ [0.394,1.085]$ & 72/72 & $<0.001$\\
  & 5 & $0.829\ [0.573,0.968]$ & 70/72 & $<0.001$\\
  & 20 & $0.619\ [-1.431,2.818]$ & 48/72 & $2.889$\\
0.6 & 1 & $0.367\ [0.190,0.492]$ & 71/72 & $<0.001$\\
    & 5 & $0.687\ [0.337,0.841]$ & 71/72 & $<0.001$\\
    & 20 & $0.745\ [0.219,0.985]$ & 64/72 & $0.290$\\
\bottomrule
\end{tabular}
\end{center}
These projections can be negative or exceed one. At scale one and lag five the contribution of $H_1$ alone had median projection $0.029$. Later target updates mattered. At lag 20 the large spread and cancellation preclude interpreting projections as fractions of failure explained.

\paragraph{Does one real reversal suffice in the network?}
We fixed a separate protocol locally before sampling 24 further groups with the same three laws and two reward scales. After ten S rounds, we ran S for $k$ additional rounds and L for the rest, through round 1,000. The baseline used L throughout the continuation. We also replayed its moving targets on each schedule. All 144 prefixes and baseline runs survived, so no replay was censored. Cells show failures out of 72 starts at each scale under the rule in Appendix~\ref{app:order}.
\begin{center}
\small
\begin{tabular}{@{}llrrrrr@{}}
\toprule
Scale & Targets & $k=0$ & $1$ & $5$ & $20$ & $990$\\
\midrule
1 & Separate & 0 & 2 & 5 & 20 & 70\\
  & Replay   & 0 & 1 & 1 & 1 & 1\\
0.6 & Separate & 0 & 0 & 2 & 10 & 64\\
    & Replay   & 0 & 0 & 0 & 0 & 0\\
\bottomrule
\end{tabular}
\end{center}
The primary scale-one comparison of $k=1$ with $k=0$ under separate rebuilding gave $2.8$ percentage points $[0,6.9]$ by 10,000 paired group bootstrap resamples. It met the coverage requirement of 22 groups but missed the positive lower-bound criterion. Longer S prefixes gave higher aggregate counts. Individual failure sets were not nested. At $k=20$, 19 of the 20 scale-one failures occurred before the switch back to L. These are finite threshold events. The theorem establishes that a single reversal can suffice in a constructed system, while the network evidence is strongest for sustained exposure.

\clearpage
\subsection{How much can a training prefix predict?}\label{app:risk}

The growth condition in Proposition~\ref{prop:accumulate} concerns a realized path. Can information available at round ten predict a threshold crossing on a fresh continuation? There are two obstacles. Even at fixed weights, new batches may change the outcome. A score estimated from ten batches can also misrepresent the dynamics. We separate these effects by repeating the future at each prefix.

\begin{proposition}[A limit on ranking future failures]\label{prop:ceiling}
Let $H$ specify the problem, training state and observed history at a fixed round. Let $D$ indicate failure by a fixed horizon, $p=\Pr(D=1\mid H)$, $\pi=\mathbb E p\in(0,1)$ and $\nu=\mathbb E[p(1-p)]$. Any score computed from $H$ and randomness independent of the future given $H$ satisfies
\[
 \operatorname{AUROC}\le 1-\frac{3\nu^2}{2\pi(1-\pi)}.
\]
Here positive and negative examples are independently drawn and ties receive half credit. The constant three is sharp. For two conditionally independent futures from the same $H$, the probability of disagreement is $2\nu$.
\end{proposition}
\begin{proof}
Condition on two histories with risks $p,q$. The two assignments of positive and negative outcomes have weights $p(1-q)$ and $q(1-p)$. Ranking by risk minimizes the pairwise error, as in bipartite ranking~\citep{menon2016ranking}. Symmetrizing shows that the minimum error times $2\pi(1-\pi)$ equals
\[
 \mathbb E\min\{p(1-q),q(1-p)\}
 =\mathbb E\min(p,q)-\pi^2=\int_0^1(G(t)-\pi)^2\,dt,
\]
where $G(t)=\Pr(p>t)$ and $q$ is an independent copy of $p$. Integrating the tail gives $\nu=\int_0^1(1-2t)(G(t)-\pi)\,dt$. Cauchy--Schwarz yields the result since $\int_0^1(1-2t)^2\,dt=1/3$. Uniformly distributed risks with score $p$ attain equality. Conditional disagreement has probability $2p(1-p)$.
\end{proof}

With $K$ independent continuations and $j$ failures at a prefix, $j(K-j)/(K(K-1))$ estimates $p(1-p)$ without bias. Averaging over prefixes estimates $\nu$. For a forecast $f$ in $[0,1]$, $\mathbb E(D-f)^2=\nu+\mathbb E(p-f)^2$. Even an observer who knows the true transition law faces this first term. Substituting estimates into the AUROC bound gives a noisy estimate of the population bound, with no finite-sample guarantee.

\paragraph{Forecasting protocol.}
We fixed two successive tests locally. Both use the three laws of Appendix~\ref{app:switch} and the single reward multiplier $0.6$. We chose a shorter primary horizon after seeing the earlier failure times in Appendix~\ref{app:forecast}. At round ten we predict failure of small first (S) over rounds 11--138. We seal the forecasts before generating four independent continuations per prefix. We share the underlying draws across laws and networks within each group. We report percentile intervals from 10,000 paired bootstrap draws of whole groups. The primary network uses two width-64 ReLU layers. We also replace ReLU with $\log(1+\exp(5x))/5$ (Softplus), recalculating $L_0$ for each model. Each score must reach AUROC $0.75$ with a lower 95\% bound above $0.5$ and a positive lower bound for its advantage over mean reward. We require at least 20 outcomes per class and at least 38 of 40 or 46 of 48 complete groups. Transfer tests are secondary.

\paragraph{Resampling observed transitions.}
For each of 40 fresh groups we use the inputs of Appendix~\ref{app:forecast} and draw eight simulated futures by resampling the 2,560 transitions with replacement, 256 per round. On identical batches we simulate S, large first (L), and a replay R using S steps with L's moving labels. Simulated stops use only the parameter threshold $B=100\|\theta_0\|$. At the first S stop, with L and R still below threshold, we count
\[
 \|\theta^S-\theta^R\|-\|\theta^R\|> B.
\]
The reverse triangle inequality certifies a crossing on that simulated path. S and R use the same order and start together, so their difference enters through rebuilt labels. This check already uses the simulated S endpoint. We count zero if the reference stops too early or S never stops. The forecast is the count divided by eight. The cost is up to $8\times128\times3$ two-step fits per prefix.

\clearpage
\paragraph{Short and long horizons.}
All 240 prefixes survived. The observed event uses both parameter and value thresholds (Appendix~\ref{app:order}). Scores in the last column still use only 128 simulated rounds. Intervals refer to the short horizon.
\begin{center}
\small
\begin{tabular}{@{}lrrrrrr@{}}
\toprule
Network & S failures & Score [95\% CI] & Raw S & Deterministic & Reward & Score to round 1,000\\
\midrule
ReLU & 291/480 & $0.884\ [0.833,0.922]$ & 0.883 & 0.861 & 0.597 & 0.733\\
Softplus & 271/480 & $0.892\ [0.846,0.928]$ & 0.892 & 0.843 & 0.567 & 0.745\\
\bottomrule
\end{tabular}
\end{center}
Both networks met the short-horizon criteria. The paired advantages over reward were $0.287\ [0.191,0.386]$ and $0.325\ [0.227,0.433]$. The curvature scores were $0.730$ and $0.730$. Counting any simulated S stop (Raw S) changed the forecast on only one ReLU and two Softplus prefixes out of 120 each. Neither difference excluded zero. Against the deterministic simulator the differences were $0.023\ [-0.006,0.055]$ and $0.050\ [0.016,0.089]$. Thus the evidence favors short-horizon simulation but does not establish incremental predictive value for the replay check. By round 1,000, S had failed in 431 and 425 cases. At this horizon the ReLU score also trailed mean reward ($0.737$). For example, among runs with a score of zero, none of 92 ReLU and one of 100 Softplus runs failed within 128 rounds. Yet 71 and 75 of these same runs failed by round 1,000.

\paragraph{Randomness and decisions.}
The four outcomes were mixed at 43/120 ReLU and 51/120 Softplus prefixes. The estimated noise terms were $0.101$ and $0.117$, compared with Brier scores $0.124$ and $0.125$. The estimated AUROC bounds were $0.936\ [0.909,0.957]$ and $0.916\ [0.871,0.948]$. The intervals describe estimation of the bound, not the best attainable score. At a threshold of $0.5$ we caught 272 and 251 failures with 60 and 69 false alarms. Switching to L only on alarm left 19 and 20 failures over 128 rounds. Always switching left four and zero. On ReLU, R failed once and four replays were censored when L failed. On Softplus, all replays survived. At the first observed S failure within the short horizon, the parameter inequality held in 152 of 291 ReLU and 132 of 271 Softplus cases. The other failures crossed the value threshold alone.

\paragraph{Can five simulated rounds replace long rollouts?}
After comparing nine quantities at lags five and ten on the preceding panel, we selected the signed target response along the previous gap. This tests a term in Proposition~\ref{prop:accumulate} without assuming that later responses align. In a deterministic simulation on the empirical distribution, use S and R as the two inputs, with labels from S and L. Write $d_4=\theta^S_4-\theta^R_4$ after four simulated rounds. At the fifth fit, exchange the two label vectors to compute the exact $Y_4$ of Appendix~\ref{app:transmission} using S order only. Score by $d_4^\top Y_4/\|d_4\|$, taking zero for a zero gap. This costs 12 fits to form the inputs and four fits to exchange labels. The control uses the length of the fifth S update. In particular, the signed projection tests one response along a known direction. It omits the common-label term $X_4$ and imposes no directional constraint on later batches.

We fixed this test before drawing 48 new groups. We also tested a width-32 ReLU network (1,377 parameters). All real prefixes survived. One narrow-network simulation exceeded the parameter limit, precluding a score. All four real futures at that prefix failed. We retain them in the records and report discrimination on scorable cases.
\begin{center}
\small
\begin{tabular}{@{}lrrrrr@{}}
\toprule
Network & S failures & Projection [95\% CI] & Update length & Reward & Projection minus length [95\% CI]\\
\midrule
ReLU 64 & 279/576 & $0.715\ [0.636,0.789]$ & 0.707 & 0.609 & $0.008\ [-0.041,0.050]$\\
Softplus 64 & 273/576 & $0.688\ [0.594,0.775]$ & 0.706 & 0.597 & $-0.017\ [-0.060,0.015]$\\
ReLU 32 & 430/572 & $0.665\ [0.523,0.782]$ & 0.728 & 0.542 & $-0.062\ [-0.142,0.005]$\\
\bottomrule
\end{tabular}
\end{center}
No network met the projection criterion. Excluding real failures within the first five continuation rounds gave AUROCs of $0.717$, $0.688$ and $0.667$. A measurable target response therefore gives limited evidence about the sign and persistence of future growth.

\clearpage
\subsection{Does target motion add information at a fixed simulation budget?}\label{app:cheap}
We compare scores from the same 16 simulated S fits, using only the ten observed batches and the given training setup.

\paragraph{A finite change of target.}
Let $D$ and $P$ denote the empirical source weights and transition matrix from the ten observed batches. Write $d$ for a simulated parameter step across a full fit, $u=V(\theta+d)-V(\theta)$ and $e=\gamma Pu$ for the change in the conditional mean target. For the squared loss gradient $g(x,t)=J_x^\top D(V(x)-t)$ and the old target $t$, we have
\[
 \int_0^1 d^\top[g(\theta+sd,t)-g(\theta+sd,t+e)]\,ds
 = \langle u,e\rangle_D
 = \tfrac12(\|u\|_D^2+\|e\|_D^2-\|u-e\|_D^2).
\]
Indeed the gradient difference is $J_{\theta+sd}^\top De$. Integrating along the segment gives the value difference, including across ReLU mask changes by piecewise differentiation. This is a projected change in the gradient field. It need not equal the actual two-step response $Y$ in Appendix~\ref{app:transmission}. A small $u-e$ means that the next target moved with the prediction, so the Bellman residual changed little. We use four statistics, in order,
\[
 \operatorname{mean}\frac{\|e\|_D}{\|u\|_D},\qquad
 \operatorname{mean}\frac{\|u-e\|_D}{\|u\|_D},\qquad
 \operatorname{median}\frac{c\|e\|_D^2}{\|d\|^2},\qquad
 \operatorname{median}_{\rm last\ four}\frac{c\langle u,u-e\rangle_D}{\|d\|^2}.
\]
We use all fits unless indicated and floor norm denominators at $10^{-15}$ before squaring where applicable.

\paragraph{Controls and development.}
We used both panels in Appendix~\ref{app:risk} for development, including the previously unscored narrow prefix. We explored tangent kernels, occupancy, trajectory summaries, horizons and regression specifications. We then fixed all features and coefficients before sampling new groups. The outcome remains S failure over rounds 11--138. Each network has separate logistic fits on its available development prefixes (264, 264 and 144 in table order). With $w^\top=0.01\,\mathbf{1}^\top D(I-0.99P)^{-1}$, the 14 baseline inputs are $c$, empirical mean reward, $w^\top r$, $\|w\|$, initial simulation value RMS, final Bellman residual RMS, peak relative parameter norm, peak and final $\|d\|$, peak value RMS, last-four medians of $\|u\|_D$, residual RMS and $\|d\|$, and mean RMS of source-centered $u$. We use empirical weights except for the initial uniform RMS. If the simulated parameter threshold is crossed, we summarize preceding fits and encode the four peak or final size measures by 1,000. With no surviving fit we assign 1,000 to all path features. We log inputs floored at $10^{-8}$, including the last statistic, standardize on development data and clip at $\pm3$. We add six times the squared non-intercept coefficient norm to summed binomial negative log likelihood.

\paragraph{Fresh evaluation.}
We drew 160 new groups with three laws and four futures per prefix as before. We sealed and reproduced all forecasts before drawing futures. One narrow prefix failed during warmup. We used 10,000 paired group bootstrap draws. The primary ReLU 64 comparison required AUROC at least $0.75$ and positive lower 95\% bounds for both AUROC gain and Brier reduction versus baseline, with at least 152 complete groups and 100 cases per class. We also tested AUROC gain over shifting $u$ cyclically by seven states only inside $e$ (positive lower bound). Transfer tests are secondary.
\begin{center}
\small
\begin{tabular}{@{}lrrrrr@{}}
\toprule
Network & Failures & Base & Augmented & AUROC gain [95\% CI] & Brier reduction [95\% CI]\\
\midrule
ReLU 64 & 979/1920 & 0.789 & 0.811 & $0.0221\ [0.0055,0.0388]$ & $0.0106\ [0.0027,0.0183]$\\
Softplus 64 & 900/1920 & 0.778 & 0.798 & $0.0205\ [0.0019,0.0393]$ & $0.0095\ [0.0023,0.0166]$\\
ReLU 32 & 1404/1916 & 0.817 & 0.823 & $0.0058\ [-0.0053,0.0161]$ & $0.0070\ [0.0027,0.0114]$\\
\bottomrule
\end{tabular}
\end{center}

Both width-64 networks passed. Their gains over shifted targets were $0.0285\ [0.0107,0.0461]$ and $0.0255\ [0.0092,0.0423]$. The four features alone scored $0.774,0.771,0.786$ in table order. For ReLU 64 the gain was $0.025$ excluding failures within 16 rounds, $0.024$ on the hub and $0.054$ on the hub with a cycle, but $-0.010$ on sparse transitions. We also measured $c\|u\|_D^2/\|d\|^2$ and the sine of the $D$-angle between $u$ and the new value vector, taking the full and last-four medians of each. Adding these controls to both models reduced the ReLU 64 gain to $0.0126\ [-0.0018,0.0267]$. ReLU 64 took 1.16 ms at baseline and 1.18 ms with target motion (single-thread medians on 48 development prefixes, six repeats, excluding setup). A 32-fit baseline took 2.25 ms and scored higher ($0.832$).

\clearpage
\subsection{Order and target feedback during online control}\label{app:mjc}
We tested whether the order contrast and the forecasts in Appendix~\ref{app:cheap} carry over to a changing replay buffer. We reversed the two gradient steps of a critic. The shared-Adam experiment in Appendix~\ref{app:control} instead reverses two policy updates and measures returns.

\paragraph{Online protocol.}
In each Gymnasium v5 task we collected 256 transitions under uniform random actions. We standardized states with the initial means and standard deviations (floor $0.05$), clipping at $\pm5$. Each round added one transition to the rolling buffer of size 256. We sampled 128 entries with replacement and held
$y_i=r_i+\gamma_i Q(s'_i,\pi(s'_i))$ fixed for both gradient steps on half the mean squared error. Here $\gamma_i=0$ on termination and $0.99$ otherwise. The critic had two width-64 ReLU layers. We set $c=0.5/L_0$ using the largest algebraic eigenvalue of the initial frozen-label loss Hessian on the full buffer. Every second round, a tanh policy with affine preactivations ascended mean critic value on the batch with step size $0.003$ and gradient norm clipped to one. We added Gaussian exploration noise with standard deviation $0.2$ before clipping actions to $[-1,1]$.

After ten small-first fits, each seed branched into S ($0.05c,0.95c$) and L (reverse) with matched randomness. Their policies and data could then differ. We stopped at the first nonfinite diagnostic, critic norm above 100 times its initial norm, or critic RMS on the original state-action pairs above $10^4\max(1,\mathrm{mean}\,|r|)$ using warmup rewards. An 18-run S pilot had no events by round 138 and eight by round 512. We chose 512 before the new runs. No seed failed in the shared prefix. By round 138, only Hopper had events (26 S, zero L).

\begin{center}
\small
\begin{tabular}{lrrcrrrcc}
\toprule
&\multicolumn{3}{c}{Separate online branches}&\multicolumn{3}{c}{Shared online stream}&\multicolumn{2}{c}{S forecast AUROC}\\
Task & S & L & Risk gap (pp) & B & F & R & Base & Augmented\\
\midrule
Hopper & 115 & 0 & $71.9\ [65.0,78.8]$ & 0 & 104 & 24 & .657 & .658\\
Walker2d & 70 & 1 & $43.1\ [35.6,51.3]$ & 1 & 95 & 36 & .620 & .592\\
HalfCheetah & 11 & 0 & $6.9\ [3.1,11.3]$ & 0 & 10 & 3 & .673 & .728\\
\bottomrule
\end{tabular}
\end{center}

Each count is out of 160 seeds per task. We used 10,000 paired seed resamples for 95\% percentile intervals. The S minus L contrast survived Holm correction across tasks (exact two-sided McNemar, all adjusted $p<0.001$). Holding both the replay bank and policy fixed after round ten gave only 18, 0 and 0 small-first events and no large-first events.

\paragraph{Holding the data stream common.}
After seeing these results, we fixed a follow-up on 160 fresh seeds per task. A large-first driver B supplied its evolving policy and batches to two small-first critics. F rebuilt targets with its own critic. R took B's labels. Thus F and R had identical parameters after the first fit following the split. Their targets could differ from the next fit onward. We counted events through the earlier of driver failure and round 512. One Walker2d driver stopped early, leaving one F outcome unresolved at 512. Across six paired contrasts, F exceeded B on all tasks (Holm $p\leq0.004$). Replacing F's targets reduced risk by $50.0$ and $36.9$ percentage points on Hopper and Walker2d (adjusted $p<10^{-9}$). The $4.4$-point drop on HalfCheetah was inconclusive ($p=0.065$). On Hopper, R avoided 84 of F's failures and introduced four. On Walker2d the counts were 70 and 11. R still failed on 63 seeds across tasks. These comparisons isolate a target effect conditional on the driver's stream. They do not identify how much of the risk difference between independent policies it explains.

\paragraph{Forecasting from round ten.}
We simulated 16 full-buffer S fits with the policy fixed, using $u_i=\Delta Q(s_i,a_i)$ and $e_i=\gamma_i\Delta Q(s'_i,\pi(s'_i))$ in Appendix~\ref{app:cheap}. We replaced the two occupancy features with mean absolute reward and termination frequency and used inverse hyperbolic sine for mean reward. Using 96 separate development seeds per task, we fitted the same penalized regressions and sealed predictions before either test continuation. Mean within-task AUROC rose from $0.650$ to $0.660$ ($\Delta=0.010\ [-0.013,0.034]$). Brier score rose by $0.0007$. The original four-feature ReLU score averaged $0.462$ without refitting. Both tests missed our $0.75$ criterion. We also required at least 15 S events and 15 survivors per task, and positive lower bounds on both AUROC gain and Brier reduction for the augmented model. HalfCheetah had only 11 events. These short runs establish neither a transferable warning rule nor a return advantage.

%% file: t277_boundary.tex
\section{A finite-step boundary under a matched Gaussian target}
\label{app:t277-boundary}

Consider a scalar Gaussian actor $f_\theta(z)=\theta z$ at one fixed
context, with independent standard-normal latent $z$ and frequency
$\omega$. The quadratic Drift step gives $u=a\theta$, where
$a=1-\epsilon\kappa$, $\kappa=6/5$, and $0<\epsilon\leq 1/3$.
Hold the Gaussian noise multiplier $\exp(-\omega^2/2)$ fixed.
Refresh the stopped Spread target at $u$ and take one ordinary
population gradient step of size $\epsilon$. For
$C(u)=(1+2u^2)^{-1/2}-(2+2u^2)^{-1/2}$, the map is
\begin{equation}
 \begin{aligned}
 \Phi(\theta)&=a\theta[1+\epsilon h(a^2\theta^2)],\\
 h(s)&=2[(1+2s)^{-3/2}-(2+2s)^{-3/2}].
 \end{aligned}
\end{equation}
Here $\epsilon$ controls both parameter steps in this example.
The target noise and frequency law stay fixed along this scan.

\paragraph{Matched exact fitting.}
Luo et al.\ \citep[Appendix~B.2, Proposition~B.1 and Eq.~(35)]{luo2026drift}
give the exact Sequential distribution update.
In their formulation, choose $\eta=1/10$, $\lambda=5$, and
critic curvature $\kappa=6/5$. A Drift regression step of size one
fits the linear target exactly, giving multiplier $a=22/25$. The
noise variance $2\lambda\eta$ is one.
At the matched point $\epsilon=1/10$, a common incoming actor
therefore gives the same post-Drift law and Spread target in both
updates. Exact fitting gives
$v_{n+1}=a^2v_n+1$ with fixed variance $625/141$. The one-gradient map
satisfies $|\Phi(\theta)|\leq(1243/1250)|\theta|$, so its variance
tends to zero. The source treats $\eta$ and the optimizer
learning rates as separate parameters.

\paragraph{Threshold and critical rate.}
Along the shared-step scan, let $h_0=h(0)=2-1/\sqrt{2}$ and
$\epsilon_*=\kappa^{-1}-h_0^{-1}\approx 0.0598743$.
Below $\epsilon_*$, each nonzero initialization tends to the
nonzero fixed point of the same sign. Above $\epsilon_*$
within the stated range, all initializations converge geometrically
to zero. Indeed, $h$ strictly decreases to zero. For
$g_b(u)=(b+2u^2)^{-1/2}$, $|g_b''(u)|\leq 2b^{-3/2}$.
Thus $C=g_1-g_2$ gives $\Phi'>0$ on the stated step interval.
The ratio $\Phi(\theta)/\theta$ strictly decreases with
$|\theta|$ from $a(1+\epsilon h_0)$ to $a<1$.
A positive fixed point, when present, bounds each monotone orbit
from the appropriate side.

At equality, $x_n=|\theta_n|$ decreases to zero from every nonzero
initialization. For $b=-\epsilon_*a^3h'(0)>0$ evaluated at
equality, $x_{n+1}=x_n-bx_n^3+O(x_n^5)$. Consequently
$x_{n+1}^{-2}-x_n^{-2}\to 2b$ and $n x_n^2\to(2b)^{-1}$.
These results concern a fixed one-dimensional population model.

%% file: t277_matched_heat_proof.tex
\section{Proofs for the common heat target}
\label{app:matched-heat}

\paragraph{Visited gradient.}
For a test matrix $V$, let $\phi_V(\omega)=\exp(-\omega^\top VV^\top\omega/2)$. Freeze $\phi_U(\omega)\exp(-\|\omega\|^2/2)$ and differentiate the squared CF loss at $V=U$. The differential in direction $H$ is
\begin{align*}
-2\,\mathbb E_\omega\big[&
(1-e^{-\|\omega\|^2/2}) e^{-\omega^\top C\omega}
\,\omega^\top H U^\top\omega\big].
\end{align*}
The Gaussian integrals of $\omega\omega^\top$ give $D_jR_j$ in (1) in the main paper, so the gradient is $-2L(C)U$. Gaussian moments justify the derivative under the expectation. The same expectation shows $L(C)\succ0$ for $C\succeq0$. The rank assumption permits exact realization of $C+I$. Diagonalizing $A$ gives the exact fixed point and convergence, since the difference from it after $n$ rounds is $A^n(\Sigma_0-\Sigma_*)A^n$.

\paragraph{Shared-scalar matching.}
At $C_*$ each diagonal entry of (2) in the main paper is $s_i a_i^2(1+t\ell_i)^2$. Positivity of the factor gives the condition $t=\tau_i$ for all $i$. Put $c=D_2(C_*)/D_1(C_*)\in(0,1)$. Direct substitution gives
\[
\tau_i^{-1}=D_1(C_*)h_c(a_i),\qquad
\]
\[
h_c(x)=x(1+x)\left(\frac{1}{1+x^2}-\frac c2\right).
\]
For this fixed $c$,
\[
h'_c(x)=\frac{1+2x}{2}\left[
\frac{2(1+2x-x^2)}{(1+2x)(1+x^2)^2}-c\right].
\]
The ratio in brackets before subtraction equals $2[1-x^2/(1+2x)]/(1+x^2)^2$ and is strictly decreasing on $(0,1)$. Thus a horizontal level has at most two preimages. On $(0,1/2]$ the ratio is at least $28/25$, so $h_c$ is strictly increasing there.

\paragraph{Exclusion under feedback.}
For $0<e<1$, put $\alpha=1-e$ and $\beta=1+e$ and use the band $\alpha^2C_*\preceq C\preceq\beta^2C_*$. Congruence by $A^{-1}$ gives exactly the corresponding actor covariance band. Write $Y=C-C_*$, $s_{\max}=\max_i s_i$, and $k=2e+e^2$. Along the segment from $C_*$ to $C$ the differential is
\[
d(D_jR_j)[Y]=-D_j\big[
\operatorname{tr}(R_jY)R_j+2R_jYR_j\big].
\]
Here $-kC_*\preceq Y\preceq kC_*$, $\|R_j\|\le j^{-1}$ and $D_j\le j^{-d/2}$. Hence
\[
\|L(C)-L(C_*)\|\le\delta
=k(\operatorname{tr}C_*+2s_{\max})(1+2^{-d/2-2}).
\]
Let $Q=I+tL(C)$ and $\rho_i=\sqrt{s_{\max}/s_i}$. The band bounds $\|C^{1/2}Qe_i\|$ between $\alpha\|C_*^{1/2}Qe_i\|$ and $\beta\|C_*^{1/2}Qe_i\|$, where $e_i$ is a coordinate vector. The $i$th component lower bounds the latter norm. The triangle inequality upper bounds it. Dividing by $\sqrt{s_i}$ and multiplying by $a_i$ shows that a second point in the band requires
\[
\frac{\alpha/(a_i\beta)-1}{\ell_i+\rho_i\delta}
\le t\le
\frac{\beta/(a_i\alpha)-1}{\ell_i-\delta}.
\]
Take $e$ small enough for all denominators to be positive. Both bounds tend to $\tau_i$ as $e$ tends to zero, so two distinct $\tau_i$ force disjoint intervals for one fixed positive $e$, uniformly over $t\ge0$. Thus any $N$ successive points include at least $\lfloor N/2\rfloor$ outside the band.

\paragraph{Two-dimensional exception.}
For $(a_1,a_2)=(1/2,b)$, $c=\sqrt{5(1+b^2)}/4$. Evaluating $h_c(1/2)-h_c(b)$ at $b=87210/10^5$ and $87211/10^5$ gives opposite signs, using rational square-root enclosures on a $10^{-12}$ grid. At a root let $\theta=tD_1(C_*)$. Write $r_i=(1+2s_i)^{-1}$, $q_i=(2+2s_i)^{-1}$ and $M_{ij}=r_ir_j-cq_iq_j$. The diagonal covariance block and the off-diagonal multiplier at the target are
\begin{align*}
J_{ij}&=\delta_{ij}-2\theta a_i s_i M_{ij}(1+2\delta_{ij}),\\
\lambda_{12}&=1-2\theta(a_1s_2+a_2s_1)M_{12}.
\end{align*}
They follow from $A[I+tL(C_*)]=I$ and the differential of $D_jR_j$ above. Substitution of the root interval and $\theta=(a_1^{-1}-1)/(r_1-cq_1)$ bounds the absolute row sums of $S^{-1}JS$, $S=\operatorname{diag}(1,4)$, by $0.41$ and $0.81$, and $|\lambda_{12}|$ by $0.44$. Smoothness in a neighborhood of the positive definite target gives a strict local contraction in these scaled coordinates.

\paragraph{Isotropic stability and dimension.}
Set $p=d/2+1$, $s_*=a^2/(1-a^2)$ and
\begin{align*}
\ell(s)&=(1+2s)^{-p}-(2+2s)^{-p},\\
b(s)&=a[1+t\ell(s)],\quad t=(a^{-1}-1)/\ell(s_*),\\
M(s)&=(1+2s)^{-p-1}-(2+2s)^{-p-1}.
\end{align*}
Then $F(u)=u b(u^2)$ gives the scale map at $C=u^2I$. At any isotropic point the differential on symmetric matrices is
\[
D\mathcal T_{t,sI}[Y]
=b(s)^2Y-2ab(s)stM(s)[(\operatorname{tr}Y)I+2Y].
\]
With $z=(1+a^2)/2$ and $g_0=2a^2(1-a)/(1+a^2)$, its two multipliers at the target are $1-(d+2)\kappa$ and $1-2\kappa$, where
\[
\kappa=g_0\frac{1-z^{p+1}}{1-z^p}.
\]
The invariant subspaces are $\mathbb RI$ and the traceless symmetric matrices. The first multiplier is also $F'(\sqrt{s_*})$. Both absolute values are strictly less than one when $0<(d+2)\kappa<2$.

For fixed $a$, $(d+2)\kappa/(2g_0)$ equals $p+(1-z)q(hp)/h$ with $h=-\log z$ and $q(y)=y/(e^y-1)$. Since $q'(y)>-1$ for $y>0$, this is strictly increasing in $p$. At $d=6$, the strict upper bound $(d+2)\kappa<2$ is equivalent to
\[
zS_4-4a^2(1-a)(S_4+z^4)>0,\quad
S_4=1+z+z^2+z^3.
\]
On $[0,1/2]$ and $[1/2,1]$ the degree-11 Bernstein coefficient minima are $1689/8192$ and $21627/225280$. These can be reproduced by mapping each interval to $x\in[0,1]$ and replacing a power polynomial $\sum_j c_j x^j$ with coefficients $\sum_{j\le i}c_j\binom{i}{j}/\binom{11}{j}$ for $0\le i\le11$. Positivity and monotonicity in $d$ give the result for $d\le6$. At $d=7,a=3/5$, the reverse inequality reduces to $(17/25)^{9/2}>25/187$. Squaring leaves the positive difference $1762713662207968/133396148681640625$. Monotonicity extends this instability example to larger dimensions.

\paragraph{Cycle and interval certificate.}
In the unstable example $F(u)/u$ is positive and strictly decreasing for $u>0$ with its sole crossing of one at $u_*=\sqrt{s_*}$. Also $F'(0)>1$ and $F'(u_*)<-1$. Thus $F(F(u))-u$ is positive just above zero and negative just below $u_*$. An interior root gives a strictly positive two-cycle.

For $d=7$ and $a=3/5$, the following enclosures certify one such root and its full covariance stability. The two-step multipliers multiply the corresponding eigenvalues of $D\mathcal T$ at the two phases.
\begin{center}
\small\begin{tabular}{@{}ll@{}}
Quantity & Enclosure or bound\\
\hline
$F^2(0.69919)-0.69919$ & $[9.10782,9.10783]10^{-7}$\\
$F^2(0.69920)-0.69920$ & $[-5.26468,-5.26467]10^{-7}$\\
$F([0.69919,0.69920])$ & $(0.81418,0.81423)$\\
Two-step trace multiplier & $|\lambda|<0.86$\\
Two-step traceless multiplier & $|\lambda|<0.32$\\
$(u^2+F(u)^2)/(2s_*)$ at root & $(1.023,1.025)$\\
\end{tabular}
\end{center}
The interval operations use rational endpoints and integer square-root enclosures for the half-integer powers. The last row follows even with the displayed phase intervals and $s_*=9/16$. The Frobenius-orthogonal splitting into trace and traceless modes makes the two-step derivative norm strictly less than one. This gives contraction in a neighborhood of each phase, and hence local attraction in the full covariance space.

\paragraph{Direction of the average bias.}
Let $g(s)=\log b(s)$. The representation
\[
\ell(s)=p\int_1^2(j+2s)^{-p-1}\,dj
\]
makes $\ell$ a positive Laplace transform. Cauchy--Schwarz gives $\ell\ell''-(\ell')^2\ge0$. Since $t>0$, $\ell'<0$ and $\ell''>0$, it follows that $g'<0$ and $g''>0$. On any positive isotropic cycle, the sum of $g(u_k^2)=\log(u_{k+1}/u_k)$ is zero. Strict Jensen for a nonconstant cycle gives $g(\overline{u^2})<0=g(s_*)$, so $\overline{u^2}>s_*$. The relative bias is the same for $C$ and $\Sigma$.

For the example in Chen and Bruna \citep[Theorem~2]{chen2023two}, write $F_{\rm cb}(x)=x(1+K-\eta x^2)$, $\eta=K/\mu$. The ratio $r=v/u>1$ of the positive phases satisfies $r+r^{-1}=1+K$, since $\eta u^2=1+K-r$ and $\eta v^2=1+K-r^{-1}$. Thus $(u^2+v^2)/(2\mu)=(1+K)/(2K)=21/22$ at $K=11/10$. The product of the two scalar derivatives is $9-2(1+K)^2=9/50$. The log multiplier $\log(1+K-\eta s)$ is strictly concave and decreasing between the squared phases, so the same telescoping argument with Jensen gives the downward bias.

%% file: t277_bandwidth_control_proof.tex
\section{Direction weights and frequency scale}
\label{app:bandwidth-control}

\paragraph{Certificate guide.}
\textbf{Step counts.} The $10^{-13}$ diagonal box at cap $45$ gives exact minima for one, two and three distinct high values. At cap $35$ the full-domain four-step exclusion covers the $10^{-7}$ box with at least three distinct high values. \hyperlink{q1-steps}{Five-step feasibility is open.}
\textbf{Errors and rounding.} The two-step bounds cover the full budget range $[35,45]$. The three-step $[6P,6.51P]$ error applies within its certified step box. The binary64 example rounds the exact endpoints once. See \hyperlink{q1-two-error}{two-step error} and \hyperlink{q1-rounding}{rounded endpoints}.
\textbf{Stability.} The 28-direction certificates concern fixed schedules at the unsplit nominal point. The two-step trace crossing and exact-fit control appear under \hyperlink{q1-stability}{across-round target response} and \hyperlink{q1-exact}{exact fitting}. For the derivation of Fig.~\ref{fig:nominal-stability}(a,b), see Sec.~\ref{app:fig2a-derivation}.

\paragraph{Computational verification.}
The archived covers close $856{,}912$ cells for at most three steps
at cap $45$ and $257{,}360{,}723$ leaves for at most four steps at
cap $35$, both over the $10^{-7}$ diagonal box.

\paragraph{Six-dimensional direction-weighted control.}
At unit heat and frequency variance, let $A$ have spectrum
$(1/10,1/10,1/5,1/5,3/10,3/10)$. Work in its eigenbasis and
set $s_i=a_i^2/(1-a_i^2)$, $r_i=(1+2s_i)^{-1}$,
$q_i=(2+2s_i)^{-1}$, and $c=D_2(C_*)/D_1(C_*)$. The known-target
weights $\tau_i=(a_i^{-1}-1)/L(C_*)_{ii}$ give $P(C_*)=I$ for
$P(C)=A[I+TL(C)]$, $T=\operatorname{diag}(\tau_i)$. The derivative
of $PCP^\top$ at $C_*$ in direction $Y$ is
\[
Y+AT\,dL[Y]\,C_*+C_*\,dL[Y]\,TA.
\]
Apply the differential of $D_jR_j$ in Appendix~\ref{app:matched-heat}.
Put $u_i=(1-a_i)/(r_i-cq_i)$, $M_{ij}=r_ir_j-cq_iq_j$,
$W=\operatorname{diag}(2u_i s_i)$, and
$H=M+2\operatorname{diag}(M_{ii})$. The diagonal block is
$I-WH$ and the $(i,j)$ off-diagonal multiplier is
$1-2M_{ij}(u_i s_j+u_j s_i)$.

The diagonal block is similar to $I-W^{1/2}HW^{1/2}$. Writing
$w_i=W_{ii}$, the Rayleigh bounds on $W^{1/2}HW^{1/2}$ are
\begin{align*}
\lambda_{\min}&\ge 2\min_i w_iM_{ii}-c\sum_i w_iq_i^2,\\
\lambda_{\max}&\le \sum_i w_ir_i^2+2\max_i w_iM_{ii}.
\end{align*}
They follow by dropping one rank-one term of the appropriate sign
and bounding the other by its norm. Each of the three eigenvalues of
$A$ occurs twice, so
$c=\prod_{a\in\{1/10,1/5,3/10\}}\bigl((1+a^2)/2\bigr)
=143117/1000000$ is rational.
Direct substitution puts the first bound above $19/1000$ and the
second below $663/1000$. The off-diagonal multipliers lie in
$(759/1000,963/1000)$. The full derivative has norm below $0.981$
in the Euclidean norm with diagonal coordinates scaled by
$W^{-1/2}$. Smoothness and $C_*\succ0$ give local attraction in
the full symmetric covariance space.

\paragraph{Frequency normalization and isotropic stability.}
For frequency variance $q>0$ and heat covariance $hI$, set
$m=hq$, $\widetilde U=\sqrt q\,U$, and $\widetilde C=qC$.
Changing variables $\omega=\sqrt q\,z$ in the Gaussian integral
gives the gradient $-2q L_m(\widetilde C)U$ in original factor
coordinates, where $L_m=D_1R_1-D_{1+m}R_{1+m}$. With
$t_{\rm n}=2q\gamma$ for original parameter learning rate $\gamma$,
the two post-Drift covariance maps are
\begin{align*}
\widetilde C_{\rm exact}^+&=A(\widetilde C+mI)A,\\
\widetilde C_{\rm step}^+&=
A(I+t_{\rm n}L_m)\widetilde C(I+t_{\rm n}L_m)A.
\end{align*}
The exact target has entries $ma_i^2/(1-a_i^2)$. In the isotropic
case $A=aI$, write $s=ma^2/(1-a^2)$, $p=d/2+1$, $U_0=1+2s$,
and $V_0=U_0+m$. Match
$t_{\rm n}=(a^{-1}-1)/(U_0^{-p}-V_0^{-p})$.
The derivative is $Y\mapsto Y-\kappa[(\operatorname{tr}Y)I+2Y]$,
where
\[
\kappa=2(1-a)s\,
\frac{U_0^{-p-1}-V_0^{-p-1}}{U_0^{-p}-V_0^{-p}}.
\]
Writing both differences as integrals from $U_0$ to $V_0$
bounds the ratio strictly by $(p+1)/(pU_0)$. At $m=1/d$,
\[
0<(d+2)\kappa<
\frac{2(d+4)a^2(1-a)}{d(1-a^2)+2a^2}<2.
\label{eq:default-trace-bound}
\]
For the final inequality, the denominator minus
$(d+4)a^2(1-a)$ equals
$1-4a^2+5a^3+(d-1)(1-a)(1+a-a^2)$.
The cubic attains its minimum on $[0,1]$ at $a=8/15$,
with value $419/675$. Thus both the trace multiplier
$1-(d+2)\kappa$ and, when present, the traceless multiplier
$1-2\kappa$ have modulus less than one. Orthogonality of
the two subspaces and smoothness give local attraction.

\paragraph{Default-frequency anisotropic mismatch.}
At the exact target write $c=D_{1+m}/D_1$ and define
$P_x=1+(2m-1)x^2$, $Q_x=1+m+(m-1)x^2$. The reciprocal
matching step for direction $i$, divided by $D_1$, is
\[
\frac{\tau_i^{-1}}{D_1}=
\left.\left[
\frac{m x(1+x)(1-x^2)}{P_xQ_x}
+\frac{(1-c)x(1+x)}{Q_x}\right]\right|_{x=a_i}.
\label{eq:reciprocal-heat-match}
\]
For $m=1/d$ and $d\ge2$, $P_x,Q_x$ are positive and
nonincreasing on $(0,3/5]$. The derivative of the first numerator
without $m$ is $1+2x-3x^2-4x^3\ge 32/125$. Both summands
strictly increase on that interval, giving the claimed obstruction.
If adjacent pairs could approach the target, the positive lower
bounds $\widetilde C\succeq bI$ and $L_m\succeq\ell I$ near the
target would give
$\widetilde C^+\succeq b(1+t_{\rm n}\ell)^2 A^2$.
The steps would be bounded and a limit step would preserve the
target, contradicting the mismatch.

\paragraph{Complete two-value matching branches.}
For $d\ge2$ and $0<m\le2$, write $g_P(x)=x(1+x)/P_x$ and
$g_Q(x)=x(1+x)/Q_x$. The response in Eq.~\eqref{eq:reciprocal-heat-match} is
$g_P(x)-cg_Q(x)$. Both derivatives are positive on $(0,1)$.
With $w=x^2/(1+2x)$ their derivative ratio is
\[
 R(x)=\left(\frac{Q_x}{P_x}\right)^2
       \frac{1+(1-2m)w}{1+m+(1-m)w}.
\]
The first factor strictly decreases since $(Q_x/P_x)'=-4m^2x/P_x^2$.
The second is positive on $(0,1)$ and decreases with $w$, with
derivative numerator $-2m^2$. Thus $R$ strictly decreases from
$1+m$ to $(2-m)/(2+m)$. The derivative of $g_P-cg_Q$ has the sign
of $R-c$, so a shared step can match at most two distinct values.

Fix the multiplicity $j\in\{1,\dots,d-1\}$ of the smaller value $x$.
For $x<y$, matching means
\begin{align*}
 K(x,y)&=c(x,y),\\
 K(x,y)&=\frac{g_P(y)-g_P(x)}{g_Q(y)-g_Q(x)},\\
 c(x,y)&=\left(\frac{P_x}{Q_x}\right)^{j/2}
   \left(\frac{P_y}{Q_y}\right)^{(d-j)/2}.
\end{align*}
The positive $g_Q'$-weighted mean $K$ of $R$ on $[x,y]$ strictly
decreases in both endpoints, and $c$ increases. Extend $K(x,x)=R(x)$.
Then $K(x,x)-c(x,x)$ strictly decreases through zero at some $x_*$.
At $(0,1)$ the difference is $1-(1+m)^{-j/2}>0$, and
at $(x_*,1)$ it is negative. Hence there is a unique $x_-<x_*$
with $K(x_-,1)=c(x_-,1)$. An admissible $y>x$ exists exactly for
$x\in(x_-,x_*)$. It is unique and strictly decreases from $1$ to
$x_*$ along this interval. The endpoint limits follow by continuity
and uniqueness on the closed interval.
For example, with $d=2$, $m=1/2$, and $x=4/5$, exact rational
comparison of $K^2$ with $c^2$ brackets $y$ in $(0.81117,0.81118)$.

\paragraph{Local stability along the two-value branch.}
Assume $0<m\le2$. Write $C_*=\widetilde C_*$ and $t=t_{\rm n}$
in this paragraph. Use the groups $i\in\{x,y\}$ of sizes $n_x=j$,
$n_y=n=d-j$, and write $a_x=x,a_y=y$ and $s_i=ma_i^2/(1-a_i^2)$.
At a matched target let
$r_i=(1+2s_i)^{-1}$, $q_i=(1+m+2s_i)^{-1}$, $k=tD_1$, and
$M_{i\ell}=r_ir_\ell-cq_iq_\ell$ with $c=D_{1+m}/D_1$. Here
$k(r_i-cq_i)=a_i^{-1}-1$. The covariance derivative is
$Y+tA(dL_m[Y])C_*+tC_*(dL_m[Y])A$.

For cross-group perturbations the determinant differentials vanish.
The divided difference of the response then gives multiplier
$1+(xs_y+ys_x)(x^{-1}-y^{-1})/(s_x-s_y)=xy$.
The within-group traceless multiplier is $1-4ka_i s_iM_{ii}$.
Since $0<M_{ii}/(r_i-cq_i)<2r_i$, its positive decrement is
less than $8m a_i^2(1-a_i)/(1-a_i^2+2ma_i^2)$.
This upper bound is below $2$ because $2ma_i^2(1-2a_i)<1-a_i^2$.
For $a_i\ge1/2$ the left-hand side is nonpositive. Otherwise it is at most $4/27$ and the right-hand side exceeds $3/4$.

For the two group traces, the derivative entries are
$\delta_{i\ell}-2ka_i s_i(n_\ell+2\delta_{i\ell})M_{i\ell}$.
Conjugating by $\operatorname{diag}(\sqrt{a_i s_i/n_i})$
gives $I-S$. The decrement $S$ is a positive diagonal
congruence of the symmetric matrix with diagonal
$(n_i+2)M_{ii}$ and off-diagonal $\sqrt{jn}M_{xy}$, multiplied by
$2k$. Put $p_i=q_i/r_i$. After removing the positive factors
$r_i$ in this matrix, the determinant equals
\begin{align*}
 &2(d+2)(1-cp_x^2)(1-cp_y^2)\\
 &\hspace{4em}{}-jnc(p_x-p_y)^2 .
\end{align*}
With $X=-\log p_x$, $Y=-\log p_y$, $\delta=X-Y>0$ and
$B=(jX+nY)/2$, the ratio of $c(p_x-p_y)^2$ to
$(1-cp_x^2)(1-cp_y^2)$ is
\[
\frac{\sinh^2(\delta/2)}
{\sinh((B+2X)/2)\sinh((B+2Y)/2)} .
\]
Use $B\ge j\delta/2$ and $X\ge\delta$ to bound the denominator below by
$\sinh((j+4)\delta/4)\sinh(j\delta/4)$.
The function $f(u)=\log(\sinh u/u)$ is increasing and convex on
$u>0$, since $f'(u)=\coth u-1/u>0$ and
$f''(u)=u^{-2}-\operatorname{csch}^2u>0$.
The mean of the two arguments in this lower bound exceeds $\delta/2$.
Jensen's inequality therefore bounds the ratio by $4/[j(j+4)]$.
Multiplication by $jn$ gives less than $2(d+2)$, so $S\succ0$.
All non-trace multipliers have modulus below one.
Hence $\lambda_{\max}(S)<2$ gives local attraction and
$\lambda_{\max}(S)>2$ gives Lyapunov instability.
At equality the trace multiplier $-1$ requires a nonlinear analysis.
For $0<m\le1/d$, we also have
\[
\operatorname{tr}S<
\sum_{i\in\{x,y\}}(n_i+2)
\frac{4a_i^2(1-a_i)}{d(1-a_i^2)+2a_i^2}<2 .
\]
Indeed, subtracting $2(d+4)a^2(1-a)$ from the denominator gives
$(d-2)(1-a)^2(1+2a)+2-12a^2(1-a)>0$. The two trace
multipliers lie in $(-1,1)$. The three invariant subspaces span
the symmetric matrices, and the trace block is similar to a
symmetric matrix. Smoothness gives local attraction in an induced
norm. As $y\uparrow1$, $x\to x_->0$, $s_y\to\infty$, and
$k=(x^{-1}-1)/(r_x-cq_x)$ stays finite. The large-group
diagonal entry of $S$ is $O(s_y^{-1})$, and its off-diagonal
entry is $O(s_y^{-1/2})$. One trace multiplier tends to one,
so there is no uniform local linear rate along the branch.

\input{t277_wide_frequency_proof.tex}

\paragraph{Seven-dimensional default-frequency certificate.}
For $(3/10,3/5,\ldots,3/5)$ put
$\theta=t_{\rm n}D_1(\widetilde C_*)$ and
$c^2=(655/746)(65/73)^6$. The relative standard deviation
multipliers at $\widetilde C_*$ are
\begin{align*}
X(\theta)&=\tfrac{3}{10}
[1+\theta(637/655-c\,637/746)],\\
Y(\theta)&=\tfrac{3}{5}
[1+\theta(56/65-c\,56/73)].
\end{align*}
They are positive and increasing for $\theta\ge0$. The step for
$Y=1$ is smaller than the step for $X=1$. Between these steps,
$1-X^2$ decreases and $Y^2-1$ increases. The unique minimax
step satisfies $X^2+Y^2=2$ in the interval. Steps outside
the interval have larger maximum error.

To reproduce the bound, enclose $c$ between $661489151081/10^{12}$
and $661489151082/10^{12}$ by squaring the endpoints. For
$\theta_\pm=(3034935036\pm1)/10^9$, evaluate $X^2+Y^2-2$
at $(\theta_-,c_-)$ and $(\theta_+,c_+)$ to obtain negative
and positive signs. The slopes are positive and decrease in $c$.
Consequently $Y(\theta_-,c_+)^2-1$ and
$Y(\theta_+,c_-)^2-1$ bound the optimum from below and above.
These rational bounds are strictly inside $(0.54950,0.54951)$.

\paragraph{Two steps with one frozen heat target.}
In the normalized coordinates of the preceding example, write
$X_*=\operatorname{diag}(s_1,s_2,\ldots,s_2)$ for the post-Drift
covariance, where $(s_1,s_2)=(9/637,9/112)$ and $m=1/7$.
Set $H_*=X_*+mI$ and define $E(R)=\det(R)^{-1/2}R^{-1}$.
For a current covariance $C$ and a fixed target covariance $H$, one inner step is
\[
 \Psi_t(C,H)=KCK,\quad
\]
\[
 K=I+t\{E(I+2C)-E(I+C+H)\}.
\]
Let $\ell_i(C)$ be the $i$th group diagonal entry of the difference
in braces at $H=H_*$. After a first step $t$, the group covariances
are $c_i(t)=s_i[1+t\ell_i(X_*)]^2$. The second step matches
group $i$ if its factor multiplier equals $1+b_i(t)$, with
$b_i(t)=[a_i(1+t\ell_i(X_*))]^{-1}-1$.
Thus the compatibility residual is
\[
 b_1(t)\ell_2(C(t))-b_2(t)\ell_1(C(t)).
\]
At $t=3.3114253969$ and $3.3114253971$, outward rational
enclosures give residuals in $(2,3)10^{-12}$ and
$(-3,-2)10^{-12}$, respectively. The residual has negative derivative on
the bracket and the factors $1+t\ell_i(X_*)$ stay positive.
At the exact root $t_1$, both ratios
$t_2=b_i(t_1)/\ell_i(C(t_1))$ agree, with
$t_2\in(31.40159,31.40161)$. The resulting covariance is $H_*$.
One step is excluded by the preceding minimax bound.
These step sizes are chosen separately for this population example.

\paragraph{Fixed spectral roots.}
At $H_*$ the inner derivative is $I-tL$, where
$L[Y]=-(dE(R)[Y]H_*+H_*dE(R)[Y])$, $R=I+2H_*$.
The inverse trace rates (about $18.69$, $3.69$) cancel both local
trace modes \citep[Sec.~2]{golub1961chebyshev}. From $X_*$,
the two orders leave relative covariance errors of about
$(1.812,8.271)$ and $(-.506,-.305)$, larger step first.
The reverse order improves on the best single step.

\paragraph{Equal-budget local spectral minimax.}
At $H_*$ and the exact-fit total $B_*=t_1+t_2$, a split with $p=tu$
has mode factors $1-B_*\lambda+p\lambda^2$. The increasing fast-trace
factor meets the decreasing negated traceless factor, with the
other magnitudes smaller. The unique minimizing split up to order
is about $(4.02404,30.68899)$, with spectral radius $0.66804$
versus $0.76666$ for the exact-fit schedule. From $X_*$ the signed relative group
errors are about $(-.638,-.838)$ with the smaller step first
and $(6.050,21.126)$ in reverse order.

\paragraph{Cumulative step size and scheduling.}
Keep the same start and target and let $B=t+u$ be the cumulative
normalized step size. For $0<B\le B_1$, where the minimax single-step
size $B_1$ lies in $(4.8124,4.8126)$, each positive split incurs
relative covariance error more than $0.003tu$ above one step of size
$B$. A split with one zero step attains equality. At $B=8$, the split
$(1.824,6.176)$ has error below $46.51\%$, improving on the freely
tuned single-step error of about $54.95\%$. For two steps constrained
to a common step size, with the cumulative size free, the minimum
error lies in $(62.4\%,62.51\%)$. With separately chosen
nonnegative sizes, exact fitting requires a minimum cumulative size
in $(34.71301,34.71304)$.

For the first bound, $F_i(B)=a_i[1+B\ell_i(X_*)]$ is the
single-step factor relative to the target. The two group errors
balance at $F_1(B_1)^2+F_2(B_1)^2=2$. For $B\le B_1$ the first
group's deficit is the single-step worst error. Let
$f_1(t)=1+t\ell_1(X_*)$ and let $F_{1,2}(t,u)$ be the first group's
two-step factor. Then
$F_1(B)-F_{1,2}(t,u)=a_1u[\ell_1(X_*)-f_1(t)\ell_1(C(t))]$.
On $256$ closed cells covering $[0,4.813]$, outward rational bounds
give $\ell_1(C(t))>-.024$ and
$(f_1\ell_1(C(t)))'<-.02$. Both factors are positive, and the
difference of their squares, $F_1(B)^2-F_{1,2}(t,u)^2$, exceeds
$0.003tu$ when $t,u>0$. Direct interval evaluation
verifies the witness at $B=8$. The common-step bound uses $163$
closed cells on $[0,40]$, the second group's negative response
bound $t/c_2(t)^4$ on the tail, and the upper witness $t=9.5092$.
For the exact-fit minimum, check the residual for both possible signs
in each group, replacing $b_i(t)$ by $\pm[a_i(1+t\ell_i(X_*))]^{-1}-1$.
Outward bounds on $t\in[0,35]$ exclude solutions with $u\in[0,35-t]$
outside the positive-sign root in $(3.31,3.32)$, where the
residual is strictly decreasing. The exact schedule above lies below
$35$, so larger cumulative sizes cannot lower the minimum.

\paragraph{Threshold for a beneficial split.}
Let $E_1^*$ be the minimum single-step error. Under a cumulative
step-size cap $B$, two positive steps can attain error below $E_1^*$
if and only if $B>B_1$. The preceding equal-total bound excludes
$B\le B_1$. For $B>B_1$, take first step $t$ and second step $B_1$.
The relative factors are
\[
 G_i(t)=a_i[1+t\ell_i(X_*)][1+B_1\ell_i(C(t))].
\]
At $t=0$ the two errors balance. Outward intervals on $32$ closed
cells covering $[0,0.1]$, over the full bracket for $B_1$, give
$0<G_1<1<G_2$, $(G_1^2)'>0.03$, and $(G_2^2)'<-0.03$.
Each group error decreases by more than $0.03t$. Choosing
$0<t\le\min(0.1,B-B_1)$ proves the cap statement. The same
construction attains strict improvement over $E_1^*$ with total
exactly $B$ throughout $(B_1,B_1+0.1]$.

For the comparator that uses one step of size exactly $B$, a
positive split of the same total improves the error for every
$B>B_1$. In this range $F_2>F_1>0$ and $F_1^2+F_2^2>2$,
so the second group has strictly larger single-step error.
Write $d_2=(d/dt)\ell_2(C(t))|_{t=0}$.
The inequality $G_2'(0)<0$ and $\ell_2(X_*)>0$ imply
$\ell_2(X_*)^2+d_2<0$. For the split $(t,B-t)$, the second factor
has derivative $a_2 B[\ell_2(X_*)^2+d_2]$ at $t=0$.
The second group's error therefore decreases for small positive
$t$, and continuity keeps the first group's error below the
original maximum. Together with the equal-total lower bound,
this gives the same threshold for this comparator.

\paragraph{An improvement gap at exact totals.}
Against the fixed benchmark $E_1^*$, the set of exact cumulative
step sizes permitting strict improvement is disconnected.
At $B=80$ the split $(12.56,67.44)$ gives error below $.524$,
and at $B=90$ the split $(3.9372,86.0628)$ gives error below
$.479$. For every $B\in[82,84]$, every nonnegative split has
error above $.55$. The two witnesses have final factor signs
$(-,-)$ and $(+,-)$, respectively, under the ordinary unconstrained
gradient update.

For the exclusion, fix the first step $t$ and write the final
factors as $g_i+u d_i$, with
$g_i=a_i[1+t\ell_i(X_*)]$ and $d_i=g_i\ell_i(C(t))$.
Error at most $.55$ requires each factor to lie in
$[\sqrt{.45},\sqrt{1.55}]$ or its negative reflection. For
a first-step cell $[L,U]$, start with
$u\in[\max(0,82-U),84-L]$ and intersect the affine enclosures
with the required factor intervals. When a slope interval
excludes zero, the inverse affine constraint tightens the
same $u$ interval. All first steps in $[0,84]$ are excluded
by $29$, $44$, $26$, and $82$ closed cells for the sign pairs
$(+,+)$, $(+,-)$, $(-,+)$, and $(-,-)$, respectively.
Direct interval substitution verifies the two witnesses.

\hypertarget{q1-steps}{}\paragraph{Minimum steps after a spectral split.}
Let $X$ be diagonal with each eigenvalue within $\delta$ of its
nominal value in $X_*=\operatorname{diag}(9/637,9/112,\ldots,9/112)$.
Freeze $H=X+I/7$ during the round and use nonnegative shared steps
with sum at most $45$. If $\delta=10^{-13}$ and the six high axes
take exactly $k\in\{1,2,3\}$ distinct values, the minimum number of
effective steps for exact covariance fitting is $k+1$, for every
multiplicity pattern. For $k\in\{1,2\}$ this also holds at
$\delta=10^{-7}$ and cap $35$. For $k\ge3$ and $\delta=10^{-7}$, at least four steps
are necessary at cap $45$, and at least five at cap $35$.

For the lower bounds, fix the shared determinant weights along
each candidate trajectory. All high axes then evaluate the same
scalar residual $r(z)$ with initial value $z$ and target $z+1/7$.
For at most two steps at cap $45$, exact terminal values on the
low and one high axis restrict all four terminal sign cases.
Rational interval tests close $99$ sign-labeled cells. The only
survivors have positive terminal factors and step sizes in
$[3.30,3.32]\times[31.30,31.50]$. This excludes zero padding of
one-step schedules. Throughout this window $-1.972<r'(z)<-1.163$,
so two different high values cannot both match.
For three steps, three distinct matched high values would force
zeros of $r'$ and $r''$ by Rolle's theorem. Covering the full
cap-$45$ domain with the terminal-value constraints, third-step
compatibility and the derivative tests excludes $856{,}912$ closed
cells, including zero padding.

At cap $35$, subdivide the first three lengths and bound the
fourth by the remaining budget. For one low and one high axis,
test all four terminal sign pairs. Use monotone corners to tighten
real-axis enclosures where derivative signs permit. For the three
first-step slabs covering $[0,3]$, also tighten virtual high-axis
values and gains by mean-value remainders from the real high-axis
enclosures. Exclude boxes that
fail terminal constraints or whose every admissible fourth
step interval excludes a zero of $r'$ or $r''$. Eight closed
slabs with outward binary64 rounding close $257{,}360{,}723$
leaves. An unsquared terminal cross-check covers $[0,3]$
for the first step. Zero padding is included.

For the upper bounds, use the low and high relative residuals
when $k=1$, and augment the high residual system with divided
differences when $k=2,3$. At coincident nodes the first and second
differences extend as $r'$ and $r''/2$. The two-step contraction
at $\delta=10^{-7}$ uses a step box of radius $.001$ around
$(3.311425,31.401598)$ (rounded) and a contraction below $.589$.
The three-step center at high-level coincidence is
$(4.817904,19.968134,4.151071)$ (rounded). For two high levels
at $\delta=10^{-7}$, the fixed-inverse correction is below
$.000233$ and contraction below $.466$ on the step box of radius
$.0005$. Within this step box $r''>24$, giving a residual lower
bound $6(y-x)(z-y)$ when three high values satisfy $x<y<z$.
For three high levels, the four-step center is approximately
$(4.139045,16.787841,3.156873,20.754216)$. At $\delta=10^{-13}$,
the four-residual map has correction below $7.9\times10^{-7}$
and contraction below $.42$ on the step box of radius
$2\times10^{-6}$. The four steps are effective and sum to less than $44.838$.
For three high values in the smaller box, the feasible four-step
set is closed within the cap-$45$ simplex. The minimum cumulative
length is therefore in $(35,44.838)$. Feasibility at cap $35$ with
five steps, and an upper bound for more than three high values,
remain open here.

\hypertarget{q1-two-error}{}\paragraph{Two-step error for a split spectrum.}
Write $\Delta=\max_i x_i-\min_i x_i$ over the six high axes
and $\rho=\|X-X_*\|_{\rm op}$. Let $E$ and $E_{\rm rel}$ be
the minimal absolute and target-whitened covariance operator-norm
errors, respectively, over at most two steps with cap $B\in[35,45]$.
For $\rho\le10^{-7}$, the bounds are
\[
 .778\Delta\le E\le .787\Delta,\qquad
 3.485\Delta\le E_{\rm rel}\le 3.526\Delta.
\]
Relax terminal values by $2\times10^{-7}$ while keeping the
target in the dynamics. At cap $45$, $118$ closed sign-labeled
cells localize all fits within that tolerance to a window with
$r'<-1.556$. The extreme residuals differ by at least
$1.556\Delta$. Outside the tolerance the lower bound follows
from $\Delta\le2\times10^{-7}$. For the upper bound, match the
low axis and balance the two extreme residuals. The fixed-inverse
map uses derivatives through all seven initial values. It contracts
by less than $.115$ on a step box of radius $.00018$ at the
nominal two-step center and has image radius below $.000158$.
There $-1.574<r'<0$, so the extremes bound all errors by
$.787\Delta$. The schedule uses less than $35$. Whiten using
the largest target eigenvalue in the lower bound and the smallest
high target eigenvalue in the upper bound.

Uniformly in $B$ as $\rho\to0$, $E=\kappa\Delta+O(\rho\Delta)$
and $E_{\rm rel}=\kappa\Delta/(9/112+1/7)+O(\rho\Delta)$.
Here $\kappa=-r_*'(9/112)/2\approx .78301245$ at the unique
nominal two-step root. The scalar first-step compatibility
residual is strictly decreasing on $64$ closed subintervals
covering the localized window. Compactness and uniqueness
localize all optima to the nominal root. The local inverse
and the $O(\Delta)$ upper bound give $O(\rho)$ step deviations,
as does the balanced construction. Integrating the slope over
the actual high gap yields the remainder with an unquantified
constant.

\paragraph{Matching the high block alone.}
In the $10^{-13}$ spectral box with up to three distinct
high values, three positive shared steps can match the high
block with total in $(23.33150,23.33152)$. All seven axes
still enter the state and determinant weights. Solve the
high residual and its first two divided differences in a
radius-$2\times10^{-6}$ box about
$(4.140869,16.207932,2.982707)$ (rounded). The fixed-inverse
contraction is below $.0042$. The low-axis covariance
residual is in $(-.0464,-.0462)$.

\hypertarget{q1-rounding}{}\paragraph{Exact fitting and rounded endpoints.}
Let $a,b$ be the extreme high values and
$P=\max_i (x_i-a)(b-x_i)$ on the high block. In the
three-step box of radius $5\times10^{-4}$ about the nominal
three-step center, the minimum absolute covariance operator-norm
error is in $[6P,6.51P]$ for $\rho\le10^{-7}$.
The curvature bounds $24<r''<26.04$ bound the chord gap.
A solution with total below $35$ matches the low axis,
equalizes the two high endpoint residuals and balances
them against the minimum high residual. This attains
half the largest chord gap for that schedule. In particular, take two axes
at each of $9/112-10^{-13}$, $9/112$, and $9/112+10^{-13}$,
with the nominal low axis. The resulting error is at most
$6.51\times10^{-26}$. Each exact terminal value and its
target are in the same binary64 rounding cell, despite
the exact-fit exclusion. This comparison rounds the real-arithmetic
fit and target only at the end; rounding each optimizer operation
is outside its scope.

\hypertarget{q1-stability}{}\paragraph{Across-round target response.}
For $g\in[0,1]$, set $H_g(X)=H_*+g(X-X_*)$ and apply
$F_g(X)=A\Psi_{t_2}(\Psi_{t_1}(X,H_g(X)),H_g(X))A$.
The two inner gradients hold $H_g(X)$ fixed. In the outer derivative,
both steps receive the same target perturbation $g\,dX$.
The nominal trajectory is shared for every $g$, so
$DF_g(X_*)=(1-g)DF_0(X_*)+gDF_1(X_*)$.
For interval evaluation, use
\[
 dE(R)[Y]=-\frac{1}{\sqrt{\det R}}
 \big[R^{-1}Y+\tfrac12\operatorname{tr}(R^{-1}Y)I\big]R^{-1}
\]
and differentiate $KCK$ by the product rule.
The symmetry of the two groups separates the derivative into
two trace coordinates, 20 within-group traceless directions
and six cross-group directions.
The nontrace multipliers have modulus below one for all $g$.
For the trace characteristic polynomial $p_g$, the quantities
$p_g(1)$ and $1-\det(DF_g|_{\rm tr})$ are positive. The constant,
linear and quadratic coefficients of $p_g(-1)$ are in
$(-.004400,-.004394)$, $(.82340,.82342)$ and $(.06964,.06965)$.
The trace block therefore crosses $-1$ once, at
$g_*\in(.0053376430,.0053376538)$. The fixed point is linearly
unstable for $g<g_*$ and locally exponentially attracting for $g>g_*$.
At $g=0$ the unstable multiplier is in $(-1.00304,-1.00299)$.
At $g=1$ the full spectral radius lies in $(.60699,.60703)$.
For the nominal three-step schedule above, differentiating the threefold composition in the same $2+20+6$ subspaces gives a refreshed trace multiplier in $(1.41720,1.41725)$ and a locked spectral radius in $(.52387,.52389)$.
Thus the two schedules reverse the refresh-versus-lock verdicts at the same unsplit fixed point.
\input{t277_fig2a_derivation.tex}

\hypertarget{q1-exact}{}\paragraph{Exact fitting under the same refresh rule.}
With exact Spread, $X^+=AH_g(X)A$. The target is positive semidefinite
for $X\succeq0$ because $H_g(X)=(1-g)H_*+g(X+mI)$.
Since $AH_*A=X_*$, the deviation is $X^+-X_*=gA(X-X_*)A$.
Its symmetric covariance multipliers are $9g/100$, $9g/50$, and $9g/25$,
with multiplicities $1$, $6$, and $21$, from the products $ga_i a_j$
for $i\le j$. Thus the operator-norm error contracts by a factor at
most $0.36g$ from any positive semidefinite start, and locking
($g=0$) reaches $X_*$ in one round.

\paragraph{Attracting cycle and critical slowing.}
In the two relative trace coordinates $x_i=C_{ii}/s_i-1$, write
the phases as $M\pm\sqrt{\tau}\,v$, with $v=(1,k)$.
Use the even residual
$[F_g(M+\sqrt\tau v)+F_g(M-\sqrt\tau v)]/2-M$
and the odd residual
$[F_g(M+\sqrt\tau v)-F_g(M-\sqrt\tau v)]/(2\sqrt\tau)+v$,
with $F_g$ expressed in those coordinates.
The odd residual extends to $\tau=0$ by the directional derivative.
In an evaluation of a pair $e\pm\sqrt\tau\,o$, products, reciprocals
and square roots can be propagated in the even and odd components.
For example the reciprocal is represented by
$(e,-o)/(e^2-\tau o^2)$.
Using 128 equal cells on $[0,.00046]$, interval preconditioning in
$(M_1,M_2,k,g)$ gives strict box inclusion, weighted contraction
below $.3$, and $-16<dg/d\tau<-8$. Each endpoint enclosure enters
the adjacent uniqueness box, as in rigorous branch continuation
\citep[Proposition~8]{vandenberg2010branch}.
The zero-amplitude box contains the $-1$ eigenvector at $g_*$.
The locked cycle has $\tau\in(.0004340,.0004342)$ inside the same
branch. The physical portion therefore covers $0\le g<g_*$.

Let $P$ be the two-round trace derivative and $B$ the Jacobian
of the even and odd residual in $(M_1,M_2,k,g)$.
Changing from phase coordinates to $(M_1,M_2,k,\tau)$ and using
the implicit branch derivative gives
\[
 \det(I-P)/\tau=2(dg/d\tau)\det B\in(13,31).
\]
Splitting the first cell into 16 gives 143 spectral intervals.
They bound $\det(I+P)\in(2.10,2.77)$ and
$1-\det P\in(.67,.90)$. The two-round multipliers outside
the trace block lie in $(.55,.83)$ and $(.003,.026)$.
Together these give local exponential attraction in all 28
covariance directions along the certified cycle. With $\rho$
the full two-round spectral radius, the trace polynomial
has a large real root above $.95$ and a smaller one in $(.10,.35)$.
Factoring $\det(I-P)$ and integrating the bound on $dg/d\tau$ gives
\[
 .9(g_*-g)<1-\rho<6(g_*-g).
\]
The two-phase mean has a positive bias in each group.
Using $Bz'=-R_\tau$ for $z=(M_1,M_2,k,g)$, interval
enclosures of $M_i'/(-g')$ give $(.082,.166)$ and $(.194,.271)$.
Integrating from $M=0$ at $g_*$ puts each relative mean bias
between the corresponding constants times $g_*-g$.
These are local population results for this schedule.
The equal-cumulative-step and held-out neural comparisons use their
own protocols.

%% file: t277_wide_frequency_proof.tex
\paragraph{A finite branch with two stability regimes.}
Write
\[
 F(a,c)=(1-a)2s_a r_a\frac{1-cp_a^2}{1-cp_a},
 \qquad p_a=P_a/Q_a .
\]
The trace diagonal for a group of size $n_i$ is $(n_i+2)F(a_i,c)$.
At the large-eigenvalue endpoint the other diagonal and the
off-diagonal vanish. At merger the matrix tends to
$F(a,c)(2I+vv^\top)$ with $v=(\sqrt{j},\sqrt{n})^\top$.
Thus the two endpoint maxima are $(j+2)F(a,c)$ and $(d+2)F(a,c)$,
respectively, evaluated at their own endpoints.

Take $m=1$, $j=2$ and $n=62$. Put $p=(1+a^2)/2$. At the
large-eigenvalue endpoint the matching equation is $p^2(2+a)=1$.
Its strictly increasing left-hand side has values $125/128$ and
$13843491/12800000$ at $1/2$ and $11/20$. Since
$1<(1-cp^2)/(1-cp)<2$, the maximum there is below
$968/521<2$. At merger the equation becomes
$p^{34}=(1-a^2/(1+2a))/2$. Substituting
$l=96829/10^5$ and $h=96830/10^5$ into the difference gives
negative and positive signs. The merger maximum is therefore greater
than $66(1-h)2l^2/(1+l^2)>101/50$.
Continuity and the strict trace criterion give an attracting
segment and an unstable segment within the same matched branch.

\paragraph{Growing multiplicity of the smaller eigenvalue.}
Fix $m\in(0,2]$ and let $j$ grow while allowing any $n\ge1$.
If $x\le1-\epsilon$ for a fixed $\epsilon>0$, then
$K(x,y)\ge K(1-\epsilon,1)>0$ and
$c\le p_{1-\epsilon}^{j/2}$. Thus $x,y\to1$ uniformly.
Write $u=1-x$, $v=1-y$, $T=ju+nv$ and $W=ju^2+nv^2$.
For $L_0=(2-m)/(2+m)>0$, we have $c\ge L_0$ and
$-\log p_a=(1-a)[1+O(u)]$ on the branch. This bounds $T$ and gives
$u=O(1/j)$. Continuity of the secant mean gives $c\to L_0$, so
$T\to A_0=-2\log L_0$ uniformly. At $m=2$, we have $c\to0$ and
$-2\log c=T[1+O(u)]$, giving $T\to\infty$.

Set $z=(\sqrt{ju},\sqrt{nv})^\top$ and $e_i=1-a_i$. The trace
entries take the form
\begin{align*}
 S_{i\ell}&=F_{i\ell}(z_i z_\ell+2\delta_{i\ell}e_i),\\
 F_{i\ell}&=2k H_iH_\ell(1-cp_ip_\ell),
 \quad H_i=\frac{\sqrt{a_i s_i}r_i}{\sqrt{e_i}} .
\end{align*}
The matching relation gives $k\to m/(1-L_0)$ and
$H_i\to(2m)^{-1/2}$. Hence $S=zz^\top+o(T)+O(u)$ in operator
norm. Its largest eigenvalue converges uniformly to $A_0$ for
$m<2$ and diverges uniformly at $m=2$. Comparing $A_0$ with $2$
gives the strict sides of $m_c=2\tanh(1/2)$.

For equality let $m=m_c$ and $\kappa=4/(4-m^2)$. The derivative
ratio in the branch proof has expansion
$R(1-e)=L_0[1+2\kappa e+O(e^2)]$. The $g_Q'$-weighted mean of
$1-a$ on $[x,y]$ equals $(u+v)/2+O(u^2)$, since
$g_Q'=g_Q'(1)+O(u)$ with $g_Q'(1)>0$. Thus
\begin{align*}
 \log c&=\log L_0+\kappa(u+v)+O(u^2),\\
 T&=2-2\kappa(u+v)-(1-1/m)W+O(u^2).
\end{align*}
The second expansion uses the quadratic term of $-\log p_a$ and
$\sum_i n_i e_i^3\le u^2T$. Direct expansion of the matching
relation gives $k=m[1+O(u^2)]/(1-c)$ and
$H_i=(2m)^{-1/2}[1+(1/4-1/m)e_i+O(u^2)]$.
Using $L_0/(1-L_0)=1/m-1/2$ gives
$F_{i\ell}=1-(e_i+e_\ell)/4+O(u^2)$.
For $D=\operatorname{diag}(u,v)$ this yields
\[
 S=zz^\top-\tfrac14(Dzz^\top+zz^\top D)+2D+O(u^2).
\]
The leading eigenvalue $T\to2$ is separated from zero. Its
first-order perturbation in direction $z/\sqrt{T}$ gives
\begin{align*}
 \lambda_{\max}(S)
 &=T+(2/T-1/2)W+O(u^2)\\
 &=2-2\kappa(u+v)+(1/m-1/2)W+O(u^2).
\end{align*}
Since $W\le uT$ and $\kappa>(e-1)^{-1}=1/m_c-1/2$, this is
strictly below $2$ for sufficiently large $j$. The remainder
bounds are uniform in $n$ and along the branch.

\paragraph{Fixed smaller group and a single transition.}
Fix $m\in(0,2)$ and $j$, and let $n$ grow. Put
\begin{align*}
 c_0(x)&=K(x,1)=\frac{1+(1-m)x}{p_x(1+m+x)},\\
 B(x)&=j\log p_x-2\log c_0(x).
\end{align*}
Here $L_0\le c\le p_y^{n/2}$ gives $1-y=O(1/n)$ uniformly.
The continuous secant mean gives $c\to c_0$ and the log matching
equation gives $n(1-y)\to B(x)$, uniformly on the moving branch.
Since $x\in[x_-,1]$ and $c_0(x)\le c_0(x_-)<1$, the diagonal
formulas and the matching relation yield the uniform matrix limit
with $H(x)=2jx(1-x)/(1+x)$,
\[
 S_\infty(x)=
 \begin{pmatrix}
 (j+2)F(x,c_0)&\sqrt{H(x)B(x)}\\
 \sqrt{H(x)B(x)}&B(x)
 \end{pmatrix}.
\]
For the off-diagonal, the factors are
$2(x^{-1}-1)\sqrt{jx s_x}$,
$\sqrt{ny s_y}\,r_y\to\sqrt{B(x)/(2m)}$, and
$(1-cp_xp_y)/(1-cp_x)\to1$. They extend continuously to both
endpoints.

At $m=1,j=2$, write $G=(j+2)F(x,c_0)$,
$C=2-G$ and $Q=2C/(C+H)$. Here
$G=4x^2(1-x)(3-x)/(1+x^2)$ and $B=2\log[p_x^2(2+x)]$.
Thus
\[
 \det(2I-S_\infty)=(C+H)(Q-B).
\]
Use the common denominator $(1+x^2)(1+x)$ for $C,H$, with
numerators $U=(1+x)(2-10x^2+16x^3-4x^4)$ and
$V=4x(1-x)(1+x^2)$. On $[1/2,1]$ the Bernstein coefficients
of $U$ and $3(U+V)^2-2(U'V-UV')$ have positive minima
$15/8$ and $1219/70$. These follow by substituting $x=(1+t)/2$
and converting the monomial basis to the Bernstein basis.
Hence $C>0$ and $Q'<3$. Meanwhile $B'\ge58/15$.
At $x_-$, $B=0$, while at $1$, $B=2\log3>Q=2$.
There is exactly one simple crossing. Its position lies in
$(0.92415,0.92417)$ by the positive series for $\log q_0$ with
$q_0=p_x^2(2+x)$, $z=(q_0-1)/(q_0+1)$, and a geometric tail bound.

For the finite branch let $\eta=1/n$ and $b=n(1-y)$.
The log matching equation extends analytically in $(x,\eta,b)$
near the crossing with $\partial_b=1/2$ at $\eta=0$.
The implicit function theorem gives analytic $b(x,\eta)$.
The trace entries are analytic there as well, using
$(n+2)(1-y)=(1+2\eta)b$ and
$ny s_y r_y^2=my^3b(1+y)/P_y^2$.
The limiting determinant has nonzero $x$ derivative at its root,
so a second implicit function gives a unique nearby simple root
for sufficiently large $n$. Uniform convergence excludes roots
elsewhere and preserves $2-S_{xx}>0$. The smaller-$x$ segment is
locally attracting and the larger-$x$ segment is unstable.

%% file: t277_fig2a_derivation.tex
\hypertarget{q1-matched-total}{}
\subsection{Equal-budget exact fits and the full covariance Jacobian}
\label{app:fig2a-derivation}

To obtain the schedules and radii in Fig.~\ref{fig:nominal-stability}(a,b), we use the seven-dimensional Gaussian population model with exact quadratic Drift and the same nominal heat target in both fits. The steps below connect the certified fitting roots to the local spectrum of the rebuilt round map.

\paragraph{1. Gaussian CF loss and one fitting step.}
Use normalized coordinates, so the frequency vector $\omega$ has law $\mathcal N(0,I)$. A factor $U$ gives covariance $C=UU^\top$ and characteristic function $\exp(-\omega^\top C\omega/2)$. Let $H$ denote the target covariance held fixed during fitting. For $M\succeq0$, Gaussian integration gives $\mathbb E\exp(-\omega^\top M\omega/2)=\det(I+M)^{-1/2}$. Expanding the squared CF difference gives
\begin{align*}
\mathcal L(C;H)
 &=\det(P)^{-1/2}-2\det(Q)^{-1/2}\\
 &\quad+\det(I+2H)^{-1/2},\\
P&=I+2C,\qquad Q=I+C+H.
\end{align*}
Write $E(R)=\det(R)^{-1/2}R^{-1}$. Jacobi's determinant formula gives
$\mathrm d\det(R)^{-1/2}=-\tfrac12\operatorname{tr}(E(R)\,\mathrm dR)$.
With $H$ fixed, this yields
\[
\mathrm d_C\mathcal L[Z]=\operatorname{tr}\!\left[(E(Q)-E(P))Z\right].
\]
Using $\mathrm dC=(\mathrm dU)U^\top+U(\mathrm dU)^\top$ and symmetry,
$\nabla_U\mathcal L=2(E(Q)-E(P))U$. A normalized step of size $t$ therefore acts as
\begin{align}
K_t(C,H)&=I+t\bigl(E(P)-E(Q)\bigr),\\
U^+&=K_t(C,H)U,\\
\Psi_t(C,H)&=K_t(C,H)C K_t(C,H)^\top.
\label{eq:fig2a-covariance-fit}
\end{align}
Here $t$ absorbs the factor two in the normalized gradient. With original frequency variance $q$ and parameter learning rate $\gamma$, $t=2q\gamma$.

\paragraph{2. Exact matching at equal cumulative step size.}
Let $A=\operatorname{diag}(3/10,3/5,\ldots,3/5)$,
$m=1/7$,
$X_*=\operatorname{diag}(9/637,9/112,\ldots,9/112)$ and
$H_*=X_*+mI$. The low and high groups have sizes one and six. At $C_0=X_*$ and $H=H_*$, every intermediate covariance and factor multiplier is diagonal and constant within each group. For $j=1,2,3$ and $a\in\{\ell,h\}$, the fit can therefore be evaluated by
\[
 c_{j,a}=c_{j-1,a} k_{j,a}^2,
\]
where $k_{j,a}$ is the corresponding diagonal of $K_{t_j}(C_{j-1},H_*)$. The determinant in $E$ includes all seven coordinates. For example, if $P$ has group entries $p_\ell,p_h$, its determinant is $p_\ell p_h^6$.

Let $h_\ell,h_h$ be the two entries of $H_*$. Define the joint residual for a prescribed total $B$ by
\[
 r_B(\vec t)=
 \begin{bmatrix}
 c_{3,\ell}/h_\ell-1\\
 c_{3,h}/h_h-1\\
 t_1+t_2+t_3-B
 \end{bmatrix}.
\]
The preceding two-step certificate encloses its exact matching total in
$B_*\in(34.71302324,34.71302328)$.
The two closed boxes have $\ell_\infty$ radius $5\times10^{-7}$ about the following centers, given by step.
\begin{center}
\small
\begin{tabular}{@{}crr@{}}
\toprule
Step & A & B\\
\midrule
1 & 2.417161936144552 & 5.822114652377841\\
2 & 3.482659856650582 & 20.357141707672415\\
3 & 28.813201463661269 & 8.533766896406151\\
\bottomrule
\end{tabular}
\end{center}
Use a fixed approximate inverse $M$ of the residual Jacobian at each center. The check evaluates $\vec t\mapsto\vec t-Mr_B(\vec t)$ by outward interval bounds for every $B$ in the displayed enclosure. The induced infinity norm of the derivative is below $.02$ and the center displacement is below $4\times10^{-8}$. Thus the image radius about the center is at most $4\times10^{-8}+.02(5\times10^{-7})<5\times10^{-7}$.
The derivative bound also makes $M D r_B$ invertible, so $M$ is invertible and the unique fixed point in each box is an exact root. Both certified schedules have positive steps.

At $B=B_*$ the roots satisfy $C_3=H_*$ and have the same sum. For each diagonal entry $a_i$ of $A$, $(X_*)_{ii}=m a_i^2/(1-a_i^2)$. Consequently $AH_*A^\top=X_*$ and both schedules return to the same post-Drift covariance.

\paragraph{3. Differentiate the entire round.}
For an input $X$, put $H_g(X)=H_*+g(X-X_*)$, with $g=0$ for locking and $g=1$ for rebuilding. Starting from $C_0=X$, compute $C_j=\Psi_{t_j}(C_{j-1},H_g(X))$ and set $G_{\vec t,g}(X)=AC_3A^\top$. The value of $H_g(X)$ stays fixed in the three inner steps. In a perturbation $Y$ of the round input, its differential $W=gY$ likewise stays fixed throughout their differentiation. At $X_*$ the two target rules share a nominal trajectory. We differentiate that trajectory at fixed certified steps.

For $Z=\mathrm dC$, the two Gaussian matrix arguments have variations $2Z$ and $Z+W$. The derivative of $R^{-1}$ and the determinant term give
\begin{align}
\mathrm dE(R)[D]
 &= -E(R)D R^{-1}\notag\\
 &\quad -\tfrac12 E(R)\operatorname{tr}(R^{-1}D).
\label{eq:fig2a-dE}
\end{align}
At one stage set $K=K_t(C,H_*)$ and
\[
 V=t\left(\mathrm dE(P)[2Z]-\mathrm dE(Q)[Z+W]\right).
\]
The three terms from Eq.~\eqref{eq:fig2a-covariance-fit} are
\begin{equation}
Z^+=VCK^\top+KZK^\top+KCV^\top .
\label{eq:fig2a-tangent-stage}
\end{equation}
Apply Eq.~\eqref{eq:fig2a-tangent-stage} three times from $Z_0=Y$, always using the same $W$. The outer Jacobian sends $Y$ to $AZ_3A^\top$.

\paragraph{4. Reduce all 28 symmetric directions.}
At the nominal trajectory, denote the diagonal entries of $C,K,P,Q,E(P),E(Q)$ by $c_i,k_i,p_i,q_i,e_i,f_i$. For one inner stage define
\[
 \tau_P=\sum_i\frac{2Z_{ii}}{p_i},\qquad
 \tau_Q=\sum_i\frac{Z_{ii}+W_{ii}}{q_i}.
\]
Equation~\eqref{eq:fig2a-dE} gives entrywise
\begin{align*}
V_{ij}/t={}&-\frac{2e_i Z_{ij}}{p_j}
       +\frac{f_i(Z_{ij}+W_{ij})}{q_j}\\
       &+\frac{\delta_{ij}}2(f_i\tau_Q-e_i\tau_P),\\
Z^+_{ij}={}& k_i k_j Z_{ij}
             +(c_i k_i+c_j k_j)V_{ij}.
\end{align*}
These entries exhibit three invariant subspaces of symmetric $7\times7$ matrices.

\textit{Two trace coordinates.}
Take the Frobenius-orthonormal basis $E_{\ell\ell}$ and $P_h/\sqrt6$, where $E_{\ell\ell}$ projects onto the low axis and $P_h$ onto the high group. Propagate each as $Y$ using the entry formulas and $W=gY$. A group-constant diagonal pair $(z_\ell,z_h)$ gives
$\tau_P=2(z_\ell/p_\ell+6z_h/p_h)$ and
$\tau_Q=(z_\ell+w_\ell)/q_\ell+6(z_h+w_h)/q_h$.
For either input basis vector, the output coordinates are
$(a_\ell^2 z_{3,\ell},\sqrt6\,a_h^2 z_{3,h})$.
These are the columns of the $2\times2$ trace block $J_{\rm tr}$. Its two eigenvalues are
\[
\frac{\operatorname{tr}J_{\rm tr}
  \pm\sqrt{(\operatorname{tr}J_{\rm tr})^2-4\det J_{\rm tr}}}{2}.
\]

\textit{Twenty high-block traceless coordinates.}
A symmetric $6\times6$ block has dimension 21. Its trace-free part has dimension 20. For either a diagonal trace-free high-block direction or an off-diagonal high-block direction the two trace terms vanish, and all high-group coefficients agree. The stage is scalar on this subspace. Set the scalar coefficient $z_0=1$ on the input basis direction and apply the recurrence below with $i,j$ in the high group.

\textit{Six mixed coordinates.}
Each symmetric low--high direction has zero diagonal. Its trace terms vanish and all six choices have the same coefficients. In either scalar block, the recurrence is
\begin{align*}
v_j&=t_j\left[-\frac{2e_i z_{j-1}}{p_b}
           +\frac{f_i(z_{j-1}+g)}{q_b}\right],\\
z_j&=k_i k_b z_{j-1}+(c_i k_i+c_b k_b)v_j,
\end{align*}
where $(i,b)$ is a high--high or low--high index pair and the diagonal quantities are evaluated immediately before stage $j$. The corresponding round multiplier is $a_i a_b z_3$. Thus the full Jacobian has one trace block and two scalar blocks with multiplicities 20 and 6.

\paragraph{5. Strict interval verdict and numerical cross-check.}
Evaluate these same recurrences using the original interval arithmetic over each certified root box. The trace eigenvalues and the scalar multipliers for the rebuilt map lie in the strict intervals in Table~\ref{tab:fig2a-certified-modes}. The full spectral radius is the largest absolute multiplier over the three blocks.

\par\smallskip\noindent\begin{minipage}{\columnwidth}
\expandafter\def\csname @captype\endcsname{table}
\centering\small\setlength{\tabcolsep}{2pt}
\begingroup
\renewcommand{\thetable}{E1}
\renewcommand{\theHtable}{fig2a-derivation}
\caption{Certified open intervals for the rebuilt-map multipliers. The trace block has two ordered eigenvalues, $\lambda_1<\lambda_2$.}
\label{tab:fig2a-certified-modes}
\addtocounter{table}{-1}
\endgroup
\begin{tabular}{@{}lrcc@{}}
\toprule
Mode & Mult. & Schedule A & Schedule B\\
\midrule
Trace block $\lambda_1$ & 1 & $(.3913,.3919)$ & $(-.0481,-.0477)$\\
Trace block $\lambda_2$ & 1 & $(.8105,.8111)$ & $(5.6999,5.7002)$\\
High traceless & 20 & $(.0049,.0051)$ & $(1.4615,1.4618)$\\
Mixed & 6 & $(.1799,.1801)$ & $(.1799,.1801)$\\
\bottomrule
\end{tabular}
\end{minipage}\par

Schedule A has $\rho\in(.8105,.8111)$ and is locally attracting. Schedule B has $\rho\in(5.6999,5.7002)$ and is linearly unstable. One trace and 20 high-block traceless multipliers exceed one for B. The fixed point is positive definite, so the smooth local covariance map admits all the symmetric perturbations used in this test. The original interval certificate also places all locked multipliers of both schedules within the unit circle.

An independent 75-digit decimal calculation recovered the two-step total and both three-step roots. It propagated all 28 orthonormal directions directly and recovered rebuilt radii $0.8107920653$ and $5.7000690812$. Its fitted and round-fixed-point residuals, out-of-block entries, and scalar-block diagonal variation were all below $10^{-62}$. Its multipliers fell inside the strict intervals from the original certificate for both target rules. This calculation cross-checks the root-to-spectrum link. The interval certificate supplies the existence and spectral guarantees.

The separate two- and three-step controls earlier in Appendix~\ref{app:bandwidth-control} use totals $34.7130$ and $28.9371$. Neither is schedule A or B. Panel (c) uses only A and B with the protocol in Appendix~\ref{app:four-round}.

%% file: t277_longrun_proof.tex
\paragraph{Long-run error under scalar retuning.}
Use normalized coordinates, writing $C=\widetilde C$ and $t=t_{\rm n}$. Let $A$ have
the three eigenvalues $1/10,1/5,3/10$, each twice. For fixed $C$, set
$c=D_{1+m}/D_1$. The response on an eigenvalue $u$ is
\[
 f_C(u)=D_1\frac{m+(1-c)(1+2u)}
                  {(1+2u)(1+m+2u)}.
\]
It is positive and strictly decreasing. Its numerator is increasing,
so $f_C(0)/f_C(u)\le(1+2u)(1+m+2u)/(1+m)\le(1+2u)^2$.
At a positive definite fixed point, $A(I+tL_m)=I$.
Indeed, $A^{-1/2}[A(I+tL_m)]A^{1/2}$ is positive definite
and the fixed-point equation makes it similar to an orthogonal matrix.
Hence $C$ and $A$ commute, and the response ratio of the first and
third blocks is $27/7$ for $t>0$. If $u_3$ is the third-block
variance, then $(1+2u_3)^2\ge27/7$, hence $u_3>12/25$.
Relative to its exact target $9m/91$, the variance ratio exceeds
$364/(75m)>4$ for $0<m\le1$. The largest relative standard
deviation error and the relative covariance operator error both
exceed one. A singular fixed point instead has a zero relative
eigenvalue, which gives a lower bound of one for both errors.
These exhaust convergent trajectories since the map is continuous.
At $t=0$ the limit is zero.

\paragraph{A convergence criterion for the attaining step.}
Write $C=A^{1/2}ZZ^\top A^{1/2}$ and $D=ZZ^\top$. The factor
update is $Z^+=QZ$ with $Q=A+tA^{1/2}L_m(C)A^{1/2}\succ0$.
It is a unit gradient step on $F(ZZ^\top)$, with $z\sim\mathcal N(0,I)$ in
\begin{align*}
F(D)={}&\tfrac12\operatorname{tr}[(I-A)D]\\
 &+\tfrac t2\mathbb E[(1-e^{-m\|z\|^2/2})
                  e^{-z^\top A^{1/2}DA^{1/2}z}].
\end{align*}
For $t>0$ this is strictly convex and coercive on $D\succeq0$.
Strictness follows by differentiating the positive weighted
Gaussian integral along any nonzero symmetric direction.
The same radial Hessian bound as in Sec.~\ref{app:default-rank-face}
gives the factor Hessian upper bound
\[
 H_0=1-a_{\min}+2e^{-3/2}t a_{\max}
               [1-(1+m)^{-4}] .
\]
If $H_0<2$, descent gives bounded factors and vanishing consecutive
differences. Every covariance cluster point is fixed. At any fixed
point, $Q$ preserves the range of $D$ and equals the identity there
by the positive definite argument on that range. In the
$C$ coordinates this makes $A^{-1}=I+tL_m$ on the active space.
Consequently the fixed covariance commutes with $A$. Up to rotations
within the eigenspaces of $A$, there are finitely many active
subspaces, determined by their ranks in each block. On each such
face strict convexity gives at most one positive stationary
covariance. Vanishing consecutive differences and boundedness
confine the cluster points to one of these compact fixed-point
orbits.

If this orbit is nonoptimal, the gradient of $F$ has a negative
eigenvalue on it, by the PSD optimality conditions. Hence
$Q=I-2\nabla F$ has a largest eigenvalue greater than one.
For late iterates its top spectral cluster has a fixed gap and
expands by at least $\alpha>1$, while its complement has norm at
most $\beta<\alpha$. The associated projections change by $o(1)$
per step by spectral continuity and vanishing consecutive
differences. For vectors with complementary norm at most the
projected norm, the next projected component grows by at least
$\alpha-o(1)$ and the next complementary norm is at most
$(\beta+o(1))$ times the previous projected norm. This cone is
forward invariant and expands uniformly. Full row rank at a late
iterate allows a nonzero vector in that cone to be represented
as $Zv$, with $v$ fixed thereafter, contradicting boundedness.
Therefore the orbit converges in covariance to the unique
minimizer of $F$.

Take the rank-two covariance with only the third block active,
at $s=9m/91$. For $j_m=1+m$, its active response is
$f_s(s)=(1+2s)^{-2}-j_m^{-2}(j_m+2s)^{-2}$.
Choose $t=7/[3f_s(s)]$. The two inactive blocks have positive
optimality slack since $tf_s(0)\le(7/3)(109/91)^2<4$.
Differentiating $u^{-2}(u+2s)^{-2}$ on $[1,j_m]$ gives
\[
-\frac{d}{du}\bigl[u^{-2}(u+2s)^{-2}\bigr]
\ge4u^{-5}(1+2s)^{-3}.
\]
Thus $f_s(s)\ge[1-(1+m)^{-4}]/(1+2s)^3$ and
$H_0<9/10+(9/20)(7/10)(109/91)^3<2$.
Full-row-rank starts reach the rank-two covariance by the
criterion, and its two nonzero relative eigenvalues are one.
It attains both long-run lower bounds.

\paragraph{Default-frequency one-step minimizers.}
At $m=1/6$ the target block variances are
$(1/594,1/144,3/182)$. From the target the relative standard
deviations are $a_i+b_i t$ with $b_i=a_iL_m(C_*)_{ii}$.
Both $a_i$ and $b_i$ increase across blocks, the latter by direct
rational substitution. Thus the minimax steps balance the first
and third blocks. The standard deviation step makes the sum of
the two amplitudes equal to two, while the covariance step makes
the sum of their squares equal to two. The former is about
$9.48309$ and the latter is in $(8.27381,8.27382)$.
For each step the rank-two equation $t f_s(s)=7/3$ has a unique
positive solution. Rational substitution brackets these solutions
in $(0.15469,0.15470)$ and $(0.11718,0.11721)$, respectively.
The same brackets give $t f_s(0)<4$ and $H_0<2$ in both cases.
They are therefore the limits from full-row-rank starts, and
their retained variance exceeds four times $3/182$.

%% file: t277_default_rank_face_proof.tex
\section{Default-frequency spectrum and rank limits}
\label{app:default-rank-face}

Use the normalized covariance and step of Appendix~\ref{app:bandwidth-control}, writing $C=\widetilde C$ and $t=t_{\rm n}$. Let $A=aI_d$, $0<a<1$, $k=a^2/(1-a^2)$ and $s_*=mk$. Match $t=(a^{-1}-1)/\ell_d(s_*)$ once, where $\ell_d(x)=(1+2x)^{-p}-(1+m+2x)^{-p}$, $p=d/2+1$ and $K_d=p+1$.

At the default $m=1/d$, every positive scalar initial variance converges in $d=1$. For $d\ge2$ and $0<m\le1/d$, every PSD start converges on its initial range for $0<a\le12/13$. A nonzero positive log-spectral diameter strictly decreases at every step for $1/30\le a\le12/13$. Starts $C_0=x_0P$ with $x_0>0$ and an orthogonal projection $P$ converge on that ray for all $0<a<1$. Zero is fixed.

\paragraph{Bounding the default-frequency response.}
For $d\ge2$ and $m=1/d$, let $J_d=\ell_d(0)/\ell_d(s_*)$ and $z=2k$. The integral representation gives $J_d^{-1}=\mathbb E_{\mu_d}g_d(u)$ on $[0,1]$, where
\[
g_d(u)=\big(1+\tfrac{z}{d+u}\big)^{-K_d},
\quad d\mu_d(u)\propto(1+u/d)^{-K_d}\,du.
\]
Differentiating with respect to $d$ yields
\[
\partial_d(-\log g_d(u))
=\tfrac12\int_0^z\frac{u+v-4}{(d+u+v)^2}\,dv .
\]
For $z\le6$, pair $v$ with $z-v$. The numerators sum to at most zero, and the smaller one has the larger weight, so this derivative is nonpositive. Thus $g_d\ge g_2$. The ratio $d\mu_d/d\mu_2$ increases with $u$, since its log derivative is $\tfrac12[6/(2+u)-(d+4)/(d+u)]\ge0$. Its covariance with the increasing $g_2$ under $\mu_2$ is nonnegative, so $\mathbb E_{\mu_d}g_2\ge\mathbb E_{\mu_2}g_2$. It follows that
\[
J_d\le J_2=\frac{5(3-a^2)^2}{9(1-a^2)^3(5-a^2)}.
\]
The cutoff $a=167/200$ has $z=55778/12111<6$. Define the positive function
\[
B(a)=\frac{(3-a^2)^2}{(1-a)^2(1+a)^3(5-a^2)}.
\]
The function $B$ is log-convex. The second derivative of $2\log(3-a^2)$ is at least $-4$, those of $-2\log(1-a)-3\log(1+a)$ sum to more than $4$, and $-\log(5-a^2)$ contributes positively. More generally, $J_d=\ell_d(0)/\ell_d(s_*)$ increases with $m$. Its inverse averages $(1+2mk/(1+mu))^{-K_d}$ under density proportional to $(1+mu)^{-K_d}$ on $[0,1]$. The integrand decreases with $m$ and increases with $u$, while increasing $m$ tilts the density toward smaller $u$ in likelihood-ratio order. Thus the default upper bound also applies at $m\le1/d$.

\paragraph{Strict contraction of spectral shape.}
The update is $C^+=a^2(I+tL_m)C(I+tL_m)$, so the initial eigenbasis can be used throughout. In one update fix $D=D_1(C)\le1$ and $c=D_{1+m}(C)/D\in(0,1)$. An eigenvalue $x$ updates to $\phi(x)=xb(x)^2$, with $b(x)=a[1+tD(R-cQ)]$, $R=(1+2x)^{-1}$ and $Q=(1+m+2x)^{-1}$. Here $b>a$ and $b'<0$. Using $R-cQ=(1-c)R+cmRQ$ gives
\begin{align*}
(xb(x))'/a&=1+tD(1-c)R^2\\
 &\quad +tDcmRQ[R+(1+m)Q-1].
\end{align*}
Since $Q\le R\le(1+m)Q$, the negative part of $cmRQ[R+(1+m)Q-1]$ is at most $mR^2(1-2R)_+\le m/27$. It suffices that $tm<27$. For $0<m\le1/d$, $\ell_d(0)/m=p\int_0^1(1+mu)^{-K_d}du\ge10/9$. At the default scale the integrand increases with $d$ by the derivative bound above at $u=0$ with integration limit in $[0,1]$, and $p$ increases. Evaluate at $d=2$.

The integral also gives $J_d\le(1+2mk)^{K_d}\le(1+2k/d)^{d/2+2}$. Put $z=2k$, $v=z/d$ and $F(v)=(z/(2v)+2)\log(1+v)$. Then
\[
 2v^2 F'(v)=\frac{v^2}{1+v}\left[4-z\int_0^1\frac{1-u}{1+vu}\,du\right].
\]
The bracket increases with $v$, so the maximum of $F$ on $[0,z/2]$ is at an endpoint. This gives $J_d\le\max(e^k,(1+k)^3)$ and
\[
 tm\le\tfrac9{10}\max\left\{(a^{-1}-1)e^k,\,
       [a(1-a)^2(1+a)^3]^{-1}\right\}.
\]
Both functions in braces are log-convex since $k''=(1-a)^{-3}+(1+a)^{-3}$.
At $a=1/30$ use $e^{1/899}\le899/898$. At $a=12/13$ use
$e^{144/25}<(11/4)^6/(31/25)$. Both endpoint bounds are strictly
below 27 including the $9/10$ factor. Thus $xb(x)$ strictly
increases throughout the stated interval. For $x>y>0$, these two monotonicities give
\[
-\log(x/y)<\log[\phi(x)/\phi(y)]<\log(x/y).
\]
Every unequal pair contracts in absolute log distance, including pairs that exchange order. Taking the maximum over the finitely many positive pairs proves the diameter claim. Zero eigenvalues stay zero, and positive eigenvalues stay positive. In two dimensions, for an initial spectrum $(R,2R)$ with $R\to\infty$, both amplitude multipliers tend to $a$ and the ratio of successive diameters tends to one.

\paragraph{Limit on each initial range.}
Write $C=UU^\top$ and $w(z)=1-e^{-m\|z\|^2/2}$ for $z\sim\mathcal N(0,I_d)$. The factor update $U^+=a(I+tL_m)U$ is unit-step gradient descent on
\[
G(U)=\tfrac{1-a}{2}\|U\|_F^2+
\tfrac{at}{2}\mathbb E[w(z)e^{-\|U^\top z\|^2}].
\]
The Hessian of $e^{-\|v\|^2}$ is bounded above by $4e^{-3/2}I$. Since $\mathbb E[w(z)zz^\top]=\ell_d(0)I_d$, the Hessian of $G$ is bounded above by $LI$, where
\[
L\le (1-a)[1+2e^{-3/2}J_d].
\]
For $0<a\le167/200$, since $e^{3/2}>40/9$ and $J_d\le J_2$, we have
\[
L<1-a+B(a)/4 .
\]
The right side is convex. It equals $29/20$ at zero and is below $1997/1000$ at $167/200$ by rational substitution. Thus $L<2$.

Taylor's inequality gives $G(U^+)\le G(U)-(1-L/2)\|\nabla G(U)\|_F^2$. Coercivity gives bounded factors, and summing the decrease gives $U^+-U\to0$ and $C^+-C\to0$. Every covariance cluster point is therefore fixed. At a fixed point, all positive coordinates have $b(x)=1$. They are equal because $b$ decreases within the same update. At rank $r>0$, their common value $s_r$ solves
\begin{align*}
\ell_r(s_r)&=\ell_d(s_*),\\
\ell_r(s)&=(1+2s)^{-r/2-1}\\
 &\quad -(1+m)^{-(d-r)/2}(1+m+2s)^{-r/2-1}.
\end{align*}
Indeed $\ell_r(s)=\mathbb E[w(z)z_1^2e^{-s\|z_{1:r}\|^2}]$ with the first $r$ coordinates active. It decreases strictly from $\ell_d(0)$ to zero in $s$, and decreases strictly with $r$ for $s>0$. Thus $s_1>\cdots>s_d=s_*$. Each active subset in the fixed basis yields at most one cluster point. All sufficiently late iterates lie in disjoint neighborhoods of this finite set. Since consecutive differences tend to zero, the orbit eventually stays in one neighborhood and converges. At a nonzero fixed point, a missing direction has $b(0)>b(s_r)=1$. The zero fixed point likewise has $b(0)>1$ by $\ell_d(0)>\ell_d(s_*)$. Continuity would force any initially positive coordinate that vanishes in the limit to grow by a factor bounded away from one.

Consequently $C_n\to s_rP$ for the projection $P$ onto the initial range, with the zero initial covariance fixed. The squared Frobenius error relative to $s_*I_d$ is $(d-r)s_*^2+r(s_r-s_*)^2$ for $r>0$. For $d=2$ and $a=3/5$, $s_2=9/32$. Substitution with rational square-root bounds gives $0.41459<s_1<0.41460$. The exact update $A(C+mI_d)A$ adds variance in every direction.

\paragraph{Convergence from equal positive eigenvalues.}
Let $d\ge2$, $0<m\le1/d$ and $C=xP$, where $P$ has rank $r>0$. This ray is invariant. The common positive eigenvalue follows $T_r(x)=x[a+(1-a)\ell_r(x)/\ell_r(s_r)]^2$, with the same full-rank matching condition $\ell_r(s_r)=\ell_d(s_*)$. Consequently $T_r(x)>x$ below $s_r$ and $T_r(x)<x$ above it. We show the upper side is invariant.

Write $p_r=r/2+1$ and $\beta=(1+m)^{-(d-r)/2}$. Decompose
\begin{align*}
\ell_r(x)={}&(1-\beta)(1+2x)^{-p_r}\\
 &+\beta p_r\int_1^{1+m}(v+2x)^{-p_r-1}\,dv .
\end{align*}
Thus $\ell_r(x)/\ell_r(0)$ is a positive probability mixture of $(1+2x/v)^{-\gamma}$ with $\gamma\le K_d$ and $v\ge1$. Put $L=\gamma\log(1+2x/v)$ and $F=-\log[\ell_r(x)/\ell_r(0)]$. Under the mixture tilted by $e^{-L}$, the expectation $\mathbb E_x$ satisfies $\mathbb E_x e^L=e^F$, so $\mathbb E_x L\le F$. The function $\gamma(1-e^{-L/\gamma})$ increases with $\gamma$ and is increasing and concave in $L$. Therefore
\[
xF'(x)=\mathbb E_x[\gamma(1-e^{-L/\gamma})]
\le K_d(1-e^{-F/K_d}).
\]
For $u=e^{F/K_d}-1$, this implies $xu'\le u$. Since $\ell_r(0)=\ell_d(0)$ and the full-rank mixture has $v\ge1$, matching gives $F(s_r)\le K_d\log(1+2s_*)$. Thus $u(s_r z^2)\le 2s_*z^2$ for $z\ge1$. The elasticity $E_r=2xF'$ obeys
\[
E_r(s_r z^2)\le\frac{2(d+4)s_* z^2}{1+2s_* z^2}.
\]
If $z=\sqrt{x/s_r}\ge1/a$, then $T_r(x)>s_r$ since its amplitude multiplier exceeds $a$. For $1<z<1/a$, compare $\ell_r(s_rz^2)/\ell_r(s_r)$ with $(1-az)/[(1-a)z]$. They agree at $z=1$. Their log derivatives are $-E_r/z$ and $-1/[z(1-az)]$, respectively. With $q=az$ and $m\le1/d$,
\[
E_r(s_rz^2)(1-q)\le
\frac{2(d+4)q^2(1-q)}{d(1-q^2)+2q^2}<1 .
\]
Here $a\le q$ gives $1-a^2\ge1-q^2$. The denominator minus numerator is
$(d-2)(1-q)^2(1+2q)+2(1-6q^2+6q^3)$, and the last cubic has minimum $1/9$ on $[0,1]$. Thus the first ratio is strictly larger for $z>1$, which gives $s_r<T_r(x)<x$ for $x>s_r$. From below, the positive orbit either increases monotonically to the unique positive fixed point or reaches or crosses it once. Above it, monotone convergence and continuity give the same limit.

\paragraph{Convergence on the contraction interval.}
Use the fixed positive support. The spectral ratio is bounded by its
initial value $K$. All amplitude multipliers are greater than $a$
and bounded above by $B_0=a(1+t)$. They exceed one uniformly when
the maximum eigenvalue is below some $\delta>0$, since the response
at zero is greater than the matched response. They are below one
when the minimum eigenvalue exceeds some $R_0$, by the response
formula on the active support. Thus the minimum stays at least
$\min(\lambda_{\min}(C_0|_P),a^2\delta/K)$ and the maximum stays
at most $\max(\lambda_{\max}(C_0),B_0^2KR_0)$. Continuity and
strict diameter decrease on this compact positive range imply that
the limiting log-diameter is zero. Any cluster point lies on the ray.

At $s_rP$, the active-block derivative is
$Y\mapsto Y-\kappa_r[(\operatorname{tr}Y)I_r+2Y]$ by
the same determinant differentiation as in
Sec.~\ref{app:bandwidth-control}, with inactive coordinates fixed.
Its trace multiplier is $1-(1-a)E_r(s_r)$ and its traceless multiplier
is $1-2\kappa_r$, where $(r+2)\kappa_r=(1-a)E_r(s_r)$.
The elasticity bound at $z=1$ puts both in $(0,1)$.
Hence there is an open attracting neighborhood on the initial
support. The ray from any cluster point enters it in finite time by
the preceding ray result. Continuity of those finite iterates makes
the original orbit enter it as well. Together with the Hessian
interval, this proves convergence for all $0<a\le12/13$.

\paragraph{Global convergence in one dimension.}
For $m=d=1$, write $T(x)=xb(x)^2$, $b(x)=a[1+t\ell(x)]$ and $\ell(x)=\ell_1(x)=\tfrac32\int_1^2(v+2x)^{-5/2}\,dv$. Since $b$ is positive and strictly decreasing with $b(s_*)=1$, $T(x)>x$ for $0<x<s_*$ and $T(x)<x$ for $x>s_*$. Zero is fixed. The elasticity $E=-2x\ell'/\ell$ is a positive weighted average of $10x/(v+2x)$, so $E<10x/(1+2x)<5$. Then $T'=ab[1+t\ell(1-E)]$.

For $a\le1/3$, $s_*\le1/8$ gives $E<1$ below $s_*$, making that side invariant by $T'>0$. For $a\ge4/5$, $t\ell(x)\le a^{-1}-1\le1/4$ above $s_*$ gives $T'>0$ there and upper-side invariance. In either regime the orbit moves monotonically toward $s_*$ on each side and can cross at most once. Its monotone limit is positive and fixed, hence equals $s_*$.

For $a\in[1/3,4/5]$, $(x\ell)'\ge-(3/7)^{7/2}\ell(0)$ because $(1-3y)/(1+2y)^{7/2}$ for $y=x/v\ge0$ attains its minimum at $2/3$. The integral also gives $t\ell(0)\le g(a)=(a^{-1}-1)[(1+a^2)/(1-a^2)]^{5/2}$. The sign of $g'$ is the sign of $9a^2-a^3-a-1$, which increases on this interval. Thus $g$ is bounded by its endpoint maximum. The squared endpoint values $3125/256$ and $115856201/944784$ are below $19^2$, and $(3/7)^{7/2}<1/19$, giving $(xb)'>0$. Together with $b'<0$, the log-ratio bound above at $s_*$ gives strict contraction of $|\log(x/s_*)|$ away from $s_*$. This confines the orbit to a compact positive interval. A cluster point with nonzero log distance would contradict strict decrease by continuity. The three regimes cover $(0,1)$.

\paragraph{Expansion at both ends of the parameter range.}
In $d=2$ take $C=\operatorname{diag}(2,3)$ and $m=1/2$. The log spectral diameter expands if $t\Delta>1$, where
\[
\Delta=2L_m(C)_{11}-3L_m(C)_{22}
=-\frac1{35\sqrt{35}}+\frac4{55\sqrt{165}}>0.
\]
Indeed this condition gives $\phi(2)/\phi(3)>3/2$. At $a=99/100$, squaring the endpoints of the intervals $(5916079,5916080)/10^6$ and $(12845232,12845233)/10^6$ encloses $\sqrt{35}$ and $\sqrt{165}$. Substitution gives $27/25<t\Delta<11/10$ and $151/100<\phi(2)/\phi(3)<38/25$. In this dimension,
\[
t(a)=\frac{(3-a^2)^2}{a(1-a)^2(1+a)^3(5-a^2)}.
\]
On $a\ge9/10$ its log derivative is greater than $20-2-10/9-3>0$, so the same expansion holds for $99/100\le a<1$. For $0<a\le1/1000$, $\ell_d(s_*)<\ell_d(0)=5/9$ gives $t>(9/5)(a^{-1}-1)\ge8991/5>1700>t(99/100)$, yielding expansion again. This small-$a$ example lies in the global convergence range.

%% file: t277_high_a_proof.tex
\paragraph{Convergence near one at any fixed initial spectral ratio.}
Fix $d,r,m$ as above and any finite ratio cap $K\ge1$.
Write $p_i=i/2+1$, $q_i=p_i+1$, $\epsilon=1-a$ and
$S=(tm)^{1/q_r}$. On the initial range let $x$ and $y$ be the
smallest and largest positive eigenvalues, respectively, and put
$\kappa=y/x$ and $J=tmD_1(C)/(1+2x)^2$.
In one update, the response $f_C(u)=D_1(R-cQ)$ with $R,Q$
as above has increasing numerator $m+(1-c)(1+2u)$ over a
product of two increasing linear factors. For $u>v>0$,
$1\le b(v)/b(u)\le f_C(v)/f_C(u)\le(u/v)^2$.
Hence $\log\kappa^+\le3\log\kappa$ in every step.
The diameter strictly shrinks when it is nonzero and $J\le1/2$, by
$(ub(u))'/a\ge1-tmD_1R^2$. It also shrinks when $y\le1/2$,
since $R+(1+m)Q-1\ge0$ there.

Choose
\begin{align*}
\beta&=(1+m)^{-\lceil(d-r)/2\rceil},&
c_K&=\frac{(7/8)^2\min(1,\beta p_r)}{2K(2+m)},\\
J_0&=(2c_K)^{-\lceil q_r\rceil},&
K'&=\big[K^3(3/2)^N(2J_0)^2\big]^3,
\end{align*}
where $N$ is the smallest nonnegative integer with
$(9/10)^N J_0\le1/2$. Suppose $a\ge7/8$, $c_K S\ge1$, and
$s_r/S\ge K'$. These conditions are ensured below.

When $y<s_r$, $C\preceq yP$ implies each positive-axis response is
at least $\ell_r(y)>\ell_r(s_r)$, so every positive variance
grows. For $y\le1/2$ this gain is uniformly above one, and the
ratio remains at most $K$ up to the first $y>1/2$. At that point
$x>1/(2K)$. A state with $y\ge s_r$ already satisfies $x\ge S$,
and any $x\ge S$ gives $J\le[S/(1+2x)]^{q_r}<1/2$.
Otherwise $y<s_r$, $x<S$, and $C\preceq KxP$ gives
\[
t f_C(u)\ge B(S/x)^{q_r},\qquad
B=\frac{\beta p_r}{[2K(2+m)]^{q_r}} .
\]
This follows from $\ell_r(Kx)\ge\beta p_r m
(1+m+2Kx)^{-q_r}$ and $2Kx>1$. For $z=x/S\le1$,
$z(1+Bz^{-q_r})^2\ge B^{1/q_r}$ by splitting at
$z=B^{1/q_r}$. Thus one step gives $x^+\ge c_KS$ and
$\kappa^+\le K^3$. If still $y<s_r$, it gives $J^+\le J_0$.

While $y<s_r$, $J>1/2$, and $x\ge c_KS$, the largest amplitude
multiplier is $b_*=b(x)$. Since $tf_C(x)\ge J/(1+m)>1/3$,
$b_*\ge7/6$. All positive variances grow, so the determinant
factor of this coordinate bounds
\begin{align*}
 J^+/J&\le\sqrt{(1+2x)/(1+2b_*^2x)}\\
 &\le\min\{\sqrt{54/67},\sqrt{3/2}/b_*\}.
\end{align*}
This uses $x\ge1$. Thus at most $N$ steps are needed to reach
$J\le1/2$, or the orbit reaches $y\ge s_r$ sooner. Along
edges whose successor stays in the same region,
$\kappa^+\le\kappa b_*^2\le(3/2)\kappa(J/J^+)^2$.
Telescoping with $J^+>1/2$ and using the cubic bound on the
last exit gives $\kappa\le K'$ throughout.

When $J\le1/2$ below $s_r$, growth keeps $J$ nonincreasing.
The region $y\ge s_r$ is forward invariant since the next value
of the old largest coordinate is at least the next value on its
equal-spectrum ray, which stays at or above $s_r$. At entry
$x\ge s_r/K'\ge S$, and the decreasing ratio keeps $J<1/2$
there. The positive eigenvalues remain bounded and bounded
away from zero. Below $s_r$ they increase and stay bounded;
above it, $x\ge y/K'$ makes all gains below one for large $y$,
while the gains have a finite global upper bound. Strict
diameter decrease on the closed safe region then forces all
cluster points to be equal-spectrum on the fixed range.
The ray convergence and open local basin proved above imply
convergence to $s_rP$.

For an explicit sufficient threshold, let
$L=(49m/60)^{\lceil q_d\rceil}/p_d$. Require
\begin{align*}
\epsilon&\le1/8,\qquad
\epsilon^{d+2}\le (L c_K^{\lceil q_r\rceil})^2,\\
\epsilon&\le\frac{7\beta p_r/8}{(2K'+1+m)^{\lceil q_r\rceil}} .
\end{align*}
Indeed, $s_d\ge49m/(120\epsilon)$ and
$\ell_d(s_d)\le p_dm(2s_d)^{-q_d}$ give
$tm\ge L\epsilon^{-p_d}$. Thus $c_KS\ge1$.
Also $\ell_r(s_r)\ge\beta p_r m(1+m+2s_r)^{-q_r}$
gives $2s_r/S\ge(\beta p_ra/\epsilon)^{1/q_r}-(1+m)/S$,
so the last bound ensures $s_r/S\ge K'$. This cutoff depends
on $d,r,m,K$ and is uniform in the initial scale.

%% file: t277_finite_sampling_proof.tex
\section{Covariance after one sampled update}
\label{app:finite-sampling}

\paragraph{Setup and metrics.}
Take the two-dimensional matched point from Sec.~\ref{app:matched-heat}, with $a_1=1/2$ and $a_2\in(0.87210403465418,0.87210403465419)$. Set $s_i=a_i^2/(1-a_i^2)$, $U=\operatorname{diag}(\sqrt{s_i})$ and $\Sigma_*=\operatorname{diag}(s_i+1)$. The heat and frequency covariances are $I$. Candidate and stopped target share two fresh standard Gaussian latents and $M$ iid standard Gaussian frequencies independent of the latents. Let $\widehat G$ be the sampled gradient after the factor-of-two mean correction and $\Sigma^+=(U-\alpha\widehat G)(U-\alpha\widehat G)^\top$ for an independent new action latent. The population map uses $t=2\alpha$. The uncorrected gradient is $\widehat G/2$ and gives the same set of updates after step rescaling.

For $\mathcal W(X)=\Sigma_*^{-1/2}X\Sigma_*^{-1/2}-I$, the minimum of $\|\mathcal W(\mathbb E[\Sigma^+\mid U])\|_{\rm op}$ over positive integers $M$ and fixed $\alpha\ge0$ occurs uniquely in $M$ at $145$, with value in $(2.23321,2.23323)\times10^{-6}$. For every such $M$ and $\alpha$, $\mathbb E[\|\mathcal W(\Sigma^+)\|_{\rm op}\mid U]>1/2000$.

\paragraph{Row moments.}
Write $D=Z_1-Z_2\sim\mathcal N(0,2I)$ and $w=1-e^{-\|\omega\|^2/2}$. At the snapshot the candidate-only derivative of the stopped loss is $w\nabla_U|\widehat\phi_U|^2$. Since $|\widehat\phi_U|^2=(1+\cos(\omega^\top UD))/2$, doubling gives the corrected single-frequency row
\[
 g_i=-w\omega_i\sin(\omega^\top UD)D^\top.
\]
Define $b_i=\mathbb E_D\|\mathbb E_\omega[g_i\mid D]\|^2$, $r_i=\mathbb E\|g_i\|^2$, and $c_i=r_i-b_i\ge0$. Conditional frequency pairing gives $b_i+c_i/M$ for the expected squared row norm of $\widehat G$. Its mean is $-2L(UU^\top)U$. Joint coordinate reflections make the expected covariance diagonal. With $\ell_i=L(UU^\top)_{ii}$, $A_i=4s_i\ell_i$, and $p=1/M$, the relative residual is
\begin{equation}
 e_i(\alpha,p)=\frac{A_i\alpha+(b_i+c_i p)\alpha^2-1}{s_i+1}.
 \label{eq:two-sample-residual}
\end{equation}
The difference from the covariance of the mean-gradient update is the positive semidefinite matrix $\alpha^2\mathbb E[(\widehat G-\mathbb E\widehat G)(\widehat G-\mathbb E\widehat G)^\top\mid U]$.

For $b_i$, the mean row conditional on $D$ has scalar factor $(UD)_i(e^{-\|UD\|^2/2}-e^{-\|UD\|^2/4}/4)$ up to sign. Integrating the squared row over $D$ gives
\begin{align*}
 b_i&=s_i[B_i(1)-B_i(3/4)/2+B_i(1/2)/16],\\
 B_i(\beta)&=(12/u_i^2+4/(u_i u_j))/\sqrt{u_i u_j},
\end{align*}
where $j\ne i$ and $u_k=1+4\beta s_k$. For $r_i$, the latent factor in $\|g_i\|^2$ is $\|D\|^2$. With $q=\|U^\top\omega\|^2$, the latent expectation of $\|D\|^2\sin^2(\omega^\top UD)$ is $2-(2-8q)e^{-4q}$ by the Gaussian characteristic function. Expanding $w^2$ gives
\begin{align*}
 r_i&=11/9-R_i(0)+2R_i(1/2)-R_i(1),\\
 R_i(\beta)&=\sqrt{v_i v_j}\,[2v_i-8(3s_iv_i^2+s_jv_iv_j)],
\end{align*}
where $v_k=(1+2\beta+8s_k)^{-1}$.

\paragraph{Expected-covariance optimum.}
Write $\Delta x=x_1-x_2$. If both residuals vanish, $\alpha>0$ and
\begin{align*}
 p&=(-\Delta A/\alpha-\Delta b)/\Delta c,\\
 1&=(A_1-c_1\Delta A/\Delta c)\alpha
 +(b_1-c_1\Delta b/\Delta c)\alpha^2.
\end{align*}
Throughout the stated $a_2$ interval $\Delta c<0$ and the quadratic coefficient is positive. The unique positive root gives $1/p\in(145.19,145.21)$, excluding exact matching at integer $M$.

The interval bounds give $c_i>0$. Both $e_i$ increase in $\alpha$ from negative to positive. The maximum absolute value is minimized at the unique step $\alpha(p)$ with $e_1+e_2=0$. This step decreases with $p$. Along it, the derivative of $e_1$ with respect to $p$ has the sign of $c_1A_2-c_2A_1+2\alpha(p)(c_1b_2-c_2b_1)$. The last coefficient is negative, so the sign can change only from negative to positive as $p$ increases. For $1\le M\le145$, $e_1<0$, so compare endpoints. At $M=1$ it is in $(-0.0060690,-0.0060689)$, and at $145$ it is in $(-2.23323,-2.23321)\times10^{-6}$. For $M\ge146$, $e_1>0$ and the derivative sign at $146$ is negative. Thus the minimum there is at $146$, with error in $(8.95155,8.95158)\times10^{-6}$. These intervals use rational interval substitution and outward square-root rounding on a $10^{-24}$ grid. At the two stated $a_2$ endpoints, $1/\ell_1-(a_2^{-1}-1)/\ell_2$ has signs $+$ and $-$.

\paragraph{Expected error of random updates.}
For $\alpha\le7/2$, the event $\|D\|\le0.09$ and $M^{-1}\sum_{\ell=1}^M\|\omega_\ell\|^2\le4$ has probability at least $(1-e^{-0.09^2/4})/2>10^{-3}$ by independence and Markov's inequality. On it, $|\sin x|\le|x|$, $\|U\|<9/5$, and $\sqrt{s_1}<29/50$ bound the updated first row norm by $29/50+(7/2)(9/5)(0.09)^2\,4=0.78412$. Its square is less than $2/3$, giving first-axis relative error greater than $1/2$. For $\alpha>7/2$, monotonicity in $\alpha$ and $c_1\ge0$ give $e_1(\alpha,p)\ge e_1(7/2,0)>1/50$. Jensen's inequality yields the expected norm bound in this case. Both results concern one plain parameter step at the fixed snapshot.

%% file: t277_all_cloud_proof.tex
\section{Expected covariance for finite shared clouds}
\label{app:all-clouds}

Keep the fixed population-matched snapshot, independent action latent, unit heat and standard Gaussian frequencies from Sec.~\ref{app:finite-sampling}. With $N$ fresh shared latents, multiply the visited gradient by $N/(N-1)$. For every finite $N\ge2$, no fixed nonnegative common step matches both axes of the expected covariance, for any positive integer frequency count $M$ or the population frequency integral. The expected per-update norm bound in Sec.~\ref{app:finite-sampling} concerns $N=2$.

\citet[Sec.~2.2]{briol2019mmd} use off-diagonal generator-gradient estimates against a fixed empirical MMD target. Nakano~\citep[Thm.~3.3(iii), Eq.~(6.5)]{nakano2026fourier} separates the $1/M$ frequency and $O(1/N)$ data variance terms of a scalar kernel interaction. The spectrum $2w\rho$ yields our population self-energy in that representation. Nakano samples the normalized kernel spectrum. Here the frequencies follow the Gaussian law $\rho$ and each term is multiplied by $w$, giving different finite-sample moments in general. The computations below concern the two parameter-gradient row moments and their effects on the common step.

\paragraph{Pair counts and moments.}
The corrected row is an average of the single-pair rows $g_i$ from Sec.~\ref{app:finite-sampling}. For a fixed unordered latent pair, a second pair is identical, overlaps in one latent, or is disjoint, with probabilities
\[
 u=\frac{2}{N(N-1)},\quad v=\frac{4(N-2)}{N(N-1)},\quad d=1-u-v.
\]
Denote the expected row inner products for those classes by $B_i,C_i,P_i$ after population frequency integration and by $R_i,S_i,T_i$ when the two rows use the same random frequency. Thus $B_i=b_i$, $R_i=r_i$ from Sec.~\ref{app:finite-sampling}, and $P_i=4s_i\ell_i^2$. Conditioning first on the cloud gives the expected squared row norm
\begin{align*}
 Q_i(p)&=uB_i+vC_i+dP_i\\
 &\quad+p[u(R_i-B_i)+v(S_i-C_i)+d(T_i-P_i)],
\end{align*}
where $p=1/M$ and the integral corresponds to $p=0$. Shared frequencies retain the disjoint-pair term $T_i-P_i$. Joint coordinate reflections give zero mean off-diagonal covariance, and the two axis matching equations are $A_i\alpha+Q_i(p)\alpha^2=1$.

For $C_i$, take $X=Z_1-Z_2$, $Y=Z_1-Z_3$. In each axis $k$, $(X_k,Y_k)$ has variances $2$ and covariance $1$. The conditional mean row is proportional to $X_iX^\top$ with the heat-weighted exponential factor in Sec.~\ref{app:finite-sampling}. Expand its two factors using exponents $\beta,\gamma\in\{1/2,1/4\}$ and corresponding coefficients $\lambda_{1/2}=1$, $\lambda_{1/4}=-1/4$. In axis $k$, the tilt by $e^{-s_k(\beta X_k^2+\gamma Y_k^2)}$ has precision
\[
 \Lambda_k=\begin{pmatrix}2/3+2\beta s_k&-1/3\\-1/3&2/3+2\gamma s_k\end{pmatrix},
\]
mass $m_k=(3\det\Lambda_k)^{-1/2}$ and covariance $\Lambda_k^{-1}$ with diagonal $v_{Xk},v_{Yk}$ and off-diagonal $c_k$. By Gaussian fourth moments, $C_i$ is the sum over $\beta,\gamma$ of
\[
 s_i\lambda_\beta\lambda_\gamma m_i m_j
 (v_{Xi}v_{Yi}+2c_i^2+c_i c_j),\qquad j\ne i.
\]
For $S_i$, with $q=\|U^\top\omega\|^2$, the latent expectation of the two sines times $X\cdot Y$ is $\big[(2+q)e^{-q}-(2-9q)e^{-3q}\big]/2$. This follows by taking the cosine difference for $X-Y$ and $X+Y$ and differentiating their joint Gaussian characteristic functions. For $T_i$, independent latent pairs at a fixed frequency give $4q e^{-2q}$ in place of this factor. To integrate both expressions against $w^2\omega_i^2$, define
\begin{align*}
 F_i(k,a,b)&=\mathbb E_\omega[w^2\omega_i^2(a+bq)e^{-kq}],\\
           &=\sum_{\beta}\lambda_\beta'
              \sqrt{v_i v_j}\,[a v_i+b(3s_i v_i^2+s_jv_iv_j)],
\end{align*}
with $\beta\in\{0,1/2,1\}$ and $\lambda_\beta'=1,-2,1$ in that order and $v_\ell=(1+2\beta+2ks_\ell)^{-1}$ for $\ell=i,j$. Then $S_i=[F_i(1,2,1)-F_i(3,2,-9)]/2$ and $T_i=F_i(2,0,4)$.

\paragraph{Ruling out a shared step.}
At the population matching step $\alpha_*$, put $f_i=P_i\alpha_*^2=(1-a_i)/(1+a_i)$, so $f_1>f_2>0$. Write $\Delta_i=Q_i(p)-P_i$. Rational substitution gives positive entries for $B-P$, $C-P$, $R-B$, $S-C$ and $T-P$. Thus $\Delta_i>0$ for finite $N$ and $p\in[0,1]$. Any matching step has $x=\alpha/\alpha_*\in(0,1)$. Substituting $A_i\alpha_*+f_i=1$ into the two equations yields
\[
 \frac{\Delta_1}{\Delta_2}
 =\frac{1+f_1x}{1+f_2x}<K,\qquad K=\frac{1+f_1}{1+f_2}.
\]
Set $L(h)=h_1-Kh_2$. Rational substitution over the $a_2$ interval in Sec.~\ref{app:finite-sampling} gives $L(C-P),L(S-C),L(T-P)>0$ and
\begin{align*}
 L(B-P)+4L(C-P)&>0.00276,\\
 L(R-B)+4L(S-C)&>0.07126.
\end{align*}
Thus for $N\ge4$, $v/u\ge4$ yields $L(\Delta)>0$, which contradicts the required ratio. For $N=3$, $u=1/3$, $v=2/3$, and $d=0$. Put $b_i'=Q_i(0)$, $c_i'=Q_i(1)-Q_i(0)$ and $\delta z=z_1-z_2$. Here $\delta c'>0.06227$. Eliminating $p$ gives the quadratic
\[
 (b_1'-c_1'\delta b'/\delta c')\alpha^2
 +(A_1-c_1'\delta A/\delta c')\alpha-1=0 .
\]
Its discriminant lies in $(-0.01700,-0.01698)$. These two exclusions cover all real $p\in[0,1]$. For $N=2$, Sec.~\ref{app:finite-sampling} excludes $p=0$ and all positive integer counts $M$. The same ratio argument also gives a positive optimum as $N\to\infty$ with any fixed finite $M$, since $\Delta_i\to p(T_i-P_i)$.

\paragraph{Size of the optimized error.}
Let $H_i=s_i+1$, $e_i=(A_i\alpha+Q_i(p)\alpha^2-1)/H_i$, and $k_i=(A_i+2P_i\alpha_*)/H_i$. As $N,M$ jointly increase,
\[
 \Delta_i=4(C_i-P_i)/N+(T_i-P_i)/M+O((N^{-1}+M^{-1})^2).
\]
For a perturbation direction $h$ of $\Delta$, implicit differentiation of the balancing equation $e_1+e_2=0$ gives the first-axis residual derivative
\[
 \alpha_*^2\frac{k_2h_1/H_1-k_1h_2/H_2}{k_1+k_2}.
\]
It has the sign of $L(h)$. Both first-order directions give positive derivatives, so the optimized norm is the positive first-axis residual near the joint limit. Its expansion is
\[
 c_N/N+c_M/M+O((N^{-1}+M^{-1})^2),
\]
with $c_N\in(0.02054639,0.02054641)$ and $c_M\in(0.25107330,0.25107331)$. The bounds follow by rational interval substitution with outward square-root rounding as in Sec.~\ref{app:finite-sampling}. Solving the balancing equation at $(N,M)=(32,64)$ and $(2048,128)$ yields errors of about $0.4580\%$ and $0.1943\%$. These counts are from the MuJoCo and toy settings of DriftSpread~\citep[Appendix~E]{luo2026drift}; all other quantities here are from the fixed theoretical snapshot. Both conclusions concern one plain update and unit frequency covariance.

\paragraph{A matched snapshot at the default scale.}
DriftSpread sets the product of heat variance $h$ and frequency variance $\sigma_\omega^2$ to $m=1/d$ \citep[Eq.~(30)]{luo2026drift}. Multiplying the action factor by $\sigma_\omega$ gives standard Gaussian frequencies, heat $mI$, and multiplies the parameter step by $\sigma_\omega^2$. Set $m=1/2$, $a_1=3/5$, $s_i=ma_i^2/(1-a_i^2)$, and $\Sigma_*=\operatorname{diag}(s_i+m)$. With $z_j(q)=q+2s_j$, write
\[
 J_i(q)=\frac{1}{z_i(q)\sqrt{z_1(q)z_2(q)}},\quad
 \ell_i=J_i(1)-J_i(1+m).
\]
The difference $(a_1^{-1}-1)/\ell_1-(a_2^{-1}-1)/\ell_2$ has signs $+$ and $-$ at $a_2=0.95743540424347$ and $0.95743540424348$. Fix a root in that interval. The matched population update is locally attracting by Sec.~E.

For $B_i,C_i$, the mean row conditional on the latent difference has exponential factor
$e^{-q_D/2}-(1+m)^{-2}e^{-q_D/[2(1+m)]}$, where $q_D=\|UD\|^2$. Use these exponents and coefficients in the latent tilts above. For $R_i,S_i,T_i$, the conditional latent moments are the same functions of $q=\|U^\top\omega\|^2$, and $w(\omega)=1-e^{-m\|\omega\|^2/2}$ gives the exponents of $w^2$ as $0,m/2,m$ with coefficients $1,-2,1$. The matching equations are now $A_i\alpha+Q_i(p)\alpha^2=m$. With $f_i=P_i\alpha_*^2/m=(1-a_i)/(1+a_i)$, the same ratio test applies with $K=(1+a_2)/(1+a_1)$.

Rational interval substitution over the root bracket gives positive entries for $B-P$, $C-P$, $R-B$, $S-C$ and $T-P$. It gives $L(B-P),L(C-P),L(S-C),L(T-P)>0$ and $L(R-B)+4L(S-C)>0.01479$. Thus $N\ge4$ excludes every $p\in[0,1]$. For $N=2,3$, the difference $c_1'-c_2'$ is nonzero. At $N=3$, eliminating $p$ gives a quadratic with constant term $-m$ and discriminant in $(-0.01470,-0.01469)$. At $N=2$, its positive quadratic coefficient gives a unique positive step and a continuous count $1/p\in(25.47,25.48)$, excluding $p=0$ and every positive integer count. The same ratio test gives a positive limiting error at fixed finite $M$ as $N$ grows.

Balancing the relative residuals $(A_i\alpha+Q_i(p)\alpha^2-m)/(s_i+m)$ gives minimum errors of about $0.2310\%$ at $(N,M)=(32,64)$ and $0.0981\%$ at $(2048,128)$. These use the same sample counts as above and the rematched default-scale snapshot. The two scales use different Drift spectra and snapshots, so the values cannot isolate a bandwidth effect. The default-scale result concerns expected covariance after one fixed step at the target. The $N=2$ per-update error bound in Sec.~\ref{app:finite-sampling} uses the unit-scale snapshot.

%% file: t277_ring_endpoint_sensitivity.tex
\section{Sensitivity of retained ring endpoints}
\label{app:ring-sensitivity}

We check all 18 recorded cycle-400 endpoints, with three fixed seeds per arm.

\paragraph{Action-sampling uncertainty in radial KS.}
For each fixed trained actor, model the final evaluation as $n=4096$ iid latent draws. Let $F$ be the CDF of squared output radii for a fresh latent and $\widehat F_n$ the empirical CDF of the final output radii squared. The analytic Boltzmann radial CDF $G$ is fixed. The reported one-sample radial KS estimates $d=\|F-G\|_\infty$. The reverse triangle inequality gives
\[
\big|\|\widehat F_n-G\|_\infty-d\big|
\leq \|\widehat F_n-F\|_\infty .
\]
The DKW--Massart bound \cite{massart1990dkw} gives a simultaneous 95\% radius over all 18 fixed endpoints of
\[
\epsilon=\sqrt{\frac{\log(2\cdot18/0.05)}{2\cdot4096}}.
\]
The union bound allows shared latent draws across arms. The radius for each paired difference is $2\epsilon$, less than $0.0566791411$. The table gives the outer envelope of the three intervals for each comparison. Each interval uses the corresponding retained numerical KS values. The uncertainty is from drawing actions for fixed trained actors. Any inference across training runs still has three paired seeds.

\begin{center}
\small
\begin{tabular}{@{}lrr@{}}
\toprule
Contrast & Smallest lower & Largest upper \\
\midrule
AP minus AS & $0.07220$ & $0.19613$ \\
AD minus AS & $0.20738$ & $0.36026$ \\
AZ minus AS & $0.22714$ & $0.35949$ \\
D0 minus S1 & $-0.05520$ & $0.05866$ \\
AZ minus AD & $-0.05745$ & $0.09482$ \\
\bottomrule
\end{tabular}
\end{center}
For D0 versus S1 and AZ versus AD, every seed's interval includes zero. This bound leaves their population radial ordering unresolved at those fixed endpoints.

\paragraph{Sensitivity to the CF estimator.}
Use the recorded 256 frequencies, $n=4096$ generated actions per arm, and the same $n$ reference actions for both arms of a pair. Write $X_i$ for arm $i$'s empirical CF and $T$ for the empirical reference CF. The score is $V_i=\|X_i-T\|^2$ with $\|x\|^2=\sum_j|x_j|^2/256$. Applying the within-cloud off-diagonal estimator with all cross terms retained \citep[Eq.~(3)]{gretton2012kernel} gives
\[
U_i=V_i-\frac{(1-\|X_i\|^2)+(1-\|T\|^2)}{n-1}.
\]
For two arms the reference correction cancels. The remaining difference obeys
\begin{align*}
&\left|U_A-U_B-\frac{n}{n-1}(V_A-V_B)\right|\\
&\hspace{1em}\leq
\frac{2\|T\|(\sqrt{V_A}+\sqrt{V_B})}{n-1}.
\end{align*}
All three seeds retain the negative signs for AS minus AP, AS minus AZ, and S1 minus D0. The largest upper bounds for those contrasts are, respectively, $-0.00236596$, $-0.00707292$, and $-0.00006407$, rounded toward zero. The small S1--D0 contrast uses the reference CF norm from the follow-up arrays with the same sealed fixture generator, seed, and configuration. The original NR1 final samples are unavailable for a direct point recomputation. These bounds concern the observed finite-sample scores at the recorded frequencies.

\paragraph{Other archived evaluations.}
Validation (512 actions, 64 frequencies) and final evaluation (4096, 256) use separate draws. At cycle 400 both scores favor AS over AP and S1 over D0 in every seed in both evaluations. Matching 2--400 optimizer calls pairs S1 at cycle $j$ with D0 at $2j$. Both validation scores favor D0 at all 200 such checkpoints per seed. At equal cycles both scores favor S1 at all 400 checkpoints per seed. At equal call counts D0 takes twice as many Drift steps, and per-call costs can differ.

On 600 display actions per endpoint, both CF estimators use the final reference and frequencies. CF and radial KS agree with the final signs for AS versus AP, AD, and AZ and for S1 versus D0. At seed 0, AZ minus AD radial KS reverses from $-.000771$ to $+.013297$. These draws use the same actors.

\paragraph{First-cycle fixed-target replay.}
CPU replay matches archived first-cycle scalars within $1.22\times10^{-14}$. At the common post-Drift target, AZ lowers the loss from AD by $1.24$--$3.57$, and AS lowers it from AZ by another $.16$--$.65$, in units of $10^{-6}$ across all three seeds. AS's fixed-target loss is below AP's for one seed. AS has higher validation CF than AP at cycle 1 and lower CF at cycle 400 in every seed on the same draws. The archived runs rebuild the target each cycle.

\paragraph{Fitting a single frozen heat target.}\label{app:ring-frozen-target}
For each of three prespecified seeds, we take one shared Drift update and start all Spread arms from its output $f_0$. The arms share a frozen heat target and the same training samples. S1 takes one step of $.025$, S8 takes eight steps of $.025$, and S8-budget takes eight steps of $.003125$. Thus S1 and S8-budget both have cumulative scalar step size $.025$. For two independent 4,096-latent holdouts, let $r_1$ and $r_2$ be the empirical characteristic-function residuals relative to heat-transformed $f_0$, using the same latents within each holdout. The fit score is the mean over 256 shared frequencies of $\operatorname{Re}(r_1\overline{r_2})$. At each frequency, independent residuals with a common expectation give an unbiased cross-product for the squared modulus of that expectation. A realized value may be negative.

\begin{figure*}[t]
\centering
\includegraphics[width=.88\textwidth]{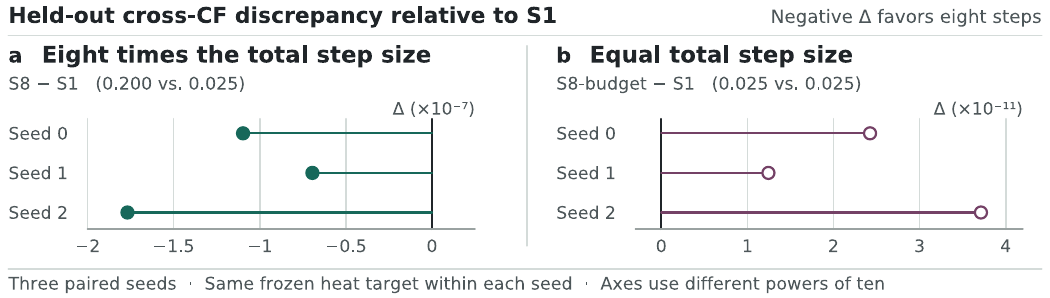}
\caption{\textbf{The Ring comparison changes sign when the total step size is matched.}
Each point is one seed's held-out cross-CF difference from S1. Negative values favor the eight-step arm.
(a) The step size is $.025$ in both arms, giving cumulative sizes $.200$ and $.025$.
(b) Both arms sum to $.025$. The panels use different powers of ten. Both use the primary population heat target.}
\label{fig:ring-same-target-control}
\end{figure*}
At eight times the total step size, S8 lowers the score in all three pairs (Fig.~\ref{fig:ring-same-target-control}). At the same cumulative step size, all three S8-budget differences are positive and of order $10^{-11}$. These fixed-seed comparisons are descriptive and leave statistical equivalence open. Across seeds, we record 54 optimizer updates (3 shared Drift and 51 Spread) and zero evaluation updates. On one logical CPU, the summed Spread update windows per seed span $23.70$--$26.61$ ms for S1, $191.49$--$195.70$ ms for S8, and $190.39$--$192.73$ ms for S8-budget. Each window runs from just before the forward pass through the post-update checksums, including logging within the window. Endpoint scoring is timed separately. All endpoints are taken at the specified update counts.

\paragraph{Post-hoc sensitivity to the evaluation target.}
We rescore the same endpoints and holdout samples, using the fixed fitted-cloud heat target in place of the population heat target used for the primary score. Table~\ref{tab:ring-fit-anchor} reports the comparison at equal cumulative step size. The larger-total comparison also changes sign for seeds 0 and 1. Standard errors quantify Monte Carlo evaluation noise conditional on the trained endpoints under the iid latent and frequency sampling model. There are three paired training seeds and no prespecified equivalence margin.

\par\smallskip\noindent\begin{minipage}{\columnwidth}
\expandafter\def\csname @captype\endcsname{table}
\centering\small
\setlength{\tabcolsep}{3pt}
\caption{Equal-total Ring sensitivity. Differences are eight steps minus one, in units of $10^{-11}$. SE is estimated evaluation standard error.}
\label{tab:ring-fit-anchor}
\begin{tabular}{@{}crrrr@{}}
\toprule
Seed & Fit loss & Primary & Fitted-cloud & SE (primary / fitted)\\
\midrule
0 & $+2.707$ & $+2.425$ & $-1.751$ & $0.487/2.188$\\
1 & $+1.527$ & $+1.245$ & $-0.268$ & $0.318/1.215$\\
2 & $+5.151$ & $+3.713$ & $+3.188$ & $0.628/3.071$\\
\bottomrule
\end{tabular}
\end{minipage}\par\smallskip

At equal cumulative step size with the fitted-cloud target, replacing only the fit frequencies preserves all three signs. Replacing only the fit latents changes the signs for seeds 0 and 2. Replacing both changes them for seeds 0 and 1. If $r_i$ is the post-Drift CF residual to the evaluation target and $d_i$ the change induced by fitting on holdout replicate $i$, the score change is the frequency mean of $\operatorname{Re}(d_1\overline{r_2}+r_1\overline{d_2}+d_1\overline{d_2})$. The two target choices share the same displacement term. Across the fit and both holdout readings, the quadratic contribution is below $0.97\%$ of the magnitude of the linear contribution at equal cumulative step size and below $2.20\%$ when eight steps use the larger total. The observed sign reversals arise from the alignment with the evaluation residual in these fixed-endpoint comparisons.

%% file: t309_frozen_diagnostics.tex
\subsection{Frozen-budget Ring diagnostic}
\label{app:t309-ring}
We ran a one-round diagnostic with the analytic Ring critic and a frozen population heat target. For each of 48 confirmation seeds (2800--2847), one update of size $.025$ and eight updates of size $.003125$ shared the same post-Drift actor, target, and fit samples. The held-out cross-CF score takes the frequency mean of the real cross product of residuals from two independent latent replicas with a common frequency bank. Write $E_{8,s}-E_{1,s}$ for the paired score difference at seed $s$. Positive values indicate higher error for eight updates.

\begin{figure*}[t]
\centering
\includegraphics[width=.86\textwidth]{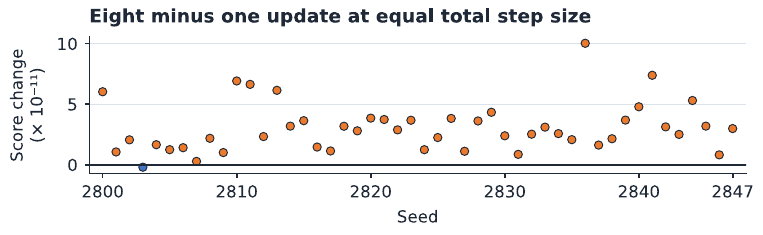}
\caption{\textbf{At equal total step size, eight steps increased held-out discrepancy in 47 of 48 Ring pairs.} Each point compares two fits from the same post-Drift actor. The vertical axis shows the difference in cross-CF scores on the population heat target, in units of $10^{-11}$. The small absolute scale limits the practical interpretation.}
\label{fig:ring48}
\end{figure*}
All 48 pairs completed (Fig.~\ref{fig:ring48}). In the original score units the mean difference was $+3.032\times10^{-11}$ (sample SD $2.022\times10^{-11}$). There were 47 positive differences, one negative, and zero ties. Across 20,000 resamples of whole seed pairs, the 2.5th and 97.5th percentiles of the resampled means were $2.486\times10^{-11}$ and $3.613\times10^{-11}$. These percentiles describe the dispersion of the resampled means for these runs. Mean CPU-host fitting wall times were $4.871$ and $37.812$ ms at the respective one- and eight-update endpoints. Timing included cloning, optimizer setup, and the updates. It excluded target construction and scoring.

The matched comparison above uses SGD at total $.025$. A separate one-step Adam control used rate $.001$ selected on 12 disjoint development seeds using the training CF score. In a secondary SGD comparison at total $.200$ (eight steps of $.025$ versus one of $.200$), the same 48 confirmation seeds gave 47 positive differences against the population target and 35 against the fitted cloud, with means $1.876\times10^{-9}$ and $2.015\times10^{-9}$, respectively.

\paragraph{Fitted-cloud rescoring of the 48 pairs.}
Rescoring the 48 endpoint pairs at total $.025$ against the fitted-cloud heat target gave 35 positive and 13 negative differences, with mean $+3.249\times10^{-11}$. The sign reversal in two of the three earlier seeds (Table~\ref{tab:ring-fit-anchor}) therefore does not become a negative average at 48 seeds, and the sign under the primary score is not invariant to the evaluation target. Relative to the across-seed variation of the score within one configuration, the mean primary difference is about $6.9\times10^{-6}$; the paired effect is consistent in direction but negligible in size. Pure evaluation noise was not measured separately.

\subsection{Four-round Gaussian diagnostic with resampling}
\label{app:t309-gaussian}
We followed the two schedules in Appendix~E.1 in the fixed seven-dimensional Gaussian factor model. The three random cells used analytic latents with 64 frequencies, 32 latents with analytic frequencies, or 32 latents with 64 frequencies. Each used the same 64 seed IDs (10000--10063). A separate analytic population run was deterministic. Within each round, the applicable random arrays were shared across schedules, target rules, and reference and perturbed trajectories. Rounds used fresh arrays and carried forward their fitted factors. The perturbed trajectory started with a $+10^{-6}$ shift in the low-axis factor.

The primary comparison used 32 latents and 64 frequencies with target rebuilding at round four. For each schedule $X$, let $d_X$ be the Frobenius distance between its two output covariances divided by their initial distance. The paired natural-log difference $\log d_B-\log d_A$ was positive for all 64 seeds, with no missing, tied, or precision-censored pairs. Its median was $3.477991$. The prespecified rank interval from the 24th lower endpoint to the 41st upper endpoint was $[3.020904,3.768210]$ under the numerical sensitivity rule, with nominal continuous-distribution coverage $96.723\%$. The observed positive fraction was $64/64$, giving a missing-outcome bound of $[1,1]$ for these 64 runs. Reference-trajectory covariance drift from the initial anchor had median $0.235641$ for A and $0.375274$ for B. The reference trajectories move. The comparison therefore measures sensitivity over four rounds.

\paragraph{Latent and frequency counts.}
We repeated the four-round comparison for $N\in\{8,32,128,512\}$ latents and $M\in\{64,256\}$ frequencies, each with 64 paired seeds and no missing or censored pairs. Table~\ref{tab:finite-nm} reports the mean paired difference $\log d_B-\log d_A$ with 95\% bootstrap intervals over seed pairs. Under rebuilding the gap decreases with $N$ at both $M$, and one seed reverses at $N=128$, $M=256$. Under locking the gap is also positive and of comparable or larger size, especially at $N=512$, $M=256$. These finite-horizon measurements along moving reference trajectories therefore do not isolate target rebuilding as the cause of the finite-sample separation; that attribution rests on the population fixed-point analysis of Theorem~\ref{thm:separation} and Appendix~L. Rerunning the original 64-seed cell reproduced its gains to within $8.7\times10^{-9}$ relative error.

\begin{table}[ht]
\centering\small\setlength{\tabcolsep}{4pt}
\caption{Mean fourth-round $\log d_B-\log d_A$ (95\% bootstrap CI; positive/negative of 64 pairs).}
\label{tab:finite-nm}
\begin{tabular}{rrcc}
\toprule
$N$ & $M$ & rebuilt & locked\\
\midrule
8 & 64 & 4.20 [3.88, 4.51]; 64/0 & 4.11 [3.70, 4.51]; 64/0\\
8 & 256 & 3.17 [2.85, 3.49]; 64/0 & 2.71 [2.38, 3.05]; 62/2\\
32 & 64 & 3.41 [3.18, 3.65]; 64/0 & 3.15 [2.84, 3.45]; 63/1\\
32 & 256 & 2.45 [2.23, 2.66]; 64/0 & 2.68 [2.45, 2.90]; 64/0\\
128 & 64 & 2.27 [2.09, 2.46]; 64/0 & 2.87 [2.65, 3.08]; 64/0\\
128 & 256 & 1.62 [1.45, 1.78]; 63/1 & 2.42 [2.21, 2.64]; 64/0\\
512 & 64 & 1.88 [1.70, 2.06]; 64/0 & 2.44 [2.17, 2.72]; 63/1\\
512 & 256 & 1.50 [1.32, 1.68]; 64/0 & 3.55 [3.30, 3.80]; 64/0\\
\bottomrule
\end{tabular}
\end{table}

\subsection{Random-direction sensitivity probe}
\label{app:t309-probe}
We linearized the population round map of each schedule at its fixed point by central differences and applied it to random unit symmetric directions in the Frobenius norm: 256 directions per seed, 10 seeds, and step sizes $\epsilon\in\{10^{-7},10^{-6}\}$, with identical results to four digits. At $\epsilon=10^{-6}$, the per-seed maximum one-round amplification had mean $0.631$ (95\% $t$ interval $[0.588,0.675]$) for A and $3.446$ ($[3.317,3.576]$) for B; the paired difference was $2.815$ ($[2.697,2.933]$), positive for all 10 seeds (two-sided sign test $p=0.00195$). The numerical Jacobians have spectral radii $0.810792$ and $5.700069$, inside the certified intervals of Theorem~\ref{thm:separation}.

The probe has two limits. First, the operator norm of the Jacobian of A is $1.164$ although its spectral radius is $0.811$: a locally attracting fit can amplify some direction in one round, so a one-round threshold above one does not certify asymptotic instability. Second, random directions can miss the most amplified direction, as the per-seed maxima for A ($<1$) show. The probe separates these two Gaussian schedules empirically; we have not validated it as an early-warning signal in reinforcement-learning training.

%% file: t277_joint_finite_rank.tex
\section{Jointly sampled Spread steps and rank}
\label{app:joint-finite-rank}

Consider one stopped-target Spread step at a direct Euclidean factor $U\in\mathbb R^{p\times q}$, with action $Uz$ and fixed Gaussian heat weight $w(\omega)=1-e^{-c\|\omega\|^2}$ for $c>0$. Use $N\ge2$ shared latent samples and $M\ge1$ frequencies. Let the joint sample vector have a Lebesgue density. The positive optimizer step $\epsilon$ is fixed before the draw.

\paragraph{Exact one-step rank.}
If $r=\operatorname{rank}U>0$, the new rank is almost surely
\[
 r+k,\qquad k=\min(p-r,q-r,M,N-1).
\]
This includes the case of an initially full-rank factor. The zero factor is absorbing, and a single latent gives zero Spread gradient. For an iid cloud, the positive mean-correction multiplier $N/(N-1)$ only rescales the step in this rank result.

With $x_{ij}=z_i-z_j$, write $U_+=U+\epsilon E$. The visited derivative of the stopped CF loss gives the negative gradient
\[
 E=\frac{2}{MN^2}\sum_{m=1}^M\sum_{i<j}
 w(\omega_m)\sin(\omega_m^\top Ux_{ij})
 \,\omega_m x_{ij}^{\top}.
\]
The frequencies bound the column-space dimension of $E$ by $M$. All sample differences lie in a span of dimension at most $N-1$, giving the row-space bound. The rank upper bound follows by subadditivity and the matrix dimensions.

To attain the bound for $k>0$, put $U$ in singular-value coordinates and choose its first nonzero singular value $s$. Choose $k$ nonzero latents $z_j=a_j e_1+e_{r+j}$ with $a_j=3^{j-1}$, and set the others to zero. Choose $k$ nonzero frequencies $\omega_\ell=(t_\ell/s)e_1+e_{r+\ell}$ and set the others to zero. The unit vectors belong to the corresponding left or right spaces. In the right null coordinates, the pair sum at a frequency has entries
\[
 f_j(t)=(N-k)\sin(ta_j)+\sum_{i\ne j}\sin(t(a_j-a_i)).
\]
Differences of distinct powers of three are never powers of three. The sine at frequency $a_j$ thus has a nonzero coefficient only in $f_j$. Linear independence gives points $t_\ell$ with $[f_j(t_\ell)]_{\ell j}$ invertible. On the first active axis and the selected null axes, the updated minor factors into columns $[e_1,\omega_1,\ldots,\omega_k]$ and a row matrix. The column determinant is 1. The row matrix has first row $(s,0,\ldots,0)$, and its lower-right block is $[f_j(t_\ell)]_{\ell j}$ scaled by positive row weights. The other active coordinates are unchanged. The resulting $(r+k)$-minor is a nonzero real-analytic function of the joint sample, so its zero set has Lebesgue measure zero~\cite{mityagin2015zero}. When $k=0$ and $U$ has full possible rank, all-zero frequencies witness a nonzero initial minor.

With exact isotropic Gaussian frequency integration and a finite latent cloud, the conditional vector integral for a fixed difference $x$ is parallel to $Ux$ by rotation symmetry. The update then stays in the original column space. With exact standard Gaussian latent integration and finite frequencies, the integrated row factor is proportional to $\omega^\top U$, so the original row space contains the update. In a bank of equally weighted antithetic pairs, the two terms agree and the average equals the average over the base frequencies.

\paragraph{Magnitude of the new directions.}
For the remainder assume $0<r<\min(p,q)$. Fix a generic draw and split $E$ into active and null blocks in the SVD coordinates. The same minor construction shows that $E_{22}$, the block between the two null spaces, has rank $k$ almost surely. The generic first-order truncated SVD residual is the projection onto these two null spaces~\citep[Cor.~2]{vu2021perturbation}. To see the scale of each tail singular value, write $A_\epsilon=S+\epsilon E_{11}$ for the active block. Near-identity left and right triangular transforms give a block-diagonal factor with active block $A_\epsilon$ and null block
\[
 \epsilon E_{22}-\epsilon^2 E_{21}A_\epsilon^{-1}E_{12}.
\]
Their norms and inverse norms are $1+O(\epsilon)$. The singular-value perturbation bound gives
$\sigma_{r+j}(U_+)=\epsilon\sigma_j(E_{22})+O(\epsilon^2)$
for $1\le j\le k$. Independent evaluation latents of covariance $I_q$ have conditional output covariance $U_+U_+^\top$. Its new eigenvalues thus have leading terms $\epsilon^2\sigma_j(E_{22})^2$.

\paragraph{Expected tail energy under Gaussian sampling.}
Now take independent iid standard Gaussian latent and frequency samples in their respective spaces. For a left null frequency coordinate $\omega_0$ and $q_\omega=\|U^\top\omega\|^2$, let
\begin{align*}
 A&=\tfrac12\mathbb E_\omega[\omega_0^2 w^2(1-e^{-4q_\omega})],\\
 B&=\tfrac12\mathbb E_\omega[\omega_0^2 w^2(e^{-q_\omega}-e^{-3q_\omega})].
\end{align*}
Let $T_\epsilon=\sum_{j>r}\sigma_j(U+\epsilon E)^2$ be the energy beyond the original rank. Then
\begin{align*}
 \lim_{\epsilon\downarrow0}\frac{\mathbb E T_\epsilon}{\epsilon^2}
  &=\mathbb E\|E_{22}\|_F^2,\\
 \mathbb E\|E_{22}\|_F^2
  &=\frac{4(p-r)(q-r)(N-1)}{MN^3}[A+(N-2)B].
\end{align*}
The pointwise limit follows from the null block. The rank-$r$ approximation by $U$ bounds the scaled tail energy by $\|E\|_F^2$, which is integrable under the stated laws. For each null entry and fixed frequency, the right null latent coordinates are independent of the phases $\alpha_i=\omega^\top Uz_i$. Their conditional second moment in the pair sum is $\sum_i g_i^2$, with $g_i=\sum_{j\ne i}\sin(\alpha_i-\alpha_j)$. Since the phases are iid $\mathcal N(0,q_\omega)$, the squared sine and distinct-neighbor product give the factors in $A$ and $B$, respectively. Cross-frequency terms vanish by reflecting the relevant left null coordinate of one frequency. That reflection preserves its phases and heat weight even with a shared latent cloud. All $(p-r)(q-r)$ null entries have this second moment.

For fixed nonzero $U$, the small-step coefficient is asymptotic to $4(p-r)(q-r)B/(MN)$ as $N$ increases. This limit takes the optimizer step to zero first. The tail is computed for each realized factor before averaging and describes algebraic directions and their local scale. Thresholded rank, long-run covariance, and task returns require separate evidence.

%% file: t277_fixed_features_visual.tex
\section{Fixed feature clouds and shared action heads}
\label{app:fixed-feature-visual}

Section~\ref{app:joint-finite-rank} analyzes a joint draw of the cloud and the frequencies. Here the cloud is fixed before frequencies are drawn. At one context, let $U\in\mathbb R^{p\times q}$ act on each of $T$ feature rows of each of $N\ge2$ chunks. This direct Euclidean head shares $U$ across time. Any fixed common offset cancels in pair differences. The $M$ chunk frequencies have a joint Lebesgue density. The heat multiplier is $\exp(-c\|\Omega_m\|_F^2)$ with $c>0$, and the positive gradient step $h$ is fixed.

\paragraph{Exact rank with time sharing.}
Write the initial rank-$r$ head in singular-value coordinates with invertible active block $S$. For a pair difference $X_e$ in feature space, split its columns into active and right null parts $[X_{e,1},X_{e,0}]$. Split each $T\times p$ frequency as $[A_m,B_m]$ into active and left null coordinates. Define
\[
 G_m(A_m)=\frac{2}{N^2}\sum_e
 \sin(\langle A_m,X_{e,1}S^\top\rangle_F)X_e.
\]
The sum is over unordered sample pairs. Stack the responses vertically as $[G_1,G_0]$, where the subscripts denote active and right null columns. Put $D_M=\max_{A_1,\ldots,A_M}\operatorname{rank}G_0$. For $r>0$, the updated rank is almost surely $r+k$ with $k=\min(p-r,D_M)$. The negative gradient block between the two null spaces also has rank $k$. At $r=0$ all pair phases vanish and the update is zero.

To prove this, stack $A_m$ and $B_m$ as $A$ and $B$. Differentiation gives $E=[A,B]^\top W[G_1,G_0]$, where $W$ has diagonal blocks $(1-\exp(-c\|\Omega_m\|_F^2))I_T/M$. The last $q-r$ columns give the upper bounds. For $k>0$, choose $A$ attaining $D_M$, with each $A_m\ne0$ and $C=S+hA^\top WG_1$ invertible at $B=0$. Each condition holds on an open dense set by a nonzero analytic minor or determinant. For $C$, take $A=0$ to witness nonvanishing. At the selected $A$, set $B=tB_*$. The Schur complement of $C$ is $hB^\top K G_0$, with
\[
 K=W(I+hG_1S^{-1}A^\top W)^{-1}.
\]
At $t=0$, $W$ and $K$ are invertible. Select $B_*$ so that $B_*^\top K(0)G_0$ has rank $k$. A nonzero minor persists for small $t\ne0$. This witnesses a nonzero $(r+k)$-minor of $U+hE$. The same argument with $W(0)$ gives a $k$-minor for $E_{22}=B^\top WG_0$. Analytic zero sets are Lebesgue-null~\cite{mityagin2015zero}. For $k=0$, all-zero frequencies witness the original nonzero rank-$r$ minor.

Let $d$ be the dimension spanned by all right null response rows as the active frequency varies. Then $D_M\le\min(MT,d)$, with equality to $d$ for $M\ge d$ by selecting successive responses that contribute a new row direction. The time bound can be strict. With $T=2$, $U=\operatorname{diag}(1,0,0)$, and first-time feature rows $0,(1,1,0),(3,0,1)$, let the second-time rows be twice the first. Every frequency gives proportional time responses, while the distinct nonzero absolute phase differences $1,2,3$ give $d=2$. Thus $D_1=1$ and $D_2=2$. Conversely, a two-sample cloud with difference rows $e_1+e_2$ and $e_1+e_3$ gives $D_1=2$ for the same head. More generally, with two chunks each response is a scalar times their common feature difference. If the active difference is nonzero, $D_M=\operatorname{rank}(X_{e,0})$ for every $M\ge1$. If the active difference vanishes, $D_M=0$.

\paragraph{Single-vector reduction.}
For $T=1$, group nonzero action differences $Ux_e$ by sign, using one representative $v$ per class. Let $b_v$ be the signed sum of feature differences in that class and let $P_0$ project onto $\ker U$. The response has the form $\sum_v\sin(a^\top v)P_0b_v$ up to the common normalization. Along a direction with distinct, nonzero absolute projections of the $v$'s, these sine functions are linearly independent. Hence $D_M=\min(M,\dim\operatorname{span}\{P_0b_v\})$. For example, the four points $0,(1,1,0),(1,-1,0),(2,0,1)$ have raw differences with a two-dimensional right null projection at $U=\operatorname{diag}(1,0,0)$. The two signed groups project to collinear vectors, so one step adds only one direction for any $M\ge1$ almost surely.

\paragraph{Fitting coordinates and action selection.}
DriftSpread reports fitting before an affine tanh action map and
critic selection from ten candidates in MuJoCo
\citep[Appendices~E.2--E.3]{luo2026drift}. For distinct $a_i>0$ and standard Gaussian $Z$, $U_i=a_iZ$
has rank-one covariance, but $Y_i=\tanh(U_i)$ has full covariance
rank. A constant $v^\top Y$ must hold for all $z$ by continuity
and full support. Taking $z=0$ and $z\to\infty$ forces zero
constant and $\sum_i v_i=0$. The smallest remaining $a_i$ then
contributes the slowest tail, $-2v_i e^{-2a_i z}$. Removing each
such term forces $v=0$. The support remains a curve.

For $K$ conditionally i.i.d. mapped candidates of law $\mu$ and
any rule returning one of them with law $\nu$,
\[
 \mu(A)^K\le\nu(A)\le 1-[1-\mu(A)]^K
\]
for each measurable set $A$, by the events that all candidates or
at least one candidate lie in $A$. Thus the laws have the same null
sets. With finite second moments, they concentrate on the same
affine hyperplanes and have the same covariance null space. Their
nonzero eigenvalues can differ. For $Z$ uniform on
$\{-2,-1,1,2\}\log 2$ and $a=(1,2)$, selecting the largest first
coordinate from ten draws gives masses $(j/4)^{10}-((j-1)/4)^{10}$
and reduces the minimum eigenvalue from $(.0058,.0059)$ to
$(.00071,.00072)$, crossing $.001$.